\documentclass{article}
\usepackage{iclr2027_conference,times}

\usepackage{hyperref}
\hypersetup{hypertexnames=false,hidelinks,bookmarksnumbered=true}
\usepackage{xurl}
\usepackage{graphicx}
\usepackage{xcolor}
\usepackage{amsmath,amssymb}
\usepackage{amsthm}
\usepackage{algorithm}
\usepackage{algorithmic}
\usepackage{booktabs}
\usepackage{tikz}
\usetikzlibrary{arrows.meta,positioning,fit,calc}
\usepackage{float}

\newtheorem{theorem}{Theorem}
\newtheorem{lemma}{Lemma}
\newtheorem{proposition}{Proposition}

\newcommand{\method}{PIANO}
\newcommand{\pmv}[1]{\ensuremath{{\scriptscriptstyle\,\pm#1}}}
\newcommand{\secondbest}[1]{\underline{#1}}
\newcommand{\cmark}{\checkmark}
\newcommand{\xmark}{\ensuremath{\times}}

\newcommand{\bluenode}{\textbf{\color[HTML]{0043A5}{Blue Node}}}
\newcommand{\orangenode}{\textbf{\color[HTML]{DD5901}{Orange Node}}}
\newcommand{\vencite}[3]{\mbox{#1}\,(\hyperlink{cite.#2}{#3})\nocite{#2}}

\title{PIANO: Path-Integral Adaptive\\Neural ODEs on Graphs}
\author{Wei~Duan, Junyu~Xuan, En~Yu$^{*}$, Xiaoyu~Yang \& Jie~Lu\thanks{%
  Corresponding authors\enspace
  En~Yu (\href{mailto:en.yu-1@uts.edu.au}{\texttt{en.yu-1@uts.edu.au}}) and
  Jie~Lu (\href{mailto:Jie.Lu@uts.edu.au}{\texttt{Jie.Lu@uts.edu.au}}).}\\
\normalfont University of Technology Sydney, Sydney, Australia}

\newcommand{\codefootnote}{\footnote{Code is available at \url{https://github.com/Wei9711/PIANO}.}}
\iclrfinalcopy
\hypersetup{
  pdftitle={PIANO: Path-Integral Adaptive Neural ODEs on Graphs},
  pdfauthor={Wei Duan, Junyu Xuan, En Yu, Xiaoyu Yang, Jie Lu},
  pdfsubject={Accepted at ICLR 2027},
  pdfkeywords={graph neural networks, neural ordinary differential equations, spatiotemporal forecasting}
}

\usepackage{tabularx,array,textcomp}
\newcommand{\keepHeadingSpace}[1]{%
  \par\begingroup\dimen0=#1\relax
  \vskip0pt plus\dimen0\penalty-100
  \vskip0pt plus-\dimen0
  \vskip\dimen0\penalty9999\vskip-\dimen0\vskip0pt
  \endgroup}

\begin{document}
\maketitle
\lhead{Accepted at ICLR 2027}
\begin{abstract}
Many natural and engineered spatiotemporal processes evolve continuously over networks, with spatial interaction ranges that vary with the system state. Existing graph neural ODEs typically use a predetermined hop structure within each vector-field evaluation, limiting explicit adaptation of propagation mass across spatial orders to the evolving state. We introduce PIANO\codefootnote{} (\emph{Path-Integral Adaptive Neural ODE}), whose instantaneous spatial operator is a \emph{state-adaptive path-integral propagator}: an expected finite-step graph-walk propagator under a state-conditioned distribution over walk lengths. A lightweight topology-aware gate further enables node-wise modulation when structural roles are informative. The adaptive operator is implemented with sparse graph operations whose cost scales linearly with maximum propagation order, edge count, and feature dimension. We show that each realised spatial operator is non-expansive, establish well-posedness of the nonlinear flow, and, for a frozen linear surrogate, characterise how the maximum propagation order and integration horizon jointly determine a sufficient finite-hop approximation radius. Controlled experiments validate functional use and regime-dependent gating; matched Ocean controls show an additional benefit from evolving-state feedback. On ocean and severe-weather forecasting, PIANO achieves strong performance with a compact model and further extends effectively to large-scale sparse graph learning. Additional evaluations show competitive performance on PubMed and EngRAD, and on Peptides-func under established LRGB training rules.
\end{abstract}

\section{Introduction}

Many natural and engineered spatiotemporal processes---including ocean circulation, convective storms, transportation networks, and coupled oscillators---evolve continuously through interactions over a spatial or relational network~\citep{vallis2017,sevir2021,stgcn2018,acebron2005}. Crucially, the relevant interaction range need not remain fixed: a node may be governed primarily by nearby interactions in one regime but depend on broader spatial context in another. A useful continuous-time graph model should therefore represent not only \emph{where} interactions occur and \emph{how} states evolve, but also \emph{how far} information should propagate as the state changes.

\label{sec:r1-related}
Existing architectures adapt spatial range in different ways, but such adaptation is typically tied to discrete propagation depth or local graph structure rather than continuously adjusted along the latent trajectory. Discrete adaptive-hop methods such as DAGNN~\citep{dagnn2020} and GAMLP~\citep{gamlp2022} reweight representations obtained at different propagation depths, while AMP~\citep{amp2025} learns propagation depth and message filters. These mechanisms operate in discrete architectures rather than continuously adapting the order-wise propagation mixture along an ODE trajectory. Graph neural ODEs~\citep{chen2018neuralode,xhonneux2020cgnn,stgode2021,grand2021} replace discrete depth with integration, but most surveyed methods rely on a predetermined hop structure within each vector-field evaluation. Recent models further develop Hamiltonian, antisymmetric, and wave-based graph dynamics through PH-DGN~\citep{phdgn2025}, SWAN~\citep{swan2025}, and SONAR~\citep{sonar2025}, respectively. Learning the graph or adapting one-hop edge weights changes which neighbours interact, but not how propagation mass is distributed across multiple spatial orders as the latent state evolves. Higher temporal order does not resolve this limitation; HOPE~\citep{DBLP:conf/icml/LuoYHJQJZS23}, for example, uses second-order temporal dynamics while retaining local instantaneous interactions. Temporal and spatial order are distinct: temporal order determines how dynamics evolve through time, whereas spatial order determines how far information is propagated within each vector-field evaluation. This leaves a central question for continuous-time graph learning:
\begin{quote}
\itshape How can a continuous-time graph model dynamically redistribute propagation mass across spatial orders as the latent state evolves, while retaining continuous temporal evolution and affordable explicit multi-order propagation?
\end{quote}

We answer this question with PIANO (\emph{Path-Integral Adaptive Neural ODE}). PIANO treats the latent state as an evolving graph signal and predicts a walk-length distribution $\boldsymbol\alpha(\mathbf H,t)$. Each $k$-step component propagates information along length-$k$ graph walks, while their adaptive mixture shifts between local, broader-range, and multiscale interaction as the state evolves. A selective topology-aware gate $\boldsymbol\gamma$ modulates destination-node updates when structural roles are informative. Thus $\boldsymbol\alpha$ controls \emph{how far}, $\boldsymbol\gamma$ controls \emph{where}, and the integration horizon $T$ controls \emph{how long} propagation is composed (Figure~\ref{fig:wave-topology}). Nested sparse multiplications cost $\mathcal O(L|E|d)$, where $L$ is the maximum walk order, $|E|$ the edge count, and $d$ the feature width; each $k$-step contribution is computed by repeated sparse one-step propagation, without constructing graph-power matrices. Our analysis proves each realised spatial operator non-expansive (Lemma~\ref{lem:spec}), establishes a well-posed nonlinear flow (Theorem~\ref{thm:wellposed}), and derives a sufficient finite-hop radius from $L$ and $T$ for a frozen linear surrogate (Theorem~\ref{thm:substitution}).

Multi-order propagation admits a natural graph-walk interpretation: the weight assigned to each finite walk length can be viewed as propagation mass allocated to the corresponding spatial order. Classical heat diffusion~\citep{chung2007heat,vandijk2018uniformization} exhibits this finite-walk structure, with continuous diffusion represented as an expectation over finite-step random-walk propagators under a Poisson walk-length law. However, once the diffusion time $\tau$ is specified, this law fixes how propagation mass is distributed across walk lengths and cannot adapt to changes in the evolving graph state. PIANO retains the finite-walk construction but replaces the fixed Poisson law with a state-conditioned categorical distribution:
\begin{equation}
\begin{aligned}
\text{Classical diffusion:}\quad & e^{\tau(P-I)}=\mathbb E[P^{K_\tau}],
&& K_\tau\sim\operatorname{Poisson}(\tau),\\
\text{PIANO:}\quad & M_\theta(\mathbf H,t)=\mathbb E[\hat A^{K_{\mathbf H,t}}\mid\mathbf H,t],
&& K_{\mathbf H,t}\sim\operatorname{Cat}\!\big(\boldsymbol\alpha(\mathbf H,t)\big).
\end{aligned}
\label{eq:intro-walk-law}
\end{equation}
Thus $\boldsymbol\alpha(\mathbf H,t)$ dynamically redistributes propagation mass across spatial orders $0,\ldots,L$ as the latent state evolves. The expectation $\mathbb E[K_{\mathbf H,t}\mid\mathbf H,t]$ provides an interpretable effective walk length, while the full distribution captures multiscale mixing across spatial orders.

Controlled interventions validate adaptive propagation and clarify gate utility (Section~\ref{sec:controlled}). Transfer studies show compact, competitive performance not only on natural spatiotemporal scenarios---ocean forecasting (Ocean $\Delta$SLA) and severe-weather forecasting (SEVIR VIL)---but also on static graphs for transductive node classification (Cora, Citeseer, PubMed) and large-scale sparse full-graph learning (ogbn-arxiv) (Section~\ref{sec:r1-comparisons}).

\noindent\textbf{Contributions.}
\begin{itemize}
\item \textbf{State-adaptive spatial-order weighting.} We formulate graph propagation as a path-integral propagator with a state-conditioned walk-length distribution, dynamically redistributing propagation mass across spatial orders. A lightweight topology-aware gate provides selective node-wise modulation when useful.
\item \textbf{Stable and efficient continuous flow.} We evaluate the adaptive propagator using $L$ sparse matrix multiplications, giving $\mathcal O(L|E|d)$ propagation cost without dense graph powers. We establish pointwise non-expansiveness of each realised spatial operator and well-posedness of the nonlinear flow, and show for a frozen linear surrogate how $L$ and $T$ jointly control a sufficient finite-hop approximation radius.
\item \textbf{Mechanism validation and cross-domain transfer.} Controlled Graph-wave-Scale interventions show that the learned walk-length distribution adapts to spatial interaction range and is functionally used; Springs identifies when topology-aware modulation contributes. Experiments demonstrate transfer across ocean and severe-weather forecasting, transductive node classification, and large-scale sparse full-graph learning.
\end{itemize}

Table~\ref{tab:operator-comparison} summarises the instantaneous spatial operators of representative continuous-time graph models, while Appendix~\ref{app:related} provides the extended comparison.

\begin{table}[t]
  \centering
  \footnotesize
  \setlength{\tabcolsep}{2.5pt}
  \renewcommand{\arraystretch}{1.08}
  \resizebox{\columnwidth}{!}{%
  \begin{tabular}{@{}llclc@{}}
  \toprule
  Method & Spatial propagation in $f(\cdot)$ & \shortstack{Explicit\\order} & Spatial parametrization & \shortstack{Order weights\\adapt?} \\
  \midrule
  \vencite{CGNN}{xhonneux2020cgnn}{ICML 2020} & $(\hat A-I)\mathbf H$ & $1$ & Fixed diffusion & \xmark \\
  \vencite{STGODE}{stgode2021}{KDD 2021} & $\hat A\mathbf H$ & $1$ & Fixed graph & \xmark \\
  \vencite{GRAND}{grand2021}{ICML 2021} & $(\mathbf A(\mathbf H)-I)\mathbf H$ & $1$ & State-dependent edges & \xmark \\
  \vencite{PDE-GCN}{pdegcn2021}{NeurIPS 2021} & $-G^\top\sigma(G\mathbf H K)K^\top$ & $1$ & Diffusion/wave dynamics & \xmark \\
  \vencite{GraphCON}{rusch2022graphcon}{ICML 2022} & $\hat A\mathbf H$ or $\mathbf A(\mathbf H)\mathbf H$ & $1$ & GCN/GAT oscillator coupling & \xmark \\
  \vencite{STG-NCDE}{stgncde2022}{AAAI 2022} & $\hat A(\mathbf E)\mathbf H$ & $1$ & Learned graph & \xmark \\
  \vencite{MTGODE}{mtgode2022}{TKDE 2023} & $(\hat A(\mathbf E)-I)\mathbf H$ & $1$ & Learned graph & \xmark \\
  \vencite{GREAD}{gread2023}{ICML 2023} & $(\hat A-I)\mathbf H,\ (\hat A-\hat A^2)\mathbf H$ & $2$ (BS) & Diffusion/reaction coefficients & \xmark \\
  \vencite{GRAM-ODE}{gramode2023}{TMLR 2023} & coupled $(\hat A-I)\mathbf H$ & $1$ & Fixed graph & \xmark \\
  \vencite{HOPE}{DBLP:conf/icml/LuoYHJQJZS23}{ICML 2023} & $(\hat D^t)^{-1}\hat A^t\mathbf H$ & $1$ & Edge-state-dependent graph & \xmark \\
  \vencite{GG-ODE}{ggode2023}{KDD 2023} & $\sum_{j\in\mathcal N_i(\mathbf H)} f_{\rm GNN}(\tilde{\mathbf h}_i,\tilde{\mathbf h}_j)$ & $1$ & State/env.-dependent neighbors & \xmark \\
  \vencite{A-DGN}{adgn2023}{ICLR 2023} & $\Phi(\mathbf H,\mathcal N_i)$ & $1$ & Antisymmetric channel field & \xmark \\
  \vencite{STDDE}{stdde2024}{WWW 2024} & $\hat A\mathbf H(t-\tau)$ & $1$ & Learned delay & \xmark \\
  \vencite{CSG-ODE}{csgode2025}{ICML 2025} & $\dot{\mathbf C}=G_\theta(\mathbf Z),\ \dot{\mathbf Z}=\cdots+g(\mathbf C)$ & -- & State-dependent control & -- \\
  \vencite{PH-DGN}{phdgn2025}{ICLR 2025} & $(\mathbf J-\mathbf R)\nabla\mathcal H_G+\mathbf F$ & $\leq 2^{\star}$ & Hamiltonian/port dynamics & -- \\
  \vencite{SWAN}{swan2025}{AAAI 2025} & $A_+\mathbf H,\ A_-\mathbf H$ & $1$ & Space/weight antisymmetry & \xmark \\
  \vencite{SONAR}{sonar2025}{NeurIPS 2025} & $-L_{a(\mathbf H)}\mathbf H$ (acceleration) & $1$ & State-dependent edge coupling & \xmark \\
  \midrule
  \method{} (ours) & $\sum_{k=0}^{L}\alpha_k(\mathbf H,t)\hat A^k\mathbf H$ & $L$ & State-conditioned order weights & \cmark \\
  \bottomrule
  \end{tabular}}%
  \caption{\textbf{Operator-level comparison.} Spatial coupling per vector-field evaluation, with channel/node-local terms omitted where appropriate. Order denotes explicit spatial reach; adaptivity means state-conditioned hop-order weights. ``--'' denotes no explicit order decomposition. Definitions and variants ($^{\star}$PH-DGN) are in Appendix~\ref{app:related}.}
  \label{tab:operator-comparison}
\end{table}

\section{Preliminaries: Continuous-Time Graph Dynamics}
\label{sec:prelim}

\paragraph{Setup.}
Let $G=(V,E)$ be a nonnegative undirected weighted graph with self-loops and positive
degrees. With $N=|V|$ nodes, its symmetrically normalised adjacency is
$\hat{A}=D^{-1/2}AD^{-1/2}$ and satisfies $\lVert\hat{A}\rVert_2\le 1$
(see \textbf{(A1)} and Appendix~\ref{app:prelim}). Writing
$P=D^{-1}A$ for the random-walk transition matrix, one has the similarity
$\hat A=D^{1/2}PD^{-1/2}$, so the symmetric propagator is similar to the
corresponding random-walk
propagator~\citep{chung1997spectral,barlow2017random}. An encoder maps the
observed history into an initial latent state $\mathbf{H}(0)\in\mathbb{R}^{N\times d}$,
which a continuous-time model evolves as a neural ODE~\citep{chen2018neuralode}
\begin{equation}
    \frac{d\mathbf{H}(t)}{dt} \;=\; f_\theta\big(\mathbf{H}(t),t\big),
    \qquad t\in[0,T],
    \label{eq:ode}
\end{equation}
where $f_\theta$ is the learned \emph{vector field}: a parametrised map that, at each time
$t$, returns the instantaneous rate of change of the node embeddings given the current
graph state $\mathbf{H}(t)$. A decoder then reads out the forecast from $\mathbf{H}(T)$ (or from the full
trajectory $\{\mathbf{H}(t_j)\}$ for multi-step rollout). The integration horizon $T$ plays
the role that network depth plays in discrete models.

\paragraph{Vector-field template.}
Many continuous-time graph models apply a spatial mixing operator $M$
before a channel transformation,
\begin{equation}
    f_\theta(\mathbf{H},t)
    \;=\;
    \mathcal{F}_\theta(M\mathbf{H},t).
    \label{eq:template}
\end{equation}
Their spatial behaviour is therefore largely determined by the choice of
$M$, as summarised in Table~\ref{tab:operator-comparison}. \method{} instead sets
$M=M_\theta(\mathbf{H},t)$, allowing the relative weights assigned to
different hop orders to change at every vector-field evaluation.

\section{Method}
\label{sec:method}

\begin{figure}[t]
\centering
\includegraphics[width=.92\linewidth]{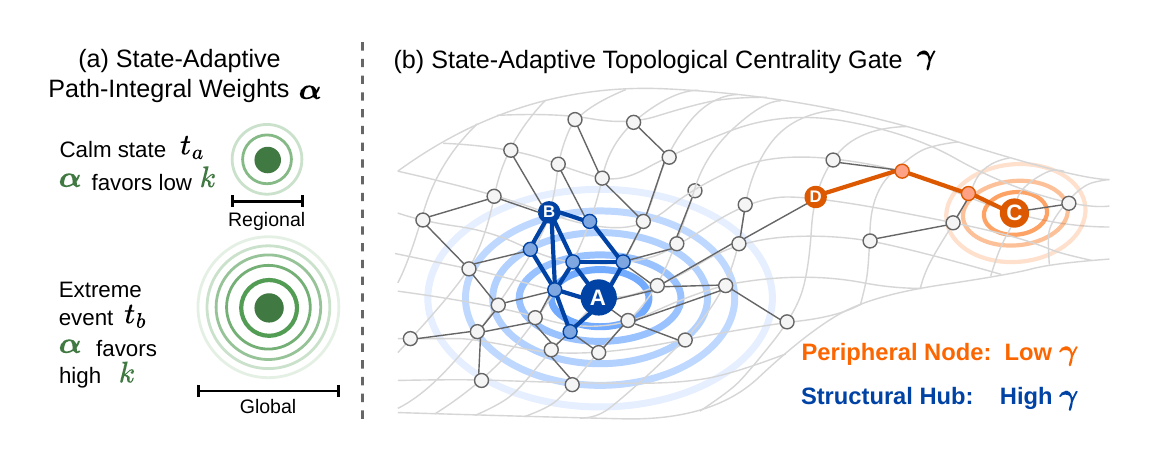}
\caption{View spatiotemporal dynamics as a changing, wave-like signal over a network. (a) PIANO reads the current signal and shifts $\boldsymbol\alpha$ from short walks in a local regime to longer walks in a broad regime (Section~\ref{sec:operator}). (b) The selective topology-aware gate $\boldsymbol\gamma$ modulates where that information produces stronger updates. Figure~\ref{fig:kite-topology} further shows how a structural hub in loop-rich motifs has a distinct closed-walk signature from that of a peripheral node (Section~\ref{sec:gate}). Together, the two mechanisms adapt how far and where information propagates as the latent state evolves.}
\label{fig:wave-topology}
\end{figure}

PIANO follows an encoder--ODE--decoder architecture. The encoder maps the observed history to $\mathbf H(0)$; the latent state is then evolved to time $T$ by a vector field whose primary spatial component is a state-adaptive path-integral propagator, augmented by selective topology-aware node modulation. The resulting state is decoded for the target task. Figure~\ref{fig:wave-topology} illustrates these two spatial controls.

\subsection{State-adaptive path-integral propagator}
\label{sec:operator}
\label{sec:horner}

Following the walk-length interpretation in Eq.~\eqref{eq:intro-walk-law}, each $\hat A^k$ aggregates contributions carried by length-$k$ graph walks. We define the state-adaptive path-integral propagator as
\begin{equation}
M_\theta(\mathbf H,t)=\sum_{k=0}^L\alpha_k(\mathbf H,t)\hat A^k,
\label{eq:pathint}
\end{equation}
where $\boldsymbol\alpha(\mathbf H,t)$ is a state-conditioned distribution over walk lengths $k=0,\ldots,L$, and $L$ is the maximum explicit order. Equivalently, if $K_{\mathbf H,t}\sim\operatorname{Cat}(\boldsymbol\alpha(\mathbf H,t))$, then $M_\theta(\mathbf H,t)=\mathbb E[\hat A^{K_{\mathbf H,t}}\mid\mathbf H,t]$. This mirrors the finite-walk viewpoint of classical diffusion in Eq.~\eqref{eq:intro-walk-law}: diffusion uses a fixed Poisson law, whereas PIANO learns a finite walk-length law conditioned on the evolving state.

The walk-length weights are predicted from the current graph state and integration time:
\begin{equation}
\boldsymbol\alpha(\mathbf H,t)
=\operatorname{softmax}\!\left(\operatorname{MLP}_\omega[
\operatorname{pool}(\mathbf H)\Vert\tau(t)]\right)\in\Delta^L,
\label{eq:alpha}
\end{equation}
where $\operatorname{pool}$ denotes node-wise mean pooling and $\Vert$ denotes feature concatenation. The time encoding is the scalar solver time, $\tau(t)=t$, broadcast across samples. $\Delta^L=\{\boldsymbol\alpha\in\mathbb R^{L+1}:\alpha_k\ge0,\sum_{k=0}^L\alpha_k=1\}$ is the probability simplex over walk lengths $0,\ldots,L$. Each sample supplies its own pooled latent state. Finite softmax logits assign positive mass to all available orders; the explicit transport support is bounded by $L$, while state adaptation redistributes mass within that support.
The corresponding expected walk length is
\begin{equation}
\bar k(\mathbf H,t)=\sum_{k=0}^L k\alpha_k(\mathbf H,t),
\label{eq:expected-order}
\end{equation}
which we use as an interpretable diagnostic of effective propagation scale.

This formulation lets the effective spatial range vary with the evolving state: mass on shorter walk lengths favours local interaction, mass on longer walk lengths favours broader-range interaction, and mass spread across several lengths yields multiscale mixing, as illustrated in Figure~\ref{fig:wave-topology}(a). The simplex constraint makes $M_\theta(\mathbf H,t)$ an interpretable convex combination of graph powers. Since $\|\hat A^k\|_2\le1$, every realised operator satisfies $\|M_\theta(\mathbf H,t)\|_2\le1$ (Lemma~\ref{lem:spec}). Its polynomial form admits efficient evaluation without materialising $\hat A^2,\ldots,\hat A^L$. Define
\begin{equation}
\begin{aligned}
\mathbf G_L&=\alpha_L(\mathbf H,t)\mathbf H,\\
\mathbf G_k&=\alpha_k(\mathbf H,t)\mathbf H+\hat A\mathbf G_{k+1},\quad k=L-1,\ldots,0,
\qquad M_\theta(\mathbf H,t)\mathbf H=\mathbf G_0.
\end{aligned}
\label{eq:horner}
\end{equation}
The recursion requires $L$ sparse--dense matrix multiplications and no dense graph powers, giving $\mathcal O(L|E|d)$ propagation cost. Complete vector-field and complexity details, including the gate's closed-walk diagonal preprocessing, are given in Appendix~\ref{app:complexity}.

\subsection{Selective topology-aware node modulation}
\label{sec:gate}
\label{sec:train}

The walk-length weights $\boldsymbol\alpha(\mathbf H,t)$ are shared across nodes: they adapt the propagation scale of the graph as a whole, while $M_\theta(\mathbf H,t)\mathbf H$ still produces node-specific aggregates. To provide lightweight node-wise modulation when structural roles are informative, we introduce a gate $\boldsymbol\gamma\in(0,1)^N$ that controls each destination node's response:
\begin{equation}
f_\theta(\mathbf H,t)=\boldsymbol\gamma\odot
\sigma\!\left(\mathcal W(M_\theta(\mathbf H,t)\mathbf H)\right)-\delta\mathbf H,
\label{eq:field}
\end{equation}
where $\mathcal W$ is a shared affine channel map, $\sigma$ is GELU, and $\delta\ge0$ is an optional dissipative term. The product $\odot$ broadcasts $\gamma_i$ across the $d$ channels of node $i$.

For the $i$-th node,
\begin{equation}
\begin{aligned}
\gamma_i&=\operatorname{sigmoid}\!\left(a c_i(\mathbf H,t)+b\|\mathbf h_i\|_2+b_0\right),\\
c_i(\mathbf H,t)&=\sum_{k=0}^L\alpha_k(\mathbf H,t)(\hat A^k)_{ii},
\end{aligned}
\label{eq:gate}
\end{equation}
where $a,b,b_0$ are learned scalars and $c_i(\mathbf H,t)=[M_\theta(\mathbf H,t)]_{ii}$ is an $\boldsymbol\alpha$-weighted closed-walk score: $(\hat A^k)_{ii}$ measures the normalised weighted mass of length-$k$ closed walks returning to node $i$~\citep{estrada2005subgraph,estrada2008communicability}. The node norm $\|\mathbf h_i\|_2$ captures current feature activity, while the signs of $a$ and $b$ determine whether increasing the closed-walk score or feature activity raises or lowers the gate. Given precomputed diagonals $\{\operatorname{diag}(\hat A^k)\}_{k=0}^L$, the gate adds only three scalar parameters. Figure~\ref{fig:wave-topology}(b) illustrates node-specific modulation from the combined structural and feature signals; complexity details and the hub--periphery example are provided in Appendices~\ref{app:complexity} and~\ref{app:kite}.

The encoder $E_\phi$, vector field $f_\theta$, and decoder $D_\psi$ are trained jointly by minimising the task loss on $D_\psi(\operatorname{ODESolve}(f_\theta,E_\phi(X),[0,T]))$, where $X$ denotes the observed input history. Architectures, optimisation settings, batching details, and pseudocode are provided in Appendix~\ref{app:train}.

\section{Theoretical Analysis: Stability and Non-Local Reach}
\label{sec:theory}

Equations~\eqref{eq:pathint} and~\eqref{eq:field} expose three distinct controls in PIANO:
$L$ sets the maximum explicit order of each realised propagator,
$\boldsymbol\alpha(\mathbf H,t)$ distributes state-dependent mass across walk lengths
$0,\ldots,L$, and integration over $[0,T]$ composes the resulting updates through
continuous time.
We establish four complementary properties of this construction.
\emph{Pointwise non-expansive propagation.} Every state-adaptive path-integral
propagator satisfies $\|M_\theta(\mathbf H,t)\|_2\le1$ (Lemma~\ref{lem:spec}).
\emph{Well-posed nonlinear flow.} The full state-dependent ODE admits a unique flow
that is a homeomorphism and is bi-Lipschitz onto its image on bounded initial-state
sets (Theorem~\ref{thm:wellposed}).
\emph{Controlled non-local reach.} For a frozen linear surrogate, $L$ and $T$ jointly
determine a sufficient finite-hop approximation radius (Theorem~\ref{thm:substitution}).
\emph{Topology-sensitive modulation.} The selective node gate's closed-walk score can
distinguish structural configurations even when the transported activation is unchanged
(Proposition~\ref{prop:wl}). The finite-hop result concerns the frozen linear surrogate;
the other statements concern the realised propagator, nonlinear flow, and topology-aware
gate, respectively.

We use $\|\cdot\|_2$ and $\|\cdot\|_F$ for spectral and Frobenius norms and the
following analytical conditions and architectural properties:
\begin{itemize}
\item[\textbf{(A1)}] $A$ is real, symmetric, entrywise nonnegative, has self-loops, and
has positive degrees. Consequently, $\hat A=D^{-1/2}AD^{-1/2}$ is symmetric and
$\|\hat A\|_2\le1$.
\item[\textbf{(A2)}] The controller in Eq.~\eqref{eq:alpha} uses a softmax, hence
$\boldsymbol\alpha(\mathbf H,t)\in\Delta^L$ for all $(\mathbf H,t)$.
\item[\textbf{(A3)}] The entrywise activation $\sigma$ is globally $L_\sigma$-Lipschitz
and satisfies $|\sigma(0)|=s_0<\infty$.
\item[\textbf{(A4)}] Equation~\eqref{eq:alpha} uses node-wise mean pooling,
$\operatorname{MLP}_\omega$ has finite weights and globally Lipschitz activations, and
$\tau(t)$ is continuous on $[0,T]$. The gate has the form in Eq.~\eqref{eq:gate} with
finite parameters.
\item[\textbf{(A5)}] For finite $B_W,B_0\ge0$, the shared affine map satisfies
\[
\|\mathcal W(X)-\mathcal W(Y)\|_F\le B_W\|X-Y\|_F,
\qquad \|\mathcal W(X)\|_F\le B_W\|X\|_F+B_0,
\]
and the leak satisfies $\delta\ge0$.
\end{itemize}
Appendix~\ref{app:prelim} verifies the basic analytic properties of the implemented
normalisation, GELU, softmax, mean pooling, time encoding, and affine channel map.
Appendix~\ref{app:lipalpha} derives the regularity of the walk-length weights,
path-integral propagator, and selective topology-aware node gate.

\subsection{Non-expansive spatial filtering and a well-posed flow}

\begin{lemma}[Spectral form and pointwise non-expansiveness]
\label{lem:spec}
Under (A1)--(A2), let $\hat A=U\Lambda U^\top$, where
$\Lambda=\operatorname{diag}(\lambda_1,\ldots,\lambda_N)$ and $\lambda_i\in[-1,1]$.
For every realised $(\mathbf H,t)$, the operator in Eq.~\eqref{eq:pathint} satisfies
\begin{equation}
M_\theta(\mathbf H,t)=Up_{\boldsymbol\alpha}(\Lambda)U^\top,
\qquad p_{\boldsymbol\alpha}(\lambda)=\sum_{k=0}^L\alpha_k(\mathbf H,t)\lambda^k,
\label{eq:spectral-form}
\end{equation}
and $\|M_\theta(\mathbf H,t)\|_2=\max_i|p_{\boldsymbol\alpha}(\lambda_i)|\le1$.
Consequently, for every $X\in\mathbb R^{N\times d}$,
$\|M_\theta(\mathbf H,t)X\|_F\le\|X\|_F$.
Thus, for each realised state and time, the simplex-constrained spatial operator is
non-expansive in its input. Proof: Appendix~\ref{app:spec}.
\end{lemma}

The lemma controls each realised spatial operator. To handle its state dependence,
Appendix~\ref{app:lipalpha} establishes uniform Lipschitz bounds for the adaptive weights,
spatial operator, and topology-aware gate, while Appendix~\ref{app:apriori} gives an
explicit finite-horizon trajectory bound under (A1)--(A5). Hence the full vector field
is locally Lipschitz on bounded sets and has finite trajectories on each finite horizon.

\begin{theorem}[Well-posed continuous flow]
\label{thm:wellposed}
Under (A1)--(A5), Eq.~\eqref{eq:ode} admits a unique solution on every finite interval
$[0,T]$ from every initial state $\mathbf H_0$. Its time-$T$ flow map
$\Phi_T:\mathbb R^{N\times d}\to\mathbb R^{N\times d}$,
$\mathbf H_0\mapsto\mathbf H(T;\mathbf H_0)$, is a homeomorphism.
Moreover, its restriction to every bounded initial-state set is bi-Lipschitz onto its
image. Specifically, for $\mathcal B_{R_0}=\{\mathbf H_0:\|\mathbf H_0\|_F\le R_0\}$,
there exists a finite $C_{T,R_0}\ge1$ such that, for all
$\mathbf H_{0,1},\mathbf H_{0,2}\in\mathcal B_{R_0}$,
\[
C_{T,R_0}^{-1}\|\mathbf H_{0,1}-\mathbf H_{0,2}\|_F
\le\|\Phi_T(\mathbf H_{0,1})-\Phi_T(\mathbf H_{0,2})\|_F
\le C_{T,R_0}\|\mathbf H_{0,1}-\mathbf H_{0,2}\|_F.
\]
The upper bound controls sensitivity to initial conditions, while the lower bound
preserves separation between distinct initial states under the exact flow.
Proof: Appendix~\ref{app:wellposed}.
\end{theorem}

\subsection{Spatial order and integration time jointly control reach}

To isolate the roles of spatial order $L$ and integration horizon $T$, consider the
frozen linear surrogate $\dot h=M_\theta h$, where
$M_\theta=\sum_{k=0}^L\alpha_k\hat A^k$ and $\boldsymbol\alpha\in\Delta^L$ is fixed.
Its exact propagator is $\Pi_T=e^{TM_\theta}=\sum_{m=0}^\infty T^mM_\theta^m/m!$.
A single application of $M_\theta$ has graph-polynomial degree at most $L$, whereas
$M_\theta^m$ has degree at most $mL$. Thus $L$ controls the spatial orders available
within each application, while continuous integration composes these interactions over time.

\begin{theorem}[Receptive-field bound for frozen linear propagation]
\label{thm:substitution}
Under (A1)--(A2), let $\Pi_{T,\kappa}=\sum_{m=0}^{\kappa}(TM_\theta)^m/m!$.
Then $\Pi_{T,\kappa}$ is a polynomial in $\hat A$ of degree at most $\kappa L$, so
$[\Pi_{T,\kappa}]_{ij}=0$ whenever $d_G(i,j)>\kappa L$, and
\begin{equation}
\|\Pi_T-\Pi_{T,\kappa}\|_2\le e^T\frac{T^{\kappa+1}}{(\kappa+1)!}.
\label{eq:trunc}
\end{equation}
Hence, for every $\varepsilon\in(0,1)$, there exists
$\kappa(\varepsilon)=\mathcal O(T+\log(1/\varepsilon))$ such that
$\|\Pi_T-\Pi_{T,\kappa(\varepsilon)}\|_2\le\varepsilon$.
A sufficient radius bound is therefore
$r(\varepsilon)=L\kappa(\varepsilon)=\mathcal O(L(T+\log(1/\varepsilon)))$.
Proof: Appendix~\ref{app:substitution}.
\end{theorem}

\label{sec:r1-theory-scope}
Theorem~\ref{thm:substitution} describes how $L$ and $T$ jointly control spatial
transport with a frozen controller.
In the full model, the globally pooled controller adds state-dependent coefficient
sensitivity to spatial feature transport; Theorem~\ref{thm:wellposed} characterises the
resulting nonlinear flow.
Appendix~\ref{app:controlled-lt} examines the $L$--$T$ interaction empirically.
The same weights combine the closed-walk statistics used by the gate, linking
propagation scale to the topology-conditioned modulation considered next.

\subsection{Topology can provide an auxiliary control signal}

For node $i$, define the order-$L$ closed-walk signature
$\mathbf d_i^{(L)}=[(\hat A^0)_{ii},\ldots,(\hat A^L)_{ii}]^\top$, so that the
topology score in Eq.~\eqref{eq:gate} is
$c_i(\mathbf H,t)=\boldsymbol\alpha(\mathbf H,t)^\top\mathbf d_i^{(L)}$.

\begin{proposition}[Topology-conditioned field separation]
\label{prop:wl}
Consider two node configurations with different closed-walk signatures,
$\mathbf d_i^{(L)}\ne\mathbf d_j^{\prime(L)}$.
Then there exists a common admissible walk-length distribution
$\boldsymbol\alpha\in\operatorname{int}\Delta^L$ for which their topology scores differ.
Moreover, if the two configurations have the same local state and the same nonzero
transported activation, then a gate with $a\ne0$ yields different vector-field updates.
Hence the selective topology-aware node gate can distinguish structural differences
even when the transported message itself is unchanged. Proof: Appendix~\ref{app:wl}.
\end{proposition}

The proposition shows that $\boldsymbol\alpha$ selects propagation scales while also
weighting the closed-walk statistics through which $\boldsymbol\gamma$ can selectively
modulate node updates. It characterises the gate's representational capacity.
As a canonical witness, the gate separates $C_6$ from $2K_3$, which are
1-WL-indistinguishable under constant node features (Appendix~\ref{app:wl}).
The closed-walk structural input supplies the additional information used in this
separation. Section~\ref{sec:controlled} tests how this structural signal is functionally
used in learned dynamics.

\section{Experiments}
\label{sec:experiments}

We ask whether PIANO adapts its effective propagation range (Q1),
when structural information improves node-wise modulation (Q2), and how
the model transfers across forecasting and graph-learning tasks (Q3).
We report mean $\pm$ sample SD unless stated otherwise.
Table~\ref{tab:datasets} summarises the forecasting environments, and
Appendix~\ref{app:implementation} gives the experimental protocols.

\subsection{Controlled validation of the adaptive mechanisms}
\label{sec:controlled}
\label{sec:r1-controlled}

Graph-wave-Scale varies the hidden interaction range $\rho\in\{1,2,4\}$
on the fixed degree-four circulant graph $C_{64}(1,2)$, where node $i$
connects to $i\pm1$ and $i\pm2$. The range $\rho$ is fixed within each
trajectory and hidden from the forecaster. Larger $\rho$ shifts direct
coupling to more distant nodes. Graph-wave-Speed varies the rate of local
propagation on the same graph (Figure~\ref{fig:graphwave-definition}).
PIANO uses $(L,T)=(8,1)$ with the gate off on Wave.
Springs resamples the interaction graph for each ten-particle
trajectory. Stiffness $\kappa\in\{0.1,1.0\}$ changes the strength of the
coupling. PIANO and its matched controls receive the sampled graph.
Both benchmarks forecast twenty frames from ten observed frames of
displacement or position and velocity. Table~\ref{tab:r1-controlled-original}
reports the original comparison. Exact cross-split repeats make those Wave
results a shared-support replication. The feedback study below also uses a
source-disjoint Wave split.

\begin{table}[b]
\centering\small
\setlength{\tabcolsep}{4pt}
\begin{tabular}{@{}lrccc@{}}\toprule
Model & Params$^\star$ & Wave & Springs $\kappa=0.1$ & Springs $\kappa=1.0$\\
& & $10^5\mathrm{MSE}\downarrow$ & $10^4\mathrm{MSE}\downarrow$ & $10^3\mathrm{MSE}\downarrow$\\\midrule
\vencite{STGODE}{stgode2021}{KDD 2021} & 136.8K & 14.3\pmv{1.5} & 14.3\pmv{0.6} & 69.1\pmv{1.5}\\
\vencite{GRAND}{grand2021}{ICML 2021} & 32.6K & 105\pmv{4} & 11.7\pmv{0.2} & 55.0\pmv{0.7}\\
\vencite{HOPE}{DBLP:conf/icml/LuoYHJQJZS23}{ICML 2023} & 28.6K & 71.7\pmv{4.2} & 10.4\pmv{0.9} & 6.64\pmv{0.26}\\
\vencite{GG-ODE}{ggode2023}{KDD 2023} & 149.8K & 28.5\pmv{9.4} & 349\pmv{61} & 137\pmv{7}\\
\vencite{CSG-ODE}{csgode2025}{ICML 2025} & 553.7K & \textbf{3.26}\pmv{0.58} & 22.4\pmv{1.5} & 48.6\pmv{4.4}\\
PIANO & 33.4K & 3.79\pmv{0.65} & \textbf{5.28}\pmv{0.75} & \textbf{3.79}\pmv{0.13}\\\bottomrule
\end{tabular}
\caption{Controlled forecasting comparison, ten seeds. $^\star$Wave parameter counts. Wave retains the original shared-support, batch-averaged protocol. Bold marks the best displayed mean. Graph access, additional baselines and mechanism controls are in Appendix~\ref{app:controlled}.}
\label{tab:r1-controlled-original}
\end{table}

\begin{figure}[t]
\centering
\includegraphics[width=\linewidth]{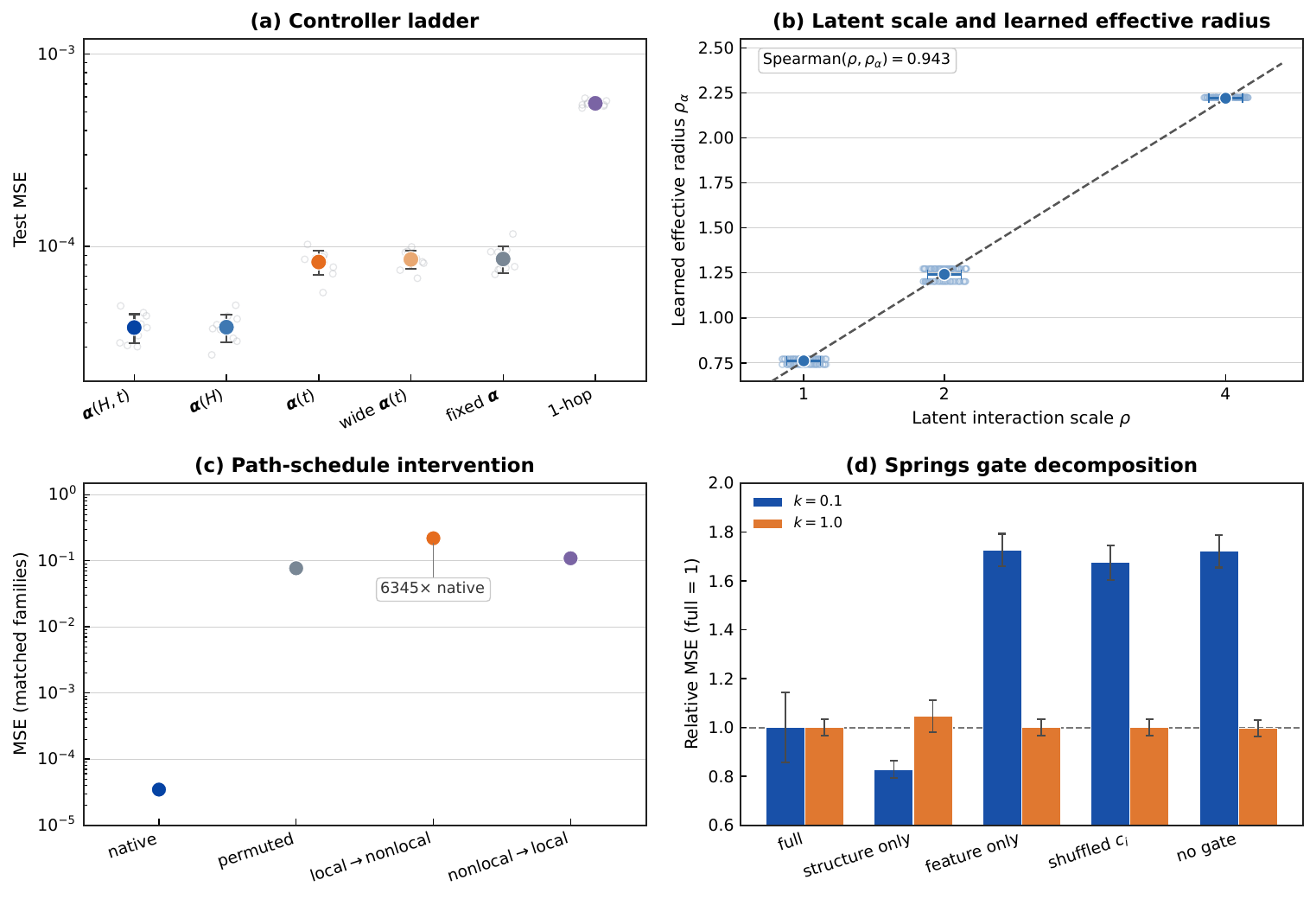}
\caption{Controlled propagation and gate diagnostics. (a) Original Wave controller ladder. (b) Learned effective radius versus latent scale. (c) Inference-time schedule interventions. (d) Springs gate decomposition: paired MSE ratios relative to the full model ($=1$) in each coupling regime. Statistical details and protocols appear in Appendix~\ref{app:controlled}.}
\label{fig:r1-controlled-overview}
\label{fig:controlled-mechanism}
\end{figure}

\paragraph{Q1. State-adaptive propagation scale.}
PIANO is competitive on the original Wave comparison with 33.4K parameters.
CSG-ODE has the lowest displayed MSE and uses $16.6\times$ as many parameters
(Table~\ref{tab:r1-controlled-original}). State-conditioned variants have lower
mean error than time-only and global-fixed mixtures in the controller ladder
(Figure~\ref{fig:r1-controlled-overview}(a)). For the seed-42 checkpoint,
the learned effective radius, measured by RMS graph displacement, tracks the
hidden scale across 200 matched initial disturbances (Spearman $0.943$,
panel~(b)). The matched families share their initial disturbance. Swapping
walk-length weights between scales at matched solver times, with the recipient
state and other computations held fixed, raises forecast error by orders of
magnitude (panel~(c)). This shows functional use of the fitted weights.
Appendix~\ref{app:controlled-lt} reports the order and horizon sweep.

\keepHeadingSpace{5\baselineskip}
\paragraph{Ongoing state feedback.}
Table~\ref{tab:r1-feedback-main} compares independently trained
evolving-state $\alpha(H(t),t)$, frozen $\alpha(H_0,0)$ and initial-state/time
$\alpha(H_0,t)$ controllers. Each task holds architecture, parameter count
and the four RK4 field evaluations fixed. The frozen controller runs once
per solve and retains training gradients.

\begin{table}[t]
\centering\small
\setlength{\tabcolsep}{3pt}
\begin{tabular}{@{}lccc@{}}\toprule
Controller & Source-disjoint Wave & Bounded SEVIR & Ocean\\
& $10^5\mathrm{MSE}\downarrow$ & $10^3\mathrm{MSE}\downarrow$ & Mean ACC$\uparrow$\\\midrule
$H_0$-frozen & 4.087\pmv{0.686} & 6.6199\pmv{0.1002} & 0.5231\pmv{0.0010}\\
$H_0,t$-conditioned & 4.144\pmv{0.823} & 6.6147\pmv{0.0622} & 0.5232\pmv{0.0010}\\
Full $\alpha(H(t),t)$ & \textbf{3.874}\pmv{0.620} & \textbf{6.6036}\pmv{0.0572} & \textbf{0.5245}\pmv{0.0013}\\\bottomrule
\end{tabular}
\caption{Matched trained controllers, ten paired seeds per arm. SEVIR is bounded and event-disjoint. Ocean retains $L=3$, LR $0.003$, the full gate and epoch-40 evaluation. Bold ranks displayed means. Protocols and paired analyses are in Appendix~\ref{app:r1-feedback}.}
\label{tab:r1-feedback-main}
\end{table}

Against the two initial-state controls, the evolving-state controller reduces
mean MSE by $5.2$--$6.5\%$ on source-disjoint Wave and $0.17$--$0.25\%$ on
bounded SEVIR. The paired intervals include zero on both tasks.
On Ocean it increases Mean ACC by about $0.0014$ over each control and
improves all ten paired seeds, with positive $97.5\%$ paired intervals.
EngRAD's three controller means are nearly identical. Appendix~\ref{app:r1-feedback}
reports the paired analyses.

\paragraph{Q2. Selective topology-aware modulation.}
\label{sec:r1-gates}
PIANO leads the displayed Springs baselines at both stiffnesses
(Table~\ref{tab:r1-controlled-original}). At weak coupling, removing or
shuffling the closed-walk input or disabling the gate raises MSE from
$5.28$ to $8.85$--$9.12$ in $10^4$ MSE (Figure~\ref{fig:r1-controlled-overview}(d)).
Gate effects are small at strong coupling. The fixed Boltzmann prior reaches
$3.81$ at weak coupling (Appendix~\ref{app:controlled-springs}).
Structural gains on real-data tasks remain uncertain
(Appendices~\ref{app:r1-gates} and~\ref{app:r1-ocean-followups}).

\keepHeadingSpace{6\baselineskip}
\subsection{Transfer and scalability}
\label{sec:r1-comparisons}

Table~\ref{tab:r1-transfer-main} summarises radar forecasting, and
Table~\ref{tab:r1-baselines} compares graph processors on Ocean, EngRAD and
PubMed. The processor comparisons share the task interface, with
model-specific configurations given in Appendix~\ref{app:r1-settings}.

\begin{table}[t]\centering\footnotesize
\setlength{\tabcolsep}{3pt}
\textit{SEVIR ($5\to2$ frames, window split)}\par\smallskip
\begin{tabular*}{\linewidth}{@{\extracolsep{\fill}}lrccc@{}}\toprule
Model & Params & $10^3$MSE$\downarrow$ & CSI@0.5$\uparrow$ & CSI@0.7$\uparrow$\\\midrule
\multicolumn{5}{@{}l}{\textit{CNN/Transformer models}}\\
\vencite{SimVP}{simvp2022}{CVPR 2022} & 309K & 5.72\pmv{0.23} & 0.6653\pmv{0.0371} & 0.6869\pmv{0.0449}\\
\vencite{Earthformer}{earthformer2022}{NeurIPS 2022} & 2.0M & 6.52\pmv{0.50} & 0.6406\pmv{0.0438} & 0.6506\pmv{0.0592}\\
Latent CNN-only & 69.6K & 5.80\pmv{0.04} & 0.7190\pmv{0.0006} & 0.7418\pmv{0.0008}\\\midrule
\multicolumn{5}{@{}l}{\textit{Graph ODE models}}\\
\vencite{CGNN}{xhonneux2020cgnn}{ICML 2020} & 61.3K & 5.89\pmv{0.14} & 0.7115\pmv{0.0126} & 0.7382\pmv{0.0050}\\
\vencite{STGODE}{stgode2021}{KDD 2021} & 65.4K & 5.87\pmv{0.04} & 0.7171\pmv{0.0016} & 0.7403\pmv{0.0011}\\
\vencite{GRAND}{grand2021}{ICML 2021} & 69.5K & 5.82\pmv{0.03} & 0.7192\pmv{0.0012} & 0.7393\pmv{0.0055}\\
\vencite{HOPE}{DBLP:conf/icml/LuoYHJQJZS23}{ICML 2023} & 65.4K & 5.80\pmv{0.04} & 0.7202\pmv{0.0019} & 0.7420\pmv{0.0015}\\
One-hop Graph ODE & 65.4K & 5.79\pmv{0.05} & 0.7202\pmv{0.0028} & 0.7397\pmv{0.0073}\\
PIANO & 69.9K & \textbf{5.66}\pmv{0.08} & \textbf{0.7273}\pmv{0.0050} & \textbf{0.7423}\pmv{0.0063}\\\bottomrule
\end{tabular*}
\caption{SEVIR forecasting, mean $\pm$ sample SD: MSE uses ten window-split seeds; globally pooled CSI uses five. Bold marks the best displayed means. Full reference comparisons, event-split checks and longer forecasts: Appendix~\ref{app:sevir}.}
\label{tab:r1-transfer-main}
\end{table}

\begin{table}[t]\centering\small
\setlength{\tabcolsep}{3pt}
\begin{tabular}{@{}lccc@{}}\toprule
Method & PubMed & Ocean & EngRAD\\
& Accuracy(\%)$\uparrow$ & Mean ACC$\uparrow$ & Std. MAE$\downarrow$\\\midrule
\multicolumn{4}{@{}l}{\textit{Multi-hop/path models}}\\
\vencite{MixHop}{mixhop2019}{ICML 2019} & 88.976\pmv{0.444} & 0.5118\pmv{0.0010} & 0.4252\pmv{0.0011}\\
\vencite{DReW}{drew2023}{ICML 2023} & 89.480\pmv{0.334} & 0.5238\pmv{0.0010} & 0.4289\pmv{0.0015}\\
\vencite{PathNN-SP}{pathnn2023}{ICML 2023} & 88.699\pmv{0.447} & 0.5206\pmv{0.0009} & 0.4285\pmv{0.0013}\\
\midrule
\multicolumn{4}{@{}l}{\textit{Differential-equation models}}\\
\vencite{PDE-GCN}{pdegcn2021}{NeurIPS 2021} & 86.775\pmv{0.621} & 0.4970\pmv{0.0006} & 0.4225\pmv{0.0011}\\
\vencite{A-DGN}{adgn2023}{ICLR 2023} & 88.808\pmv{0.565} & 0.5131\pmv{0.0009} & 0.4249\pmv{0.0013}\\
\vencite{SWAN}{swan2025}{AAAI 2025} & 88.669\pmv{0.704} & 0.5125\pmv{0.0013} & 0.4252\pmv{0.0014}\\
\vencite{GRAND}{grand2021}{ICML 2021} & 82.893\pmv{0.428} & 0.4597\pmv{0.0014} & \textbf{0.4224}\pmv{0.0012}\\
\vencite{GREAD-BS}{gread2023}{ICML 2023} & 87.008\pmv{0.633} & 0.4620\pmv{0.0010} & 0.4240\pmv{0.0012}\\
PIANO & \textbf{89.645}\pmv{0.534} & \textbf{0.5245}\pmv{0.0013} & 0.4228\pmv{0.0014}\\
\bottomrule\end{tabular}
\caption{Mean $\pm$ sample SD over ten seeds; bold marks the best displayed means. Ocean uses original baseline recipes and PIANO\textquotesingle s separately selected setting. Variants and selection budgets: Appendices~\ref{app:r1-settings} and~\ref{app:r1-ocean-followups}; full comparisons: Appendices~\ref{app:ocean}, \ref{app:static} and~\ref{app:r1-baselines}.}
\label{tab:r1-baselines}
\end{table}

\paragraph{Ocean $\Delta$SLA.}
\label{sec:ocean}
Ocean forecasts four weekly changes in sea-level anomaly from eight
observed weeks on 944 ocean cells. With 43.1K parameters, PIANO reaches
$0.5245\pm0.0013$ Mean ACC under its separately selected recipe, the highest
mean in Table~\ref{tab:r1-baselines}. The matched baseline recipes retain
their original learning rate. In the full reference comparison,
native-grid ConvLSTM reaches $0.547\pm0.004$ Mean ACC (Table~\ref{tab:ocean}).
In the isolated original-recipe audit at batch 16, PIANO trains in $0.790$ s/epoch
and infers in $0.415$ ms per nominal sample, compared with $11.763$ s/epoch and
$6.976$ ms for PathNN-SP (Table~\ref{tab:ocean-runtime}).

\keepHeadingSpace{9\baselineskip}
\paragraph{SEVIR.}
SEVIR predicts two radar frames from five at five-minute cadence.
The 2018 training and validation partitions can share storm events
through different windows. The 2019 test events are held out. PIANO attains
$5.66$ in $10^3$ MSE, below the matched latent CNN-only ($5.80$) and one-hop
ODE ($5.79$) controls, and leads pooled CSI in Table~\ref{tab:r1-transfer-main}.
Graph WaveNet leads the full window-split comparison (Appendix~\ref{app:sevir}),
which also reports event-level and longer-horizon checks. Permuting the
walk-length schedule or replacing it with the validation average worsens four
of five inspected checkpoints (Appendix~\ref{app:sevir-abl}).

\paragraph{EngRAD weather forecasting.}
\label{sec:engrad}
EngRAD~\citep{hdtts2024} forecasts 24 hours from 24 observed hours at
487 locations. Training, validation and test use 2018, 2019 and 2020 data,
respectively, with training-only normalisation. PIANO's standardised MAE of $0.4228\pm0.0014$ is close to GRAND's
$0.4224\pm0.0012$ and PDE-GCN's $0.4225\pm0.0011$
(Table~\ref{tab:r1-baselines}). Appendix~\ref{app:r1-engrad} gives the full comparison.

\keepHeadingSpace{5\baselineskip}
\paragraph{Traffic forecasting.}
PEMS-BAY and METR-LA~\citep{dcrnn2018} evaluate graph processors in a shared temporal architecture. On PEMS-BAY, selected PIANO (28.4K parameters) achieves $1.7583\pm0.0035$ mean MAE, behind DReW ($1.6794\pm0.0028$) and PathNN-SP ($1.7364\pm0.0035$).
MixHop reaches $1.7782\pm0.0014$ with 36.4K parameters. With the original PIANO setting, mean MAE falls from $1.9675$ to
$1.7798$ on PEMS-BAY and from $3.8123$ to $3.4784$ on METR-LA relative to the
graph-free control, with lower error in all three paired seeds on each dataset.
Appendix~\ref{sec:r2-traffic-context} describes the adapters and reports published
forecast references.

\paragraph{Molecular graphs.}
Under the DReW/LRGB training rules, PIANO achieves $0.6577\pm0.0114$ AP on Peptides-func, close to our MixHop-GCN rerun ($0.6639$). DReW-GCN leads the reruns at $0.6828$ AP
(Table~\ref{tab:peptides-native-standard}). On one RTX~8000, PIANO has
$21.1\%$ lower inference latency and $59.8\%$ lower peak training memory
than DReW-GCN, with $9.0\%$ longer training steps and higher peak inference
memory (Table~\ref{tab:peptides-native-resources}).

\paragraph{Static graph learning and scalability.}
On PubMed, PIANO achieves $89.645\pm0.534\%$, the highest mean in
Table~\ref{tab:r1-baselines}. On ogbn-arxiv, gate-off PIANO reaches
$67.50\pm0.33\%$ with 19,500 parameters, second to A-DGN ($68.67\pm0.43\%$)
among eight width-64 methods (Table~\ref{tab:r1-arxiv}). The sparse recursion retains the original edge
support on this 169,343-node graph. Appendix~\ref{app:static} reports the
full static comparisons and component studies.

\label{sec:domain-bias}

\section{Conclusion}
PIANO introduces a state-conditioned walk-length distribution into a continuous graph vector field, providing explicit control over spatial propagation order. Its sparse implementation combines scalable multi-order aggregation with pointwise spatial non-expansiveness and a well-posed nonlinear flow. Expanded comparisons and matched component studies support useful multi-order representations, establish an additional evolving-state feedback benefit on Ocean, and characterize the task-dependent role of structural modulation. These results establish PIANO as a compact and interpretable framework for adaptive continuous-time graph learning.
\label{main-end}
\clearpage
\pdfbookmark[1]{Acknowledgments and statements}{statements}
\subsection*{Acknowledgments}
This work is supported by the Australian Research Council under\\
Australian Laureate Fellowships~FL190100149.

\subsection*{AI use statement}
\label{sec:r1-ai-disclosure}
We used generative AI tools to draft and edit parts of the manuscript,
identify and retrieve relevant literature, help design follow-up experiments,
develop implementation and analysis code, manage experiments, and organise
and interpret results. The authors take responsibility for the final
manuscript, including its claims, numerical results, citations and
implementations.

\subsection*{Reproducibility statement}
The \href{https://github.com/Wei9711/PIANO}{public implementation} includes the
PIANO operators, training examples and tests.
Appendix~\ref{app:theory} gives the assumptions and proofs.
Appendix~\ref{app:implementation} describes the data splits, training and
evaluation procedures, and hyperparameter selection. Algorithms~\ref{alg:piano}--\ref{alg:train}
specify the vector field, forward pass and training loop.
Appendices~\ref{app:controlled}--\ref{app:r1-baselines} report the task-specific
settings, controls and computational limits. The Wave results distinguish
the shared-support benchmark from the source-disjoint controller study
(Appendix~\ref{app:r1-feedback}).

\pdfbookmark[1]{References}{references}

\clearpage
\appendix
\setcounter{topnumber}{4}
\setcounter{bottomnumber}{3}
\setcounter{totalnumber}{6}
\renewcommand{\topfraction}{0.95}
\renewcommand{\bottomfraction}{0.90}
\renewcommand{\textfraction}{0.04}
\renewcommand{\floatpagefraction}{0.75}
\setlength{\floatsep}{6pt plus 1pt minus 1pt}
\setlength{\textfloatsep}{7pt plus 2pt minus 1pt}
\setlength{\intextsep}{6pt plus 1pt minus 1pt}
\setlength{\abovecaptionskip}{3pt}
\setlength{\belowcaptionskip}{0pt}
\setlength{\parskip}{4pt plus 0.5pt minus 0.5pt}
\setlength{\abovedisplayskip}{8pt plus 2pt minus 2pt}
\setlength{\belowdisplayskip}{8pt plus 2pt minus 2pt}
\setlength{\abovedisplayshortskip}{3pt plus 1pt}
\setlength{\belowdisplayshortskip}{4pt plus 1pt minus 1pt}
\makeatletter
\setlength{\@fptop}{0pt}
\setlength{\@fpsep}{6pt plus 1pt}
\setlength{\@fpbot}{0pt plus 1fil}
\makeatother
\let\pianoAppendixSection\section
\renewcommand{\section}{\keepHeadingSpace{8\baselineskip}\pianoAppendixSection}
\let\pianoAppendixSubsection\subsection
\renewcommand{\subsection}{\keepHeadingSpace{4\baselineskip}\pianoAppendixSubsection}
\section{Appendix Guide}
\label{app:guide}

\begin{table}[H]\centering\small
\begin{tabularx}{\linewidth}{@{}l>{\raggedright\arraybackslash}Xr@{}}
\toprule
Appendix & Contents & Page\\
\midrule
\ref{app:guide} & Appendix guide & \pageref{app:guide}\\
\ref{app:theory} & Theoretical analysis and complete proofs & \pageref{app:theory}\\
\ref{app:implementation} & Experimental protocols, datasets, implementation and training recipes & \pageref{app:implementation}\\
\ref{app:controlled} & Controlled mechanism experiments on Graph-wave and Springs, with matched component studies & \pageref{app:controlled}\\
\ref{app:ocean} & Ocean $\Delta$SLA forecasting, efficiency and diagnostics & \pageref{app:ocean}\\
\ref{app:sevir} & SEVIR forecasting, protocol checks and component studies & \pageref{app:sevir}\\
\ref{app:static} & Static graph learning and scalability & \pageref{app:static}\\
\ref{app:r1-baselines} & Weather, traffic and molecular benchmarks, including resource and feasibility results & \pageref{app:r1-baselines}\\
\ref{app:related} & Extended related work & \pageref{app:related}\\
\bottomrule
\end{tabularx}
\caption{Appendix contents in reading order.}
\label{tab:r1-evidence-map}
\end{table}

\section{Theoretical Analysis and Complete Proofs}
\label{app:theory}
This appendix gives the complete arguments for the realized spatial operator,
the nonlinear flow and the frozen-linear transport bound, followed by the
structural separation result and its canonical witness.

\subsection{Mathematical Preliminaries}
\label{app:prelim}
This appendix collects, in self-contained and deliberately elementary terms, the few
mathematical tools used in our proofs. A reader unfamiliar with differential equations
or matrix analysis should be able to follow every proof after this section. Throughout,
$\mathbf{H}\in\mathbb{R}^{N\times d}$ is the latent state ($N$ nodes, $d$ channels) and
$\hat{A}\in\mathbb{R}^{N\times N}$ is the normalised adjacency.

\paragraph{(P1) Two matrix norms.}
For a matrix $X$ we use two sizes. The \emph{Frobenius norm}
$\lVert X\rVert_F=\big(\sum_{ij}X_{ij}^2\big)^{1/2}$ is just the Euclidean length of $X$
read as a long vector. The \emph{spectral (operator) norm}
$\lVert X\rVert_2=\max_{\mathbf v\neq0}\lVert X\mathbf v\rVert_2/\lVert\mathbf v\rVert_2$
is the largest factor by which $X$ can stretch any vector. For compatible matrices $X,Y$
we use the sub-multiplicative inequalities
\begin{equation}
\lVert XY\rVert_F\le\min\big\{\lVert X\rVert_2\,\lVert Y\rVert_F,\;
\lVert X\rVert_F\,\lVert Y\rVert_2\big\},
\qquad
\lVert XY\rVert_2\le\lVert X\rVert_2\,\lVert Y\rVert_2,
\label{eq:submult}
\end{equation}
which say ``the output is at most the stretch factor times the input.'' Both Frobenius
bounds are needed: the first form controls $M_\theta\mathbf{H}$ (left-multiply by an
operator), and the second controls the linear part of channel mixing.

\paragraph{Affine channel map used in the implementation.}
The compact notation $\mathcal W$ in Eq.~\eqref{eq:field} denotes
\begin{equation}
\mathcal W(X):=XW+\mathbf1_N\mathbf q^\top,
\qquad W\in\mathbb R^{d\times d},\quad \mathbf q\in\mathbb R^d,
\label{eq:affine-map}
\end{equation}
which is the implemented \texttt{Linear} layer with bias. If
$\lVert W\rVert_2\le B_W$ and $\lVert\mathbf q\rVert_2\le B_q$, set
$B_0:=\sqrt N\,B_q$. Since
$\lVert\mathbf1_N\mathbf q^\top\rVert_F=\sqrt N\,\lVert\mathbf q\rVert_2$,
\begin{equation}
\begin{aligned}
\lVert\mathcal W(X)-\mathcal W(Y)\rVert_F
&\le B_W\lVert X-Y\rVert_F,\\
\lVert\mathcal W(X)\rVert_F
&\le B_W\lVert X\rVert_F+B_0.
\end{aligned}
\label{eq:affine-bounds}
\end{equation}
Thus the bias cancels in state differences and affects only the additive growth constants, verifying the affine bounds in (A5).

\paragraph{(P2) Symmetric matrices and the spectral norm.}
A real symmetric matrix $S=S^\top$ can be written as $S=U\Lambda U^\top$ where
$U$ is orthogonal ($U^\top U=I$) and $\Lambda=\mathrm{diag}(\lambda_1,\dots,\lambda_N)$
contains its real eigenvalues. Two consequences: (i) for every integer $k\geq 0$, all powers diagonalise in the same
eigenbasis, $S^k=(U\Lambda U^\top)^k=U\Lambda^kU^\top, $ because the inner $U^\top U$
factors cancel; (ii) for a symmetric matrix the spectral norm equals the largest absolute eigenvalue, $\lVert S\rVert_2=\max_i|\lambda_i|$. In our setting, let $B=B^\top$ denote the undirected weighted adjacency after adding
self-loops, with $B_{ij}\ge0$ entrywise. Let $D_{ii}=\sum_jB_{ij}>0$, and define
$\hat{A}=D^{-1/2}BD^{-1/2}$. Then $\hat{A}$ is real symmetric and
$\mathbf{x}^\top(I\pm\hat{A})\mathbf{x}
=\tfrac{1}{2}\sum_{i,j}B_{ij}\big(\tfrac{x_i}{\sqrt{D_{ii}}}\pm\tfrac{x_j}{\sqrt{D_{jj}}}\big)^2\ge0$,
so $-I\preceq\hat{A}\preceq I$ and every eigenvalue lies in $[-1,1]$; consequently
$\lVert\hat A\rVert_2\le1$.
Writing $P=D^{-1}B$ for the corresponding random-walk matrix yields the
similarity $\hat A=D^{1/2}PD^{-1/2}$ and therefore
$\hat A^\ell=D^{1/2}P^\ell D^{-1/2}$ for every $\ell$, which relates the
symmetric and random-walk
propagators~\citep{chung1997spectral,barlow2017random}.

\paragraph{(P3) Lipschitz continuity.}
A map $F$ is \emph{$L$-Lipschitz} if
$\lVert F(x)-F(y)\rVert\le L\lVert x-y\rVert$ for all $x,y$: changing the input by a
little changes the output by at most $L$ times as much. Two rules we use repeatedly:
(i) if $F$ is $L_F$-Lipschitz and $G$ is $L_G$-Lipschitz then the composition $F\circ G$
is $L_FL_G$-Lipschitz (stretch factors multiply); (ii) the softmax map is $1$-Lipschitz
in the Euclidean norm. Its Jacobian
$J=\mathrm{diag}(\mathbf s)-\mathbf s\mathbf s^\top$ is symmetric positive semidefinite
with $\lVert J(z)\rVert_2\le1/2\le1$ (the sharper $1/2$ bound holds globally but we use
the looser constant $1$ for simplicity in our proofs). The implemented GELU activation
satisfies $\sup_z|\sigma'(z)|\le C_{\mathrm{GELU}}\approx1.13$, so (A3) holds with
$L_\sigma=C_{\mathrm{GELU}}$ and $s_0=0$.
For an MLP with affine weight matrices
$W_1,\ldots,W_m$ and globally Lipschitz activations with constants
$L_1,\ldots,L_{m-1}$, one may take
\[
L_\omega
\le
\left(\prod_{\ell=1}^{m}\lVert W_\ell\rVert_2\right)
\left(\prod_{\ell=1}^{m-1}L_\ell\right).
\]
Thus a finite GELU MLP with finite weights is globally Lipschitz, which is the claim
used in (A4).

\paragraph{(P4) Gr\"onwall's inequality.}
This is the workhorse for bounding how fast a quantity can grow along a trajectory. If
$u:[0,T]\to[0,\infty)$ is absolutely continuous and satisfies the differential inequality
$\dot u(t)\le\beta\,u(t)+c$ for almost every $t$, where $\beta>0$ and $c\ge0$, then
\begin{equation}
u(t)\;\le\;\Big(u(0)+\tfrac{c}{\beta}\Big)e^{\beta t}-\tfrac{c}{\beta}
\;\le\;\Big(u(0)+\tfrac{c}{\beta}\Big)e^{\beta t}.
\label{eq:gronwall}
\end{equation}
When $\beta=0$ the bound simplifies to $u(t)\le u(0)+ct$.
Intuitively, the worst case is the matching equality $\dot u=\beta u+c$, whose solution
is the right-hand side; the inequality version can only be smaller. (Proof: let
$v(t)=u(t)+c/\beta$; then $\dot v\le\beta v$, so $\tfrac{d}{dt}(e^{-\beta t}v)\le0$,
hence $e^{-\beta t}v(t)\le v(0)$, which rearranges to Eq.~\eqref{eq:gronwall}.)

\paragraph{(P5) Local existence, uniqueness, and continuation (Picard--Lindel\"of).}
Consider the initial-value problem $\dot{\mathbf H}(t)=f(\mathbf H(t),t)$,
$\mathbf H(0)=\mathbf H_0$. If $f$ is continuous in $t$ and \emph{locally Lipschitz in
$\mathbf H$} (uniformly on compact time intervals), then there exists a unique
\emph{maximal} local solution through $\mathbf H_0$. If the maximal solution remains
in a fixed compact subset as it approaches any finite endpoint not exceeding $T$---for
example, because an a~priori bound prevents finite-time escape---then it extends uniquely
to all of $[0,T]$.
This is exactly the strategy of our proof: Lemma~\ref{lem:apriori} provides the
a~priori bound, preventing escape; Appendix~\ref{app:wellposed} verifies the Lipschitz
condition and applies continuation to obtain a global solution on $[0,T]$.

\paragraph{(P6) The flow propagator and the matrix exponential.}
For a \emph{linear} ODE $\dot{\mathbf h}(t)=M\mathbf h(t)$ with a constant matrix $M$,
the solution is $\mathbf h(T)=\exp(TM)\,\mathbf h(0)$, where the matrix exponential is
the convergent series
$\exp(TM)=\sum_{m=0}^\infty\frac{(TM)^m}{m!}=I+TM+\tfrac{T^2}{2}M^2+\cdots$.
We call $\Pi_T:=\exp(TM)$ the time-$T$ \emph{propagator}: it maps the initial state to
the state at time $T$. Truncating the series at degree $\kappa$ (retaining
$m=0,\dots,\kappa$) gives a polynomial in $M$ of degree at most $\kappa$, and the
remaining tail is small when $\kappa$ is large enough
(Appendix~\ref{app:substitution}).

\paragraph{(P7) Walks, powers, and graph distance.}
For an adjacency-type matrix with nonnegative entries, $[\hat A^{p}]_{ij}$ is the sum of
products of edge weights over all length-$p$ walks from node $i$ to node $j$. Hence if the
shortest path between $i$ and $j$ has length $d_G(i,j)$ (the \emph{graph distance}), then
$[\hat A^{p}]_{ij}=0$ for every $p<d_G(i,j)$: information simply cannot reach across the
graph in fewer hops than the distance. Consequently, a polynomial in $\hat A$ of degree at
most $D$ can couple only node pairs satisfying $d_G(i,j)\le D$; its receptive-field radius
is therefore \emph{at most} $D$ hops.

\paragraph{(P8) Closed walks on the diagonal.}
The entry $(\hat A^{k})_{ii}$ is the total weight of length-$k$ closed walks starting and
ending at node $i$. For a simple, unweighted, \emph{loop-free} adjacency $A$,
$(A^3)_{ii}=2\tau_i$ where $\tau_i$ is the number of triangles containing node $i$.
In our model, however, $\hat{A}$ includes self-loops, so $(\hat A^{k})_{ii}$ also
contains contributions from walks involving self-loops and immediate backtracking;
tree-like nodes may therefore have nonzero length-$k$ closed-walk mass even without
triangles. Triangles contribute \emph{additional} mass beyond this structural baseline.
These diagonal statistics enter the gate score $c_i$ in Eq.~\eqref{eq:gate} and underlie
Proposition~\ref{prop:wl} (where both compared graphs share the same baseline, so
triangle mass still provides the separating signal).

\subsection{Proof of Lemma~\ref{lem:spec} (Spectral Form and Pointwise Non-expansiveness)}
\label{app:spec}
\noindent\textbf{Lemma~\ref{lem:spec}} (Spectral form and pointwise non-expansiveness)\textbf{.}
\emph{Under (A1)--(A2), let $\hat{A}=U\Lambda U^\top$ with
$\Lambda=\mathrm{diag}(\lambda_1,\dots,\lambda_N)$, $\lambda_i\in[-1,1]$. Then for
all $(\mathbf{H},t)$ the path-integral operator Eq.~\eqref{eq:pathint} is the graph
spectral filter
\[
    M_\theta(\mathbf{H},t)=U\,p_{\boldsymbol\alpha}(\Lambda)\,U^\top,
    \qquad p_{\boldsymbol\alpha}(\lambda)=\sum_{k=0}^{L}\alpha_k\,\lambda^{k},
\]
with $\lVert M_\theta(\mathbf{H},t)\rVert_2=\max_i|p_{\boldsymbol\alpha}(\lambda_i)|\le 1$
and $p_{\boldsymbol\alpha}(1)=1$; consequently, every eigenvector of $\hat{A}$ at
$\lambda{=}1$ is preserved by $M_\theta$. For the symmetric normalisation of a nonnegative
undirected graph this is the degree-weighted mode $D^{1/2}\mathbf{1}$, which coincides with
the constant mode only for regular graphs.}

\begin{proof}
\emph{Step 1 (diagonalise $\hat A$).} By (A1), $\hat A$ is real symmetric, so by (P2)
it has an eigendecomposition $\hat A=U\Lambda U^\top$ with $U$ orthogonal and
$\lambda_i\in[-1,1]$.

\emph{Step 2 (powers diagonalise too).} The identity holds for every $k\ge0$.
The $k{=}0$ case is immediate: $\hat{A}^0=I=UIU^\top$. For $k\ge1$, using $U^\top U=I$,
\[
\hat A^k=(U\Lambda U^\top)(U\Lambda U^\top)\cdots(U\Lambda U^\top)
      =U\Lambda^kU^\top ,
\]
because every adjacent $U^\top U$ collapses to the identity. (For example
$\hat A^2=U\Lambda U^\top U\Lambda U^\top=U\Lambda^2U^\top$.)

\emph{Step 3 (assemble the operator).} Substituting into Eq.~\eqref{eq:pathint} and using
linearity,
\begin{align*}
M_\theta=\sum_{k=0}^L\alpha_k\hat A^k
        &=\sum_{k=0}^L\alpha_kU\Lambda^kU^\top\\
        &=U\Big(\sum_{k=0}^L\alpha_k\Lambda^k\Big)U^\top
        =U\,p_{\boldsymbol\alpha}(\Lambda)\,U^\top,
\end{align*}
where $p_{\boldsymbol\alpha}(\Lambda)=\mathrm{diag}\big(p_{\boldsymbol\alpha}(\lambda_1),
\dots,p_{\boldsymbol\alpha}(\lambda_N)\big)$ since $\Lambda$ is diagonal. Thus $M_\theta$
acts on each graph-frequency component by multiplying it by the scalar
$p_{\boldsymbol\alpha}(\lambda_i)$ -- it is a \emph{spectral filter}.

\emph{Step 4 (spectral norm).} $M_\theta$ is symmetric (it is $U(\cdot)U^\top$ with a
diagonal middle), and its eigenvalues are exactly $p_{\boldsymbol\alpha}(\lambda_i)$. By
(P2), $\lVert M_\theta\rVert_2=\max_i|p_{\boldsymbol\alpha}(\lambda_i)|$.

\emph{Step 5 (bound each eigenvalue).} For any $\lambda\in[-1,1]$, the triangle
inequality and $\alpha_k\ge0$ give
\[
|p_{\boldsymbol\alpha}(\lambda)|
=\Big|\sum_{k=0}^L\alpha_k\lambda^k\Big|
\le\sum_{k=0}^L\alpha_k|\lambda|^k
\le\sum_{k=0}^L\alpha_k\cdot1
=1,
\]
where the last step uses $|\lambda|\le1$ (so $|\lambda|^k\le1$) and the simplex
constraint $\sum_k\alpha_k=1$ from (A2). Taking the maximum over $i$ yields
$\lVert M_\theta\rVert_2\le1$.

\emph{Step 6 (preservation of the $\lambda{=}1$ eigenspace).} Evaluating the polynomial at
$\lambda=1$, $p_{\boldsymbol\alpha}(1)=\sum_k\alpha_k1^k=\sum_k\alpha_k=1$. Therefore,
any $\mathbf v_1$ satisfying $\hat{A}\mathbf v_1=\mathbf v_1$ also satisfies
$M_\theta\mathbf v_1=\mathbf v_1$. For $\hat{A}=D^{-1/2}AD^{-1/2}$ where $A$ is nonnegative
and undirected with all degrees positive (guaranteed by self-loops in our setting), one may
take $\mathbf v_1=D^{1/2}\mathbf{1}_N$; this coincides with the constant mode only when the
graph is regular. Since $1\in\sigma(\hat{A})$ for the standard nonnegative normalised
adjacency, the upper bound is attained: $\lVert M_\theta(\mathbf{H},t)\rVert_2=1$.
The bound is therefore tight on the $\lambda=1$ eigenspace, although other spectral
components may be attenuated.
\end{proof}

\noindent\textbf{Why this matters.} For each fixed $(\mathbf{H},t)$, the operator can
re-weight how much signal travels along short versus long paths.
The bound $\lVert M_\theta(\mathbf{H},t)\rVert_2\le1$ makes its action
non-expansive in the Frobenius norm:
\[
\lVert M_\theta(\mathbf{H},t)\mathbf{X}\rVert_F \;\le\;
\lVert M_\theta(\mathbf{H},t)\rVert_2\,\lVert\mathbf{X}\rVert_F \;\le\;
\lVert\mathbf{X}\rVert_F.
\]
Thus the pointwise spatial norm bound holds uniformly in the path order $L$.
The Lipschitz analysis in Theorem~\ref{thm:wellposed} further controls the dependence
of the full state-adaptive flow on $\mathbf H$.

\subsection{Lipschitz Path-Attention}
\label{app:lipalpha}
\begin{lemma}[Lipschitz path-attention]
\label{lem:lipalpha}
Under \emph{(A4)}, for all $t\in[0,T]$ and all
$\mathbf{H}_1,\mathbf{H}_2\in\mathbb{R}^{N\times d}$,
\[
\lVert\boldsymbol{\alpha}(\mathbf{H}_1,t)-\boldsymbol{\alpha}(\mathbf{H}_2,t)\rVert_2
\;\le\;L_\alpha\,\lVert\mathbf{H}_1-\mathbf{H}_2\rVert_F,
\qquad\text{where one may take }L_\alpha=\frac{L_\omega}{\sqrt{N}}.
\]
Thus, $\boldsymbol{\alpha}(\cdot,t)$ is Lipschitz in $\mathbf{H}$ uniformly over
$t\in[0,T]$.
\end{lemma}

\begin{proof}
The path weights are the composition
$\boldsymbol\alpha(\mathbf H,t)=\mathrm{softmax}\big(\mathrm{MLP}_\omega[\,
\mathrm{pool}(\mathbf H)\,\Vert\,\tau(t)\,]\big)$. We bound the Lipschitz constant of
each factor with respect to $\mathbf{H}$ and multiply (rule (P3)i).

\emph{Step 1 (pooling).} The readout is the node mean
$\mathrm{pool}(\mathbf H)=\tfrac1N\sum_{i=1}^N\mathbf h_i$. We want to relate the
change in this $d$-dimensional mean to the Frobenius-norm change in the full
$N\times d$ matrix. First, by the triangle inequality (the norm of a sum is at most
the sum of norms):
\[
\big\lVert\mathrm{pool}(\mathbf H_1)-\mathrm{pool}(\mathbf H_2)\big\rVert_2
\;=\;\frac1N\Big\lVert\sum_{i=1}^N(\mathbf h_{1,i}-\mathbf h_{2,i})\Big\rVert_2
\;\le\;\frac1N\sum_{i=1}^N\lVert\mathbf h_{1,i}-\mathbf h_{2,i}\rVert_2.
\]
Next, Cauchy--Schwarz converts the sum of $N$ scalars into a root-sum-of-squares
(i.e.\ $\sum_{i=1}^N a_i \le \sqrt{N}\,(\sum_{i=1}^N a_i^2)^{1/2}$ for any
$a_i\ge0$). Applying this with $a_i=\lVert\mathbf h_{1,i}-\mathbf h_{2,i}\rVert_2$:
\[
\frac1N\sum_{i=1}^N\lVert\mathbf h_{1,i}-\mathbf h_{2,i}\rVert_2
\;\le\;\frac{\sqrt{N}}{N}\Big(\sum_{i=1}^N\lVert\mathbf h_{1,i}-\mathbf h_{2,i}\rVert_2^2\Big)^{1/2}
\;=\;\frac{1}{\sqrt N}\lVert\mathbf H_1-\mathbf H_2\rVert_F,
\]
where the last equality uses the definition of the Frobenius norm:
$\lVert\mathbf H_1-\mathbf H_2\rVert_F^2=\sum_{i=1}^N\lVert\mathbf h_{1,i}-\mathbf h_{2,i}\rVert_2^2$.
So pooling is $\tfrac1{\sqrt N}$-Lipschitz (equality when all row differences are identical).

\emph{Step 1b (concatenation with $\tau(t)$).} For fixed $t$, the concatenation
$[\,\mathrm{pool}(\mathbf H_1)\,\Vert\,\tau(t)\,]$ differs from
$[\,\mathrm{pool}(\mathbf H_2)\,\Vert\,\tau(t)\,]$ only in the pool component:
$\lVert[\,\mathrm{pool}(\mathbf H_1)\,\Vert\,\tau(t)\,]-[\,\mathrm{pool}(\mathbf H_2)
\,\Vert\,\tau(t)\,]\rVert_2 = \lVert\mathrm{pool}(\mathbf H_1)-\mathrm{pool}(\mathbf
H_2)\rVert_2$. Thus, for fixed $t$, appending the unchanged vector $\tau(t)$ preserves
distances between the pooled representations and introduces no additional Lipschitz factor.

\emph{Step 2 (the MLP).} By (A4), $\mathrm{MLP}_\omega$ is $L_\omega$-Lipschitz.

\emph{Step 3 (softmax).}
We need to show that the softmax function does not stretch distances.
For $\mathbf{s}=\operatorname{softmax}(\mathbf{z})$, its Jacobian is
\[
J(\mathbf{z})
=
\operatorname{diag}(\mathbf{s})-\mathbf{s}\mathbf{s}^{\top}.
\]
We bound the eigenvalues of $J$ through its quadratic form. For any
$\mathbf{v}$,
\[
\begin{aligned}
\mathbf{v}^{\top}J\mathbf{v}
&=
\mathbf{v}^{\top}\operatorname{diag}(\mathbf{s})\mathbf{v}
-
\mathbf{v}^{\top}\mathbf{s}\mathbf{s}^{\top}\mathbf{v}\\
&=
\sum_i s_i v_i^2
-
\left(\sum_i s_i v_i\right)^2\\
&=
\operatorname{Var}_{\mathbf{s}}(v)
\geq 0.
\end{aligned}
\]
Here,
$\mathbf{v}^{\top}\operatorname{diag}(\mathbf{s})\mathbf{v}
=\sum_i s_i v_i^2$ and
$\mathbf{v}^{\top}\mathbf{s}\mathbf{s}^{\top}\mathbf{v}
=(\mathbf{s}^{\top}\mathbf{v})^2$.
Because $s_i\geq0$ and $\sum_i s_i=1$, we may interpret
$\mathbf{s}$ as a probability distribution over the values $v_i$.
Thus the expression is their weighted variance and is non-negative. For the upper bound:
\[
\mathbf v^\top J\mathbf v
\;\le\;\sum_i s_i v_i^2
\;\le\;\sum_i v_i^2=\lVert\mathbf v\rVert_2^2,
\]
where the first inequality drops the non-negative $(\mathbb{E}[v])^2$ term, and the
second uses $s_i\le 1$. Since $0\preceq J(\mathbf z)\preceq I$, we have
$\lVert J(\mathbf z)\rVert_2\le1$ for every $\mathbf z$.
For any $\mathbf z_1,\mathbf z_2$, the fundamental theorem of calculus
applied along the line segment joining them gives
\[
\mathrm{softmax}(\mathbf z_1)-\mathrm{softmax}(\mathbf z_2)
=
\int_0^1
J\!\left(\mathbf z_2+r(\mathbf z_1-\mathbf z_2)\right)
(\mathbf z_1-\mathbf z_2)\,dr.
\]
Therefore,
\[
\begin{aligned}
\lVert
\mathrm{softmax}(\mathbf z_1)
-
\mathrm{softmax}(\mathbf z_2)
\rVert_2
&\le
\int_0^1
\left\|
J\!\left(\mathbf z_2+r(\mathbf z_1-\mathbf z_2)\right)
\right\|_2
\lVert\mathbf z_1-\mathbf z_2\rVert_2\,dr\\
&\le
\lVert\mathbf z_1-\mathbf z_2\rVert_2.
\end{aligned}
\]
Hence softmax is $1$-Lipschitz in $\ell_2$.

\emph{Step 4 (composition).}
For any $\mathbf H_1,\mathbf H_2\in\mathbb R^{N\times d}$ and any $t\in[0,T]$,
combining the bounds above yields
\[
\begin{aligned}
&\lVert\boldsymbol\alpha(\mathbf H_1,t)-\boldsymbol\alpha(\mathbf H_2,t)\rVert_2\\
&\quad\le
\lVert\mathrm{MLP}_\omega[\,\mathrm{pool}(\mathbf H_1)\Vert\tau(t)\,]
-\mathrm{MLP}_\omega[\,\mathrm{pool}(\mathbf H_2)\Vert\tau(t)\,]\rVert_2
&&\text{(softmax is $1$-Lip)}\\
&\quad\le
L_\omega\,\lVert[\,\mathrm{pool}(\mathbf H_1)\Vert\tau(t)\,]
-[\,\mathrm{pool}(\mathbf H_2)\Vert\tau(t)\,]\rVert_2
&&\text{(MLP is $L_\omega$-Lip)}\\
&\quad=
L_\omega\,\lVert\mathrm{pool}(\mathbf H_1)-\mathrm{pool}(\mathbf H_2)\rVert_2
&&\text{($\tau(t)$ cancels)}\\
&\quad\le
\frac{L_\omega}{\sqrt N}\,\lVert\mathbf H_1-\mathbf H_2\rVert_F.
&&\text{(pool is $\tfrac{1}{\sqrt N}$-Lip)}
\end{aligned}
\]
Since none of the constants depend on $t$, one may take
$L_\alpha=L_\omega/\sqrt{N}$ as a valid uniform Lipschitz constant.
\end{proof}

\noindent\textbf{Why this matters.}
The path weights $\boldsymbol{\alpha}$ vary with the evolving state
$\mathbf H$, but Lemma~\ref{lem:lipalpha} shows that this dependence is
controlled: a small perturbation of the node features can change the
hop-weight distribution by at most a proportional amount. In particular,
using $\lVert\hat A^k\rVert_2\le 1$ for all $k$,
\[
\begin{aligned}
\big\lVert
M_\theta(\mathbf H_1,t)-M_\theta(\mathbf H_2,t)
\big\rVert_2
&=
\left\lVert
\sum_{k=0}^{L}
\big(
\alpha_k(\mathbf H_1,t)-\alpha_k(\mathbf H_2,t)
\big)\hat A^k
\right\rVert_2\\
&\le
\sum_{k=0}^{L}
\left|
\alpha_k(\mathbf H_1,t)-\alpha_k(\mathbf H_2,t)
\right|
\lVert\hat A^k\rVert_2\\
&\le
\sum_{k=0}^{L}
\left|
\alpha_k(\mathbf H_1,t)-\alpha_k(\mathbf H_2,t)
\right|\\
&\le
\sqrt{L+1}\,
\big\lVert
\boldsymbol{\alpha}(\mathbf H_1,t)
-
\boldsymbol{\alpha}(\mathbf H_2,t)
\big\rVert_2\\
&\le
\sqrt{L+1}\,L_\alpha
\lVert\mathbf H_1-\mathbf H_2\rVert_F.
\end{aligned}
\]
Thus, the state-adaptive operator itself varies Lipschitz-continuously with
the state. This is a key ingredient in bounding the Lipschitz constant
$L_f$ of the full vector field and establishing the well-posedness result
in Theorem~\ref{thm:wellposed}.

\paragraph{Transport and controller sensitivity in the adaptive map.}
For $\Psi_t(\mathbf H)=M_\theta(\mathbf H,t)\mathbf H$, at differentiability points,
\[
D\Psi_t(\mathbf H)[Z]
=M_\theta(\mathbf H,t)Z
+\sum_{k=0}^{L}D\alpha_k(\mathbf H,t)[Z]\,\hat A^k\mathbf H.
\]
The first term transports perturbations through the realized finite-order graph operator;
the second describes how the pooled controller adjusts that operator. Node-wise mean
pooling enters the latter through $N^{-1}\sum_i Z_i$. A nonlinear radius analysis
therefore requires separate control of spatial transport and this coefficient sensitivity.
Theorem~\ref{thm:substitution} characterizes frozen linear transport, while
Theorem~\ref{thm:wellposed} controls the complete adaptive flow, including coefficient,
channel-map and gate dependence.

\subsection{A Priori Trajectory Bound}
\label{app:apriori}
\begin{lemma}[A priori bound]
\label{lem:apriori}
Under \emph{(A1)--(A5)}, let $\beta:=L_\sigma B_W+\delta$,
$c_0:=L_\sigma B_0+s_0\sqrt{Nd}$, and
$\psi_\beta(t):=(e^{\beta t}-1)/\beta$ for $\beta>0$, with $\psi_0(t):=t$. Then
any local solution defined on $[0,t_\ast]\subseteq[0,T]$ satisfies
\[
\lVert\mathbf H(t)\rVert_F
\le e^{\beta t}\lVert\mathbf H(0)\rVert_F+c_0\,\psi_\beta(t)
\le R_T
\]
for every $t\in[0,t_\ast]$, where
$R_T=e^{\beta T}\lVert\mathbf H(0)\rVert_F+c_0\,\psi_\beta(T)$.
\end{lemma}

\begin{proof}

\emph{Step 1 (start from the full vector field).}
From Eq.~\eqref{eq:field},
\[
f_\theta(\mathbf H,t)
=\boldsymbol\gamma\odot\sigma\!\big(
\mathcal W(M_\theta(\mathbf H,t)\,\mathbf H)\big)
-\delta\,\mathbf H.
\]
Since $L_\sigma\ge0$, $B_W\ge0$, and $\delta\ge0$, we have
$\beta=L_\sigma B_W+\delta\ge0$; the two cases $\beta>0$ and $\beta=0$ are handled
separately in Step~6.

For any $\mathbf X\in\mathbb R^{N\times d}$,
\[
\lVert\boldsymbol\gamma\odot\mathbf X\rVert_F^2
=\sum_{i=1}^N\gamma_i^2\lVert\mathbf x_i\rVert_2^2
\le\sum_{i=1}^N\lVert\mathbf x_i\rVert_2^2
=\lVert\mathbf X\rVert_F^2,
\]
because $0<\gamma_i<1$. Hence the gate cannot enlarge the Frobenius norm.
Applying this fact and the triangle inequality to the complete vector field gives
\[
\lVert f_\theta(\mathbf H,t)\rVert_F
\le\lVert\sigma\!\big(\mathcal W(M_\theta(\mathbf H,t)\,\mathbf H)\big)\rVert_F
+\delta\lVert\mathbf H\rVert_F.
\]

\emph{Step 2 (bound the nonlinear term).}
Recall from (A3) that $\sigma$ is applied entrywise with two properties:
(i)~it is $L_\sigma$-Lipschitz, so $|\sigma(z)-\sigma(0)|\le L_\sigma|z|$ for every
scalar $z$; (ii)~its value at zero satisfies $|\sigma(0)|=s_0<\infty$.
Thus $|\sigma(z)|\le L_\sigma|z|+s_0$ entrywise. Writing $z_{ij}$ for the
entries of $\mathbf Z$, the Euclidean triangle inequality gives
\begin{equation}
\begin{aligned}
\lVert\sigma(\mathbf Z)\rVert_F
&=
\left(\sum_{i=1}^{N}\sum_{j=1}^{d}|\sigma(z_{ij})|^2\right)^{1/2}\\
&\le
\left(\sum_{i=1}^{N}\sum_{j=1}^{d}
       (L_\sigma|z_{ij}|+s_0)^2\right)^{1/2}\\
&\le
L_\sigma\left(\sum_{i=1}^{N}\sum_{j=1}^{d}|z_{ij}|^2\right)^{1/2}
+s_0\left(\sum_{i=1}^{N}\sum_{j=1}^{d}1\right)^{1/2}\\
&=
L_\sigma\lVert\mathbf Z\rVert_F+s_0\sqrt{Nd}.
\end{aligned}
\label{eq:activation-bound}
\end{equation}
for every $\mathbf Z\in\mathbb R^{N\times d}$. For the implemented GELU activation,
$\sigma(0)=0$, so $s_0=0$ and the second term vanishes. Applying this bound with
$\mathbf Z=\mathcal W(M_\theta(\mathbf H,t)\mathbf H)$ gives
\[
\lVert\sigma\!\big(\mathcal W(M_\theta(\mathbf H,t)\mathbf H)\big)\rVert_F
\le L_\sigma\lVert\mathcal W(M_\theta(\mathbf H,t)\mathbf H)\rVert_F
+s_0\sqrt{Nd}.
\]

\emph{Step 3 (bound graph propagation and affine channel mixing).}
By Lemma~\ref{lem:spec} and the affine bound in (A5),
\begin{equation}
\begin{aligned}
\lVert\mathcal W(M_\theta(\mathbf H,t)\mathbf H)\rVert_F
&\le
B_W\underbrace{\lVert M_\theta(\mathbf H,t)\rVert_2}_{\le\,1}
\lVert\mathbf H\rVert_F+B_0\\
&\le B_W\lVert\mathbf H\rVert_F+B_0.
\end{aligned}
\label{eq:prop-bound}
\end{equation}

\emph{Step 4 (assemble a bound on the vector field).}
Combining Steps 1--3 and writing $\beta:=L_\sigma B_W+\delta$ yields
\begin{equation}
\lVert f_\theta(\mathbf H,t)\rVert_F
\le L_\sigma B_W\lVert\mathbf H\rVert_F+c_0+\delta\lVert\mathbf H\rVert_F
=\beta\lVert\mathbf H\rVert_F+c_0.
\label{eq:field-growth}
\end{equation}

\emph{Step 5 (regularised state norm).}
The Frobenius norm is not differentiable at $\mathbf H=0$, so for $\varepsilon>0$ define
\begin{equation}
u_\varepsilon(t):=\sqrt{\lVert\mathbf H(t)\rVert_F^2+\varepsilon^2}.
\label{eq:regularised-state-norm}
\end{equation}
Writing $\dot{\mathbf H}:=d\mathbf H/dt$, differentiating by the chain rule, and
then bounding successively gives
\[
\begin{aligned}
\dot u_\varepsilon(t)
&=
\frac{1}{2u_\varepsilon(t)}
\frac{d}{dt}\lVert\mathbf H(t)\rVert_F^2\\
&=
\frac{\langle\mathbf H(t),\dot{\mathbf H}(t)\rangle_F}{u_\varepsilon(t)}
&&\text{(since $\tfrac{d}{dt}\lVert X\rVert_F^2=2\langle X,\dot X\rangle_F$)}\\
&\le
\underbrace{\frac{\lVert\mathbf H(t)\rVert_F}{u_\varepsilon(t)}}_{\le\,1}\,
\underbrace{\lVert\dot{\mathbf H}(t)\rVert_F}_{=\,\lVert f_\theta(\mathbf H,t)\rVert_F}
&&\text{(Cauchy--Schwarz: $\langle X,Y\rangle_F\le\lVert X\rVert_F\lVert Y\rVert_F$)}\\
&\le\lVert f_\theta(\mathbf H(t),t)\rVert_F
&&\text{(since $\lVert\mathbf H\rVert_F\le u_\varepsilon$ and $\dot{\mathbf H}=f_\theta$)}\\
&\le\beta\lVert\mathbf H(t)\rVert_F+c_0
&&\text{(Step~4)}\\
&\le\beta\,u_\varepsilon(t)+c_0.
&&\text{(Eq.~\eqref{eq:regularised-state-norm} and $\beta\ge0$)}
\end{aligned}
\]

\emph{Step 6 (Gr\"onwall and removal of regularisation).}
We have established $\dot u_\varepsilon(t)\le\beta\,u_\varepsilon(t)+c_0$.
Gr\"onwall's inequality (P4) states: if $u\ge0$ satisfies $\dot u\le\beta u+c_0$ with
$\beta>0$, then $u(t)\le e^{\beta t}u(0)+(c_0/\beta)(e^{\beta t}-1)$.
Applying this gives
\[
u_\varepsilon(t)
\le e^{\beta t}\,u_\varepsilon(0)+\frac{c_0}{\beta}(e^{\beta t}-1)
= e^{\beta t}\,u_\varepsilon(0)+c_0\,\psi_\beta(t),
\]
where $\psi_\beta(t):=(e^{\beta t}-1)/\beta$ as defined in the lemma statement.
If $\beta=0$, then $\dot u_\varepsilon(t)\le c_0$ directly integrates to
$u_\varepsilon(t)\le u_\varepsilon(0)+c_0t$, which matches the convention
$\psi_0(t):=t$ (the continuous limit of $(e^{\beta t}-1)/\beta$ as $\beta\to0$).
Letting $\varepsilon\downarrow0$ (so that
$u_\varepsilon(0)=\sqrt{\lVert\mathbf H(0)\rVert_F^2+\varepsilon^2}
\to\lVert\mathbf H(0)\rVert_F$) yields
\[
\lVert\mathbf H(t)\rVert_F
\le e^{\beta t}\lVert\mathbf H(0)\rVert_F+c_0\,\psi_\beta(t)
\le R_T
\]
for every $t$ in the solution's interval of existence. Thus the state norm stays
bounded by $R_T$ for as long as the solution exists within $[0,T]$.
\end{proof}

\noindent\textbf{Why this matters.}
This estimate guarantees that the solution cannot blow up before time $T$: for
as long as the local solution exists in $[0,T]$, its norm remains bounded by
$R_T$. Once Theorem~\ref{thm:wellposed} establishes that the vector field is
continuous in $t$ and locally Lipschitz in $\mathbf H$, the continuation result
(P5) extends the unique local solution to the entire interval $[0,T]$.
Thus, the solution exists throughout the required integration horizon, with
$R_T$ providing an explicit upper bound on its magnitude.

\subsection{Proof of Theorem~\ref{thm:wellposed}
(Well-posed Continuous Flow)}
\label{app:wellposed}

\noindent\textbf{Theorem~\ref{thm:wellposed}}
(Well-posed continuous flow)\textbf{.}
\emph{Under (A1)--(A5), Eq.~\eqref{eq:ode} has a unique solution on every finite
interval $[0,T]$ from every initial state $\mathbf H_0$. The associated time-$T$
flow map $\Phi_T:\mathbb R^{N\times d}\to\mathbb R^{N\times d}$,
$\mathbf H_0\mapsto\mathbf H(T;\mathbf H_0)$, is a homeomorphism. Moreover, the
restriction of $\Phi_T$ to every bounded initial-state set is bi-Lipschitz onto its
image: for each finite radius $R_0$, let
$\mathcal B_{R_0}:=\{\mathbf H_0:\lVert\mathbf H_0\rVert_F\le R_0\}$.
There exists a finite $C_{T,R_0}\ge1$ such that, whenever
$\mathbf H_{0,1},\mathbf H_{0,2}\in\mathcal B_{R_0}$,
\[
C_{T,R_0}^{-1}\lVert\mathbf H_{0,1}-\mathbf H_{0,2}\rVert_F
\le
\lVert\Phi_T(\mathbf H_{0,1})-\Phi_T(\mathbf H_{0,2})\rVert_F
\le
C_{T,R_0}\lVert\mathbf H_{0,1}-\mathbf H_{0,2}\rVert_F.
\]
Thus the exact flow has controlled forward and inverse state sensitivity on bounded sets.}

\medskip
\noindent\textbf{Explicit constants.}
Fix $\mathbf H_0$, let $R_T(\mathbf H_0)$ be its a priori state bound from
Lemma~\ref{lem:apriori}, and write $R_T:=R_T(\mathbf H_0)$. Uniformly over
$t\in[0,T]$, the vector field $f_\theta(\cdot,t)$ is Lipschitz on
$\{\lVert\mathbf H\rVert_F\le R_T\}$ with the admissible constant
\begin{equation}
L_f
:=
L_\sigma B_W
\bigl(1+\sqrt{L+1}\,L_\alpha R_T\bigr)
+
S_TL_\gamma+\delta,
\label{eq:lipconst}
\end{equation}
where
\[
S_T:=L_\sigma\bigl(B_WR_T+B_0\bigr)+s_0\sqrt{Nd},
\qquad
L_\gamma
:=
\frac14
\left(
|a|\sqrt{L+1}\,L_\alpha+|b|
\right).
\]

\begin{proof}
Fix $t\in[0,T]$ and
$\mathbf H_1,\mathbf H_2\in\{\lVert\mathbf H\rVert_F\le R_T\}$.
To simplify notation within the Lipschitz calculation, write
\[
M_j:=M_\theta(\mathbf H_j,t),
\qquad
\boldsymbol\alpha_j
:=
\boldsymbol\alpha(\mathbf H_j,t),
\qquad
\Delta\mathbf H:=\mathbf H_1-\mathbf H_2.
\]
We also retain the growth constants
$\beta:=L_\sigma B_W+\delta$ and
$c_0:=L_\sigma B_0+s_0\sqrt{Nd}$ from
Lemma~\ref{lem:apriori}.
All constants obtained below are independent of $t$, so the final bound
is uniform over $t\in[0,T]$.

\emph{Step 1 (the state-adaptive propagation map).}
Define
\[
\Psi_t(\mathbf H):=M_\theta(\mathbf H,t)\mathbf H.
\]
Because the operator itself depends on the state, we add and subtract
$M_1\mathbf H_2$:
\begin{equation}
\begin{aligned}
\Psi_t(\mathbf H_1)-\Psi_t(\mathbf H_2)
&=
M_1\mathbf H_1-M_2\mathbf H_2\\
&=
M_1\mathbf H_1-M_1\mathbf H_2+M_1\mathbf H_2-M_2\mathbf H_2\\
&=
\underbrace{M_1(\mathbf H_1-\mathbf H_2)}_{\text{variation of state under fixed operator}}
+
\underbrace{(M_1-M_2)\mathbf H_2}_{\text{variation of the operator}}.
\end{aligned}
\label{eq:psi-decomposition}
\end{equation}

\emph{Step 2 (variation under a fixed operator).}
By Lemma~\ref{lem:spec},
$\lVert M_1\rVert_2\le1$. Hence
\begin{equation}
\begin{aligned}
\lVert M_1(\mathbf H_1-\mathbf H_2)\rVert_F
&\le
\lVert M_1\rVert_2
\lVert\mathbf H_1-\mathbf H_2\rVert_F\\
&\le
\lVert\Delta\mathbf H\rVert_F.
\end{aligned}
\label{eq:fixed-operator-variation}
\end{equation}

\emph{Step 3 (variation of the operator).}
By definition of the path-integral operator
(Eq.~\eqref{eq:pathint}),
\[
M_j
=
M_\theta(\mathbf H_j,t)
=
\sum_{k=0}^{L}\alpha_{j,k}\,\hat A^k,
\qquad j=1,2.
\]
Subtracting therefore gives
\[
M_1-M_2
=
\sum_{k=0}^{L}
\bigl(\alpha_{1,k}-\alpha_{2,k}\bigr)\hat A^k.
\]
The triangle inequality and
$\lVert\hat A^k\rVert_2\le1$
(since $\lVert\hat A\rVert_2\le1$ by (A1), so
$\lVert\hat A^k\rVert_2\le\lVert\hat A\rVert_2^k\le1$)
then give
\begin{equation}
\begin{aligned}
\lVert M_1-M_2\rVert_2
&\le
\sum_{k=0}^{L}
|\alpha_{1,k}-\alpha_{2,k}|
\lVert\hat A^k\rVert_2
&&\text{(triangle inequality)}\\
&\le
\left(\sum_{k=0}^{L}|\alpha_{1,k}-\alpha_{2,k}|^2\right)^{1/2}
\left(\sum_{k=0}^{L}\lVert\hat A^k\rVert_2^2\right)^{1/2}
&&\text{(Cauchy--Schwarz)}\\
&\le
\sqrt{L+1}\,
\lVert\boldsymbol\alpha_1-\boldsymbol\alpha_2\rVert_2
&&\text{(since $\lVert\hat A^k\rVert_2\le1$)}\\
&\le
\sqrt{L+1}\,L_\alpha
\lVert\Delta\mathbf H\rVert_F
&&\text{(Lemma~\ref{lem:lipalpha})}.
\end{aligned}
\label{eq:M-diff-lip}
\end{equation}

Because $\mathbf H_1$ and $\mathbf H_2$ are restricted to
$\{\lVert\mathbf H\rVert_F\le R_T\}$, we have
$\lVert\mathbf H_2\rVert_F\le R_T$. Therefore,
\begin{equation}
\begin{aligned}
\lVert(M_1-M_2)\mathbf H_2\rVert_F
&\le
\lVert M_1-M_2\rVert_2
\lVert\mathbf H_2\rVert_F\\
&\le
\sqrt{L+1}\,L_\alpha R_T
\lVert\Delta\mathbf H\rVert_F.
\end{aligned}
\label{eq:adaptive-operator-variation}
\end{equation}

Applying the triangle inequality to Eq.~\eqref{eq:psi-decomposition} and
substituting Eqs.~\eqref{eq:fixed-operator-variation}
and~\eqref{eq:adaptive-operator-variation} yields
\begin{equation}
\begin{aligned}
\lVert
\Psi_t(\mathbf H_1)-\Psi_t(\mathbf H_2)
\rVert_F
&\le
\lVert M_1(\mathbf H_1-\mathbf H_2)\rVert_F
+
\lVert(M_1-M_2)\mathbf H_2\rVert_F
&&\text{(triangle inequality)}\\
&\le
\lVert\Delta\mathbf H\rVert_F
+
\sqrt{L+1}\,L_\alpha R_T
\lVert\Delta\mathbf H\rVert_F
&&\text{(Eqs.~\eqref{eq:fixed-operator-variation}
and~\eqref{eq:adaptive-operator-variation})}\\
&=
\bigl(
1+\sqrt{L+1}\,L_\alpha R_T
\bigr)
\lVert\Delta\mathbf H\rVert_F.
\end{aligned}
\label{eq:psi-lip}
\end{equation}

\emph{Step 4 (channel mixing and activation).}
Define
\begin{equation}
s_t(\mathbf H)
:=
\sigma\!\bigl(\mathcal W(\Psi_t(\mathbf H))\bigr)
=
\sigma\!\bigl(\mathcal W(M_\theta(\mathbf H,t)\,\mathbf H)\bigr).
\label{eq:st}
\end{equation}
Because $\sigma$ is entrywise $L_\sigma$-Lipschitz and $\mathcal W$ has Lipschitz
constant $B_W$ by (A5),
\begin{equation}
\begin{aligned}
\lVert s_t(\mathbf H_1)-s_t(\mathbf H_2)\rVert_F
&\le
L_\sigma
\lVert
\mathcal W(\Psi_t(\mathbf H_1))-\mathcal W(\Psi_t(\mathbf H_2))
\rVert_F\\
&\le
L_\sigma B_W
\lVert
\Psi_t(\mathbf H_1)-\Psi_t(\mathbf H_2)
\rVert_F\\
&\le
L_s\lVert\Delta\mathbf H\rVert_F,
\end{aligned}
\label{eq:st-lip}
\end{equation}
where
\[
L_s
:=
L_\sigma B_W
\bigl(
1+\sqrt{L+1}\,L_\alpha R_T
\bigr).
\]

We also need a uniform bound on the magnitude of $s_t(\mathbf H)$.
From Eq.~\eqref{eq:activation-bound} and the affine bound (A5),
\begin{equation}
\begin{aligned}
\lVert s_t(\mathbf H)\rVert_F
&\le
L_\sigma
\lVert\mathcal W(M_\theta(\mathbf H,t)\mathbf H)\rVert_F
+
s_0\sqrt{Nd}
&&\text{(Eq.~\eqref{eq:activation-bound})}\\
&\le
L_\sigma\bigl(B_W\lVert\mathbf H\rVert_F+B_0\bigr)
+
s_0\sqrt{Nd}
&&\text{(Eq.~\eqref{eq:prop-bound} and (A5))}\\
&\le
L_\sigma\bigl(B_WR_T+B_0\bigr)+s_0\sqrt{Nd}
=
S_T
&&\text{(restrict to $\lVert\mathbf H\rVert_F\le R_T$)}.
\end{aligned}
\label{eq:st-bound}
\end{equation}

\emph{Step 5 (Lipschitz continuity of the gate).}
For each node,
\[
\gamma_i(\mathbf H,t)
=
\operatorname{sigmoid}
\left(
a\,c_i(\mathbf H,t)
+
b\lVert\mathbf h_i\rVert_2
+
b_0
\right),
\]
where
\[
c_i(\mathbf H,t)
=
\sum_{k=0}^{L}
\alpha_k(\mathbf H,t)(\hat A^k)_{ii}.
\]

First, since
\[
|(\hat A^k)_{ii}|
=
|\mathbf e_i^\top\hat A^k\mathbf e_i|
\le
\lVert\hat A^k\rVert_2
\le1,
\]
Replacing $\lVert\hat A^k\rVert_2$ by $|(\hat A^k)_{ii}|$ in the
Cauchy--Schwarz argument of Eq.~\eqref{eq:M-diff-lip} yields
\[
\begin{aligned}
|c_i(\mathbf H_1,t)-c_i(\mathbf H_2,t)|
&=
\left|
\sum_{k=0}^{L}
(\alpha_{1,k}-\alpha_{2,k})(\hat A^k)_{ii}
\right|\\
&\le
\sqrt{L+1}\,
\lVert\boldsymbol\alpha_1-\boldsymbol\alpha_2\rVert_2\\
&\le
\sqrt{L+1}\,L_\alpha
\lVert\Delta\mathbf H\rVert_F.
\end{aligned}
\]
This bound holds for every node $i$, so taking the maximum over $i$ gives
\begin{equation}
\lVert
c(\mathbf H_1,t)-c(\mathbf H_2,t)
\rVert_\infty
\le
\sqrt{L+1}\,L_\alpha
\lVert\Delta\mathbf H\rVert_F,
\label{eq:c-lip}
\end{equation}
where $\lVert\mathbf x\rVert_\infty:=\max_i|x_i|$ denotes the $\ell_\infty$ norm.
We use $\ell_\infty$ (rather than $\ell_2$ or Frobenius) because the gate is
applied \emph{node-wise}: later we need a uniform control on every
$|\gamma_i|$ difference, and
$\lVert(\boldsymbol\gamma_1-\boldsymbol\gamma_2)\odot s_2\rVert_F
\le\lVert\boldsymbol\gamma_1-\boldsymbol\gamma_2\rVert_\infty\lVert s_2\rVert_F$
is controlled by the max over nodes.

For the node-norm term $\lVert\mathbf h_i\rVert_2$, the reverse triangle inequality gives
\[
\begin{aligned}
\left|
\lVert\mathbf h_{1,i}\rVert_2
-
\lVert\mathbf h_{2,i}\rVert_2
\right|
&\le
\lVert\mathbf h_{1,i}-\mathbf h_{2,i}\rVert_2\\
&\le
\lVert\Delta\mathbf H\rVert_F.
\end{aligned}
\]

Since the scalar sigmoid $\mathrm{sigmoid}(z)=1/(1+e^{-z})$ has derivative
$\mathrm{sigmoid}'(z)=\mathrm{sigmoid}(z)\,(1-\mathrm{sigmoid}(z))\le1/4$
(maximised at $\mathrm{sigmoid}(z)=1/2$), it is $1/4$-Lipschitz. Thus
\[
\begin{aligned}
|\gamma_i(\mathbf H_1,t)-\gamma_i(\mathbf H_2,t)|
&\le
\frac14
\left(
|a|\,
\underbrace{|c_i(\mathbf H_1,t)-c_i(\mathbf H_2,t)|}_{\le\,\sqrt{L+1}\,L_\alpha\lVert\Delta\mathbf H\rVert_F}
+
|b|\,
\underbrace{\left|
\lVert\mathbf h_{1,i}\rVert_2
-
\lVert\mathbf h_{2,i}\rVert_2
\right|}_{\le\,\lVert\Delta\mathbf H\rVert_F}
\right) \\
&\le
\frac14
\left(
|a|\sqrt{L+1}\,L_\alpha
+
|b|
\right)
\lVert\Delta\mathbf H\rVert_F \\
&=
L_\gamma\lVert\Delta\mathbf H\rVert_F,
\end{aligned}
\]
where the admissible gate Lipschitz constant is
\[
L_\gamma
:=
\frac14
\left(
|a|\sqrt{L+1}\,L_\alpha+|b|
\right).
\]
Taking the maximum over nodes gives
\begin{equation}
\lVert
\boldsymbol\gamma(\mathbf H_1,t)
-
\boldsymbol\gamma(\mathbf H_2,t)
\rVert_\infty
\le
L_\gamma\lVert\Delta\mathbf H\rVert_F.
\label{eq:gamma-lip}
\end{equation}

The simplex constraint ensures that the path operator remains
non-expansive and also implies $|c_i(\mathbf H,t)|\le1$. The variation
bound in Eq.~\eqref{eq:c-lip}, however, follows specifically from
Lemma~\ref{lem:lipalpha} and
$\lVert\hat A^k\rVert_2\le1$.

\emph{Step 6 (the gated product and the leak).}
From Eq.~\eqref{eq:field} and the shorthand Eq.~\eqref{eq:st},
\[
f_\theta(\mathbf H,t)
=
\boldsymbol\gamma(\mathbf H,t)\odot s_t(\mathbf H)
-
\delta\mathbf H.
\]
To compare the gated products, add and subtract
$\boldsymbol\gamma_1\odot s_2$:
\[
\begin{aligned}
\boldsymbol\gamma_1\odot s_1
-
\boldsymbol\gamma_2\odot s_2
&=
\boldsymbol\gamma_1\odot s_1
-
\boldsymbol\gamma_1\odot s_2
+
\boldsymbol\gamma_1\odot s_2
-
\boldsymbol\gamma_2\odot s_2\\
&=
\underbrace{\boldsymbol\gamma_1\odot(s_1-s_2)}_{\text{variation of activation under fixed gate}}
+
\underbrace{(\boldsymbol\gamma_1-\boldsymbol\gamma_2)\odot s_2}_{\text{variation of the gate}}.
\end{aligned}
\]
Combining these with the preceding estimates, with $0<\gamma_{1,i}<1$, we get
\[
\begin{aligned}
\lVert
\boldsymbol\gamma_1\odot s_1
-
\boldsymbol\gamma_2\odot s_2
\rVert_F
&\le
\underbrace{\lVert\boldsymbol\gamma_1\odot(s_1-s_2)\rVert_F}_{\le\,\lVert s_1-s_2\rVert_F}
+
\underbrace{\lVert(\boldsymbol\gamma_1-\boldsymbol\gamma_2)\odot s_2\rVert_F}_{\le\,\lVert\boldsymbol\gamma_1-\boldsymbol\gamma_2\rVert_\infty\lVert s_2\rVert_F}\\
&\le
\underbrace{\lVert s_1-s_2\rVert_F}_{\le\,L_s\lVert\Delta\mathbf H\rVert_F\text{ (Eq.~\eqref{eq:st-lip})}}
+
\underbrace{\lVert\boldsymbol\gamma_1-\boldsymbol\gamma_2\rVert_\infty}_{\le\,L_\gamma\lVert\Delta\mathbf H\rVert_F\text{ (Eq.~\eqref{eq:gamma-lip})}}
\cdot
\underbrace{\lVert s_2\rVert_F}_{\le\,S_T\text{ (Eq.~\eqref{eq:st-bound})}}\\
&\le
\bigl(L_s+S_TL_\gamma\bigr)
\lVert\Delta\mathbf H\rVert_F.
\end{aligned}
\]
Finally, since
$f_\theta(\mathbf H,t)=\boldsymbol\gamma(\mathbf H,t)\odot s_t(\mathbf H)-\delta\mathbf H$,
\[
\begin{aligned}
f_\theta(\mathbf H_1,t)-f_\theta(\mathbf H_2,t)
&=
\bigl(\boldsymbol\gamma_1\odot s_1-\boldsymbol\gamma_2\odot s_2\bigr)
-
\delta(\mathbf H_1-\mathbf H_2),
\end{aligned}
\]
and therefore
\[
\begin{aligned}
\lVert
f_\theta(\mathbf H_1,t)
-
f_\theta(\mathbf H_2,t)
\rVert_F
&\le
\lVert\boldsymbol\gamma_1\odot s_1-\boldsymbol\gamma_2\odot s_2\rVert_F
+
\delta\lVert\Delta\mathbf H\rVert_F
&&\text{(triangle inequality)}\\
&\le
\bigl(L_s+S_TL_\gamma\bigr)
\lVert\Delta\mathbf H\rVert_F
+
\delta\lVert\Delta\mathbf H\rVert_F
&&\text{(gated-product bound above)}\\
&=
\bigl(L_s+S_TL_\gamma+\delta\bigr)
\lVert\Delta\mathbf H\rVert_F.
\end{aligned}
\]
Substituting the definition of $L_s$ after Eq.~\eqref{eq:st-lip},
\[
L_s+S_TL_\gamma+\delta
=
L_\sigma B_W
\bigl(1+\sqrt{L+1}\,L_\alpha R_T\bigr)
+S_TL_\gamma+\delta
=L_f.
\]
Hence
\begin{equation}
\lVert f_\theta(\mathbf H_1,t)-f_\theta(\mathbf H_2,t)\rVert_F
\le L_f\lVert\mathbf H_1-\mathbf H_2\rVert_F.
\label{eq:field-lipschitz}
\end{equation}
This proves the uniform Lipschitz estimate Eq.~\eqref{eq:field-lipschitz}
with the admissible constant $L_f$ defined in Eq.~\eqref{eq:lipconst}.

\emph{Step 7 (joint continuity).}
By (A4), $\tau(t)$ is continuous, while the MLP is Lipschitz and hence
continuous. Softmax, matrix products, entrywise activation, node norms,
and sigmoid are also continuous. Their compositions therefore make
$(\mathbf H,t)\mapsto\boldsymbol\alpha(\mathbf H,t)$,
$(\mathbf H,t)\mapsto M_\theta(\mathbf H,t)$,
$(\mathbf H,t)\mapsto\boldsymbol\gamma(\mathbf H,t)$, and
$(\mathbf H,t)\mapsto f_\theta(\mathbf H,t)$ jointly continuous.
In particular,
\[
t\longmapsto
\boldsymbol\alpha(\mathbf H,t),
\quad
t\longmapsto M_\theta(\mathbf H,t),
\quad
t\longmapsto\boldsymbol\gamma(\mathbf H,t),
\]
and $t\mapsto f_\theta(\mathbf H,t)$ are continuous for every
fixed $\mathbf H$.

\emph{Step 8 (existence and uniqueness on $[0,T]$).}
The calculation above applies on every bounded state region, so
$f_\theta$ is locally Lipschitz in $\mathbf H$, uniformly in $t$ on
compact time intervals. Together with continuity in $t$, the local
Picard--Lindel\"of theorem gives a unique local solution through every
initial state.

Lemma~\ref{lem:apriori} shows that this local solution remains uniformly
bounded for as long as it exists in $[0,T]$. The continuation result
(P5) therefore extends it uniquely to the entire interval $[0,T]$.

\emph{Step 9(a) (invertibility via reversed dynamics).}
Recall that $\Phi_T(\mathbf H_0):=\mathbf H(T;\mathbf H_0)$ maps each initial
state to its terminal state at time $T$.
Steps~1--8 guarantee that every initial state produces exactly one
forward trajectory up to time $T$. To prove that $\Phi_T$ is bijective,
it remains to show that every terminal state comes from exactly one initial state.

To invert the flow, run the dynamics backwards from a prescribed terminal
state $\mathbf Y$. If $\mathbf H(t)$ is a forward solution of
Eq.~\eqref{eq:ode} with $\mathbf H(T)=\mathbf Y$, define the
\emph{time-reversed state}
\[
\mathbf X(s)
:=
\mathbf H(T-s),
\qquad s\in[0,T].
\]
Differentiating by the chain rule gives
\[
\begin{aligned}
\dot{\mathbf X}(s)
&=
\frac{d}{ds}\mathbf H(T-s)
=
\dot{\mathbf H}(T-s)\cdot(-1)
=
-\dot{\mathbf H}(T-s)\\
&=
-f_\theta\bigl(\mathbf H(T-s),\,T-s\bigr)
&&\text{(Eq.~\eqref{eq:ode}: $\dot{\mathbf H}(t)=f_\theta(\mathbf H(t),t)$)}\\
&=
-f_\theta\bigl(\mathbf X(s),\,T-s\bigr).
\end{aligned}
\]
This motivates the reversed-time vector field
\[
\widetilde f(\mathbf X,s)
:=
-f_\theta(\mathbf X,T-s),
\qquad s\in[0,T],
\]
so that $\dot{\mathbf X}(s)=\widetilde f(\mathbf X(s),s)$.
The field $\widetilde f$ is continuous in $s$, locally Lipschitz in
$\mathbf X$, and satisfies the same linear-growth estimate as $f_\theta$,
because
\[
\lVert\widetilde f(\mathbf X,s)\rVert_F
=
\lVert f_\theta(\mathbf X,T-s)\rVert_F
\le
\beta\lVert\mathbf X\rVert_F+c_0
\qquad\text{(Eq.~\eqref{eq:field-growth})}.
\]
Hence the reversed initial-value problem
\[
\dot{\mathbf X}(s)=\widetilde f(\mathbf X(s),s),
\qquad
\mathbf X(0)=\mathbf Y,
\]
also has a unique solution on $[0,T]$. Setting
$\mathbf H(0):=\mathbf X(T)$ recovers the unique forward trajectory
satisfying $\mathbf H(T)=\mathbf Y$ (indeed
$\mathbf H(t)=\mathbf X(T-t)$). Thus $\Phi_T$ is bijective.

\emph{Step 9(b) (bi-Lipschitz distance control on bounded sets).}
To quantify how distances change under $\Phi_T$, fix a finite initial-state
radius $R_0\ge0$ and let
$\mathcal B_{R_0}:=\{\mathbf H_0:\lVert\mathbf H_0\rVert_F\le R_0\}$.
For every $\mathbf H_0\in\mathcal B_{R_0}$, substituting
$\lVert\mathbf H_0\rVert_F\le R_0$ into the bound of
Lemma~\ref{lem:apriori} gives the common trajectory radius $R_{T,R_0}$ below.
Using $\beta,c_0$ from that lemma, define
\begin{equation}
\begin{aligned}
R_{T,R_0}
&:=e^{\beta T}R_0+c_0\,\psi_\beta(T),\\
S_{T,R_0}
&:=L_\sigma\bigl(B_WR_{T,R_0}+B_0\bigr)+s_0\sqrt{Nd},\\
L_{f,R_0}
&:=L_\sigma B_W\bigl(1+\sqrt{L+1}L_\alpha R_{T,R_0}\bigr)
+S_{T,R_0}L_\gamma+\delta,\\
C_{T,R_0}
&:=\exp \bigl(L_{f,R_0}T\bigr).
\end{aligned}
\label{eq:bounded-distortion-constants}
\end{equation}
Thus $R_{T,R_0}$ contains every trajectory starting in $\mathcal B_{R_0}$,
$L_{f,R_0}$ is the preceding Lipschitz bound on this common region, and
$C_{T,R_0}$ is the resulting worst-case distance-distortion factor.
For any $\mathbf H_{0,1},\mathbf H_{0,2}\in\mathcal B_{R_0}$, let
$\mathbf H_j(t):=\mathbf H(t;\mathbf H_{0,j})$ and denote their initial and
terminal separations by
\[
\begin{aligned}
D_0&:=\lVert\mathbf H_{0,1}-\mathbf H_{0,2}\rVert_F,\\
D_T&:=\lVert\mathbf H_1(T)-\mathbf H_2(T)\rVert_F
=\lVert\Phi_T(\mathbf H_{0,1})-\Phi_T(\mathbf H_{0,2})\rVert_F.
\end{aligned}
\]
Since both trajectories remain in the common region, the Lipschitz estimate
Eq.~\eqref{eq:field-lipschitz} holds with $L_f=L_{f,R_0}$. To handle the
possible nondifferentiability of the distance at zero, apply the regularised-norm
argument from Step~5 of Appendix~\ref{app:apriori} to
$\Delta\mathbf H(t):=\mathbf H_1(t)-\mathbf H_2(t)$. It gives
$\dot e_\varepsilon(t)\le L_{f,R_0}e_\varepsilon(t)$ for
$e_\varepsilon(t):=\sqrt{\lVert\Delta\mathbf H(t)\rVert_F^2+\varepsilon^2}$.
Gr\"onwall's inequality (P4), with zero additive term, followed by
$\varepsilon\downarrow0$, gives
\[
D_T
\le e^{L_{f,R_0}T}D_0
=C_{T,R_0}D_0,
\]
which is the controlled-expansion bound.

Next run the same trajectories backward using Step~9(a). They traverse the
same common region, now from terminal separation $D_T$ to initial separation
$D_0$. The same Gr\"onwall estimate gives
\[
D_0\le C_{T,R_0}D_T,
\]
which is the no-collapse bound. The forward and backward inequalities are
compatible because $C_{T,R_0}=e^{L_{f,R_0}T}\ge1$: the first limits expansion,
whereas the second limits contraction. For $D_0>0$, together they give
\[
C_{T,R_0}^{-1}
\le
\frac{D_T}{D_0}
\le
C_{T,R_0}.
\]
If $D_0=0$, uniqueness gives $D_T=0$. Thus the flow may expand or contract
distances, but only within this controlled multiplicative range. Substituting
the definitions of $D_0$ and $D_T$ gives the two-sided inequality in
Theorem~\ref{thm:wellposed}; hence the restriction of $\Phi_T$ to every bounded
initial-state set is bi-Lipschitz onto its image.

To make continuity of the inverse explicit, fix a terminal radius
$Q_0<\infty$. The reversed growth bound shows that every trajectory
starting from $\lVert\mathbf Y\rVert_F\le Q_0$ remains within
$R^{\leftarrow}_{T,Q_0}:=e^{\beta T}Q_0+c_0\psi_\beta(T)$.
Let $L^\leftarrow_{f,Q_0}$ be Eq.~\eqref{eq:lipconst} evaluated on this
radius. Applying Gr\"onwall to two reversed trajectories gives
\[
\lVert\Phi_T^{-1}(\mathbf Y_1)-\Phi_T^{-1}(\mathbf Y_2)\rVert_F
\le e^{L^\leftarrow_{f,Q_0}T}
\lVert\mathbf Y_1-\mathbf Y_2\rVert_F
\qquad
(\lVert\mathbf Y_j\rVert_F\le Q_0).
\]
Thus $\Phi_T^{-1}$ is Lipschitz on every bounded terminal ball. Since
$Q_0$ is arbitrary, $\Phi_T^{-1}$ is continuous everywhere.
Therefore $\Phi_T$ is a homeomorphism, and its restriction to every bounded
initial-state set is bi-Lipschitz onto its image.
\end{proof}

\noindent\textbf{Why this matters.}
This theorem is the main stability guarantee for \method{}. In words it
says four things:

\emph{(i)~The ODE is well-defined.}
The finite Lipschitz constant $L_f$ derived in Steps~1--6 controls vector-field
variation between nearby states, including the state-adaptive weights
$\boldsymbol\alpha(\mathbf H,t)$ and gate $\boldsymbol\gamma(\mathbf H,t)$. Together with the a~priori bound
(Lemma~\ref{lem:apriori}) and continuity in time (Step~7), Picard--Lindel\"of
plus continuation (Step~8) yield a unique solution on the whole forecast
horizon $[0,T]$.

\emph{(ii)~The flow is invertible.}
Running the dynamics backwards from any terminal state recovers a unique
initial state (Step~9(a)). Thus the \emph{latent ODE block}
$\mathbf H(0)\mapsto\mathbf H(T)$ is one-to-one and onto: every terminal
latent state corresponds to exactly one latent initial state. This statement concerns
the latent ODE block; the encoder and decoder retain their task-specific mappings.

\emph{(iii)~Distances are controlled both ways.}
The two-sided bound in Step~9(b) says the continuous dynamics may stretch or
compress latent distances, but only by the factor
$C_{T,R_0}=e^{L_{f,R_0}T}$. It therefore controls forward and inverse
\emph{state sensitivity} of the exact latent flow on bounded sets. Numerical adjoints,
parameter gradients, and encoder/decoder sensitivities additionally depend on their
respective maps and the solver discretization. The factors $e^{\pm L_{f,R_0}T}$ make
the quantitative role of the finite-horizon Lipschitz constant explicit.

\emph{(iv)~Dependence on path order, graph size, and horizon.}
The path order $L$ enters $L_{f,R_0}$ through
$\sqrt{L+1}\,L_\alpha$: holding $L_\alpha$ and the other constants fixed,
$L_{f,R_0}$ grows at most as $\mathcal O(\sqrt L)$, while
$C_{T,R_0}=\exp(L_{f,R_0}T)$ exponentiates this rate. Importantly,
$\lVert M_\theta\rVert_2\le1$ remains independent of both $L$ and the number of
nodes $N$, so the spatial operator itself does not become expansive as either grows.
The dimensions $N$ and $d$ enter the aggregate Frobenius bounds through
$s_0\sqrt{Nd}$, $B_0=\sqrt N B_q$, and potentially the initial-state radius $R_0$;
for GELU, $s_0=0$, so the explicit $\sqrt{Nd}$ activation-offset term vanishes.
Finally, $T$ enlarges the distortion bound directly through
$\exp(L_{f,R_0}T)$ and indirectly through the trajectory radius $R_{T,R_0}$.
These conservative bounds express sufficient analytical control; practical sensitivity
also reflects the fitted parameters and trajectories.

Under (A1)--(A5), the bounded simplex operator, bounded gate, and Lipschitz
path-attention yield a well-defined exact latent flow with controlled state sensitivity.
The constants above describe how path order, graph size and integration horizon enter
this guarantee.

\subsection{Proof of Theorem~\ref{thm:substitution}
(Frozen Linear Receptive-Field Bound)}
\label{app:substitution}

Recall the frozen linear model
\[
\dot{\mathbf h}(t)=M_\theta\mathbf h(t),
\qquad
M_\theta=\sum_{k=0}^{L}\alpha_k\hat A^k,
\qquad
\boldsymbol\alpha\in\Delta^L,
\]
where $M_\theta$ is fixed along the trajectory. Its exact propagator is
\[
\Pi_T:=\exp(TM_\theta),
\qquad
\mathbf h(T)=\Pi_T\mathbf h(0).
\]
Here $L$ is the path order, $T\ge0$ is the integration horizon, and
$d_G(i,j)$ is the graph distance defined in (P7).

\noindent\textbf{Theorem~\ref{thm:substitution}}
(Receptive-field bound for frozen linear propagation)\textbf{.}
\emph{Under (A1)--(A2), for every integer $\kappa\ge0$, define
\[
\Pi_{T,\kappa}
:=
\sum_{m=0}^{\kappa}\frac{(TM_\theta)^m}{m!},
\]
which retains the first $\kappa+1$ terms of $\Pi_T$.
Then $\Pi_{T,\kappa}$ is a polynomial in $\hat A$ of degree at most
$\kappa L$; consequently,
$[\Pi_{T,\kappa}]_{ij}=0$ whenever $d_G(i,j)>\kappa L$. Moreover,
\[
\big\lVert\Pi_T-\Pi_{T,\kappa}\big\rVert_2
\le
\frac{T^{\kappa+1}}{(\kappa+1)!}e^T.
\]
Hence, for every initial state $\mathbf h(0)$,
\[
\big\lVert
\Pi_T\mathbf h(0)-\Pi_{T,\kappa}\mathbf h(0)
\big\rVert_2
\le
\frac{T^{\kappa+1}}{(\kappa+1)!}e^T
\lVert\mathbf h(0)\rVert_2.
\]
For every operator-error tolerance $\varepsilon\in(0,1)$, one can choose
\[
\kappa(\varepsilon)
=
\mathcal O\!\left(T+\log\frac1\varepsilon\right)
\]
such that
\[
\lVert\Pi_T-\Pi_{T,\kappa(\varepsilon)}\rVert_2
\le\varepsilon.
\]
The corresponding output error is at most
$\varepsilon\lVert\mathbf h(0)\rVert_2$, and a sufficient support radius
for this finite-hop approximation is
\[
r(\varepsilon)
=
L\kappa(\varepsilon)
=
\mathcal O\!\left(
L\left(T+\log\frac1\varepsilon\right)
\right).
\]
This is a constructive sufficient radius for the frozen linear model, with $L$
controlling spatial degree and $T$ controlling temporal composition.}

\begin{proof}

\emph{Step 1 (degree of a power of $M_\theta$).}
Fix an integer $m\ge0$. For $m=0$,
\[
M_\theta^0=I=\hat A^0,
\]
so the degree is zero. For $m\ge1$, expand the product:
\[
\begin{aligned}
M_\theta^m
&=
\left(\sum_{k=0}^{L}\alpha_k\hat A^k\right)^m\\
&=
\prod_{\ell=1}^{m}
\left(
\sum_{k_\ell=0}^{L}
\alpha_{k_\ell}\hat A^{k_\ell}
\right)\\
&=
\sum_{k_1=0}^{L}\cdots\sum_{k_m=0}^{L}
\left(
\prod_{\ell=1}^{m}\alpha_{k_\ell}
\right)
\hat A^{k_1}\cdots\hat A^{k_m}\\
&=
\sum_{k_1=0}^{L}\cdots\sum_{k_m=0}^{L}
\left(
\prod_{\ell=1}^{m}\alpha_{k_\ell}
\right)
\hat A^{k_1+\cdots+k_m}.
\end{aligned}
\]
The product form assigns a separate summation index $k_\ell$ to the
$\ell$-th copy of $M_\theta$. Distributing the product over the $m$
finite sums gives the multiple sum, and the final equality uses
\[
\hat A^{k_1}\cdots\hat A^{k_m}
=
\hat A^{k_1+\cdots+k_m}.
\]

Because each $k_\ell\in\{0,\ldots,L\}$, every exponent
$p=k_1+\cdots+k_m$ satisfies $0\le p\le mL$. Grouping terms having the
same exponent gives
\begin{equation}
M_\theta^m
=
\sum_{p=0}^{mL}c_{m,p}\hat A^p,
\qquad
c_{m,p}
:=
\sum_{\substack{
k_1,\ldots,k_m\in\{0,\ldots,L\}\\
k_1+\cdots+k_m=p
}}
\prod_{\ell=1}^{m}\alpha_{k_\ell}.
\label{eq:M-power-polynomial}
\end{equation}
Thus $M_\theta^m$ is a polynomial in $\hat A$ of degree at most $mL$.

\emph{Step 2 (degree and support of the truncated propagator).}
Fix an integer $\kappa\ge0$. To include $m=0$, set
$c_{0,0}:=1$, and set $c_{m,p}:=0$ whenever $p>mL$. Substituting
Eq.~\eqref{eq:M-power-polynomial} gives
\[
\begin{aligned}
\Pi_{T,\kappa}
&=
\sum_{m=0}^{\kappa}
\frac{T^m}{m!}M_\theta^m\\
&=
\sum_{m=0}^{\kappa}
\frac{T^m}{m!}
\left(
\sum_{p=0}^{mL}c_{m,p}\hat A^p
\right)\\
&=
\sum_{m=0}^{\kappa}
\frac{T^m}{m!}
\left(
\sum_{p=0}^{\kappa L}c_{m,p}\hat A^p
\right)\\
&=
\sum_{p=0}^{\kappa L}
\left(
\sum_{m=0}^{\kappa}
\frac{T^m}{m!}c_{m,p}
\right)\hat A^p.
\end{aligned}
\]
The third line only zero-pads the polynomial coefficients:
$c_{m,p}=0$ whenever $p>mL$. Because $m\le\kappa$, all terms may use
the common range $0\le p\le\kappa L$.

Define
\begin{equation}
b_p
:=
\sum_{m=0}^{\kappa}
\frac{T^m}{m!}c_{m,p}.
\label{eq:truncated-coefficients}
\end{equation}
Then
\begin{equation}
\Pi_{T,\kappa}
=
\sum_{p=0}^{\kappa L}b_p\hat A^p,
\label{eq:truncated-polynomial}
\end{equation}
so $\Pi_{T,\kappa}$ is a polynomial in $\hat A$ of degree at most
$\kappa L$.

By the walk-support property (P7),
\[
[\hat A^p]_{ij}=0
\qquad\text{whenever}\qquad
p<d_G(i,j).
\]
Therefore, if $d_G(i,j)>\kappa L$, then every power appearing in
Eq.~\eqref{eq:truncated-polynomial} has a zero $(i,j)$ entry, and hence
\begin{equation}
[\Pi_{T,\kappa}]_{ij}=0
\qquad\text{whenever}\qquad
d_G(i,j)>\kappa L.
\label{eq:truncated-support}
\end{equation}
Thus the truncated propagator has support radius at most
$\kappa L$ hops.

\emph{Step 3 (bound the discarded exponential tail).}
The matrix exponential is the absolutely convergent series
\[
\Pi_T
=
\exp(TM_\theta)
=
\sum_{m=0}^{\infty}
\frac{T^m}{m!}M_\theta^m.
\]
Subtracting the first $\kappa+1$ terms gives
\begin{equation}
\Pi_T-\Pi_{T,\kappa}
=
\sum_{m=\kappa+1}^{\infty}
\frac{T^m}{m!}M_\theta^m.
\label{eq:matrix-exp-tail}
\end{equation}

Lemma~\ref{lem:spec} gives
$\lVert M_\theta\rVert_2\le1$. Therefore,
\[
\lVert M_\theta^m\rVert_2
\le
\lVert M_\theta\rVert_2^m
\le1.
\]
Using Eq.~\eqref{eq:matrix-exp-tail}, the triangle inequality, and
submultiplicativity of the spectral norm,
\begin{equation}
\begin{aligned}
\lVert\Pi_T-\Pi_{T,\kappa}\rVert_2
&\le
\sum_{m=\kappa+1}^{\infty}
\frac{T^m}{m!}
\lVert M_\theta^m\rVert_2\\
&\le
\sum_{m=\kappa+1}^{\infty}
\frac{T^m}{m!}.
\end{aligned}
\label{eq:exp-tail-scalar}
\end{equation}

We bound the scalar tail by re-indexing $m=\kappa+1+j$:
\[
\begin{aligned}
\sum_{m=\kappa+1}^{\infty}\frac{T^m}{m!}
&=
\sum_{j=0}^{\infty}
\frac{T^{\kappa+1+j}}{(\kappa+1+j)!}\\
&=
\frac{T^{\kappa+1}}{(\kappa+1)!}
\sum_{j=0}^{\infty}
T^j
\frac{(\kappa+1)!}{(\kappa+1+j)!}\\
&\le
\frac{T^{\kappa+1}}{(\kappa+1)!}
\sum_{j=0}^{\infty}
\frac{T^j}{j!}\\
&=
\frac{T^{\kappa+1}}{(\kappa+1)!}e^T.
\end{aligned}
\]
The inequality follows because, for $j\ge1$,
\[
\frac{(\kappa+1)!}{(\kappa+1+j)!}
=
\frac{1}{
(\kappa+2)(\kappa+3)\cdots(\kappa+1+j)
}
\le
\frac{1}{1\cdot2\cdots j}
=
\frac1{j!},
\]
while for $j=0$ both empty products equal $1$.

Combining this estimate with Eq.~\eqref{eq:exp-tail-scalar} gives
\begin{equation}
\boxed{
\lVert\Pi_T-\Pi_{T,\kappa}\rVert_2
\le
\frac{T^{\kappa+1}}{(\kappa+1)!}e^T.
}
\label{eq:trunc-matrix-error}
\end{equation}

For every initial state $\mathbf h(0)$, Eq.~\eqref{eq:trunc-matrix-error} implies
\begin{equation}
\begin{aligned}
\big\lVert
\Pi_T\mathbf h(0)-\Pi_{T,\kappa}\mathbf h(0)
\big\rVert_2
&=
\big\lVert
(\Pi_T-\Pi_{T,\kappa})\mathbf h(0)
\big\rVert_2\\
&\le
\lVert\Pi_T-\Pi_{T,\kappa}\rVert_2
\lVert\mathbf h(0)\rVert_2\\
&\le
\frac{T^{\kappa+1}}{(\kappa+1)!}e^T
\lVert\mathbf h(0)\rVert_2.
\end{aligned}
\label{eq:trunc-matrix-output-error}
\end{equation}

\emph{Step 4 (choose $\kappa$ for a target error $\varepsilon$).}
Fix $\varepsilon\in(0,1)$ and set
\[
n:=\kappa+1.
\]
Since $\log x$ is increasing,
\[
\log(n!)
=
\sum_{j=1}^{n}\log j
\ge
\int_1^n\log x\,dx
=
n\log n-n+1.
\]
Exponentiating yields
\[
n!
\ge
e\left(\frac ne\right)^n
\ge
\left(\frac ne\right)^n.
\]
Consequently,
\begin{equation}
\frac{T^n}{n!}
\le
\left(\frac{eT}{n}\right)^n.
\label{eq:factorial-tail-bound}
\end{equation}

Combining Eq.~\eqref{eq:factorial-tail-bound} with
Eq.~\eqref{eq:trunc} gives
\begin{equation}
\lVert\Pi_T-\Pi_{T,\kappa}\rVert_2
\le
e^T
\left(\frac{eT}{n}\right)^n.
\label{eq:tail-bound-n}
\end{equation}

If
\[
n\ge2eT,
\]
then
\[
\frac{eT}{n}\le\frac12,
\]
and Eq.~\eqref{eq:tail-bound-n} yields
\begin{equation}
\lVert\Pi_T-\Pi_{T,\kappa}\rVert_2
\le
e^T2^{-n}.
\label{eq:geometric-tail-bound}
\end{equation}

To make the right-hand side no larger than $\varepsilon$, it is
sufficient that
\[
e^T2^{-n}\le\varepsilon.
\]
Because $2^{-n}=e^{-n\log2}$, this condition is equivalent to
\[
e^{T-n\log2}\le\varepsilon.
\]
Taking logarithms gives
\begin{equation}
n\log2
\ge
T+\log(1/\varepsilon).
\label{eq:n-error-condition}
\end{equation}

Thus it is sufficient to choose $n=\kappa+1$ satisfying both
\[
n\ge2eT
\qquad\text{and}\qquad
n\ge
\frac{T+\log(1/\varepsilon)}{\log2}.
\]
Because $n$ must be an integer, define
\begin{equation}
n(\varepsilon)
:=
\left\lceil
\max\!\left\{
2eT,\,
\frac{T+\log(1/\varepsilon)}{\log2}
\right\}
\right\rceil,
\qquad
\kappa(\varepsilon):=n(\varepsilon)-1.
\label{eq:kappa-explicit}
\end{equation}

Equivalently,
\[
\kappa(\varepsilon)
=
\left\lceil
\max\!\left\{
2eT,\,
\frac{T+\log(1/\varepsilon)}{\log2}
\right\}
\right\rceil-1.
\]
Since $\varepsilon\in(0,1)$,
$\log(1/\varepsilon)>0$, so $n(\varepsilon)\ge1$ and
$\kappa(\varepsilon)$ is a nonnegative integer.

By construction, Eq.~\eqref{eq:kappa-explicit} satisfies both sufficient
conditions above. Therefore,
\[
\begin{aligned}
\lVert
\Pi_T-\Pi_{T,\kappa(\varepsilon)}
\rVert_2
&\le
e^T
\left(
\frac{eT}{n(\varepsilon)}
\right)^{n(\varepsilon)}\\
&\le
e^T2^{-n(\varepsilon)}\\
&\le
\varepsilon.
\end{aligned}
\]
Thus
\begin{equation}
\boxed{
\lVert
\Pi_T-\Pi_{T,\kappa(\varepsilon)}
\rVert_2
\le\varepsilon.
}
\label{eq:operator-target-error}
\end{equation}

For every initial state, this gives
\begin{equation}
\begin{aligned}
\big\lVert
\Pi_T\mathbf h(0)
-
\Pi_{T,\kappa(\varepsilon)}\mathbf h(0)
\big\rVert_2
&\le
\lVert
\Pi_T-\Pi_{T,\kappa(\varepsilon)}
\rVert_2
\lVert\mathbf h(0)\rVert_2\\
&\le
\varepsilon\lVert\mathbf h(0)\rVert_2.
\end{aligned}
\label{eq:output-target-error}
\end{equation}

Finally, using
$\lceil x\rceil-1\le x$ for $x>0$ and
$\max\{a,b\}\le a+b$, Eq.~\eqref{eq:kappa-explicit} gives
\[
\begin{aligned}
\kappa(\varepsilon)
&\le
\max\!\left\{
2eT,\,
\frac{T+\log(1/\varepsilon)}{\log2}
\right\}\\
&\le
2eT+
\frac{T+\log(1/\varepsilon)}{\log2}.
\end{aligned}
\]
Therefore,
\begin{equation}
\kappa(\varepsilon)
=
\mathcal O\!\left(
T+\log\frac1\varepsilon
\right).
\label{eq:kappa-complexity}
\end{equation}

\emph{Step 5 (convert polynomial degree into a sufficient radius).}
By Eq.~\eqref{eq:truncated-support}, the approximation
$\Pi_{T,\kappa(\varepsilon)}$ has support radius at most
\begin{equation}
r(\varepsilon)
:=
L\kappa(\varepsilon).
\label{eq:radius-definition}
\end{equation}
Combining Eq.~\eqref{eq:radius-definition} with
Eq.~\eqref{eq:kappa-complexity} gives
\begin{equation}
r(\varepsilon)
=
\mathcal O\!\left(
L\left(T+\log\frac1\varepsilon\right)
\right).
\label{eq:radius-complexity}
\end{equation}

Thus $L$ controls the spatial degree contributed by each retained exponential term,
while $T$ controls how many terms suffice at a fixed operator-error tolerance.
Cancellations, vanishing high-order coefficients, or special graph spectra can yield
smaller effective radii within this constructive upper bound. Appendix~\ref{app:controlled-lt}
examines the corresponding qualitative $L\times T$ interaction empirically in the
trained nonlinear model; Theorem~\ref{thm:wellposed} provides its nonlinear flow guarantee.
\end{proof}

\subsection{Special-Case Operator Relations}
\label{app:general}
\begin{proposition}[Special-case relations to prior operators]
\label{prop:general}
The path-integral spatial operator contains a one-hop operator, a
normalised PAN-style filter, and simplex-constrained state-independent polynomials as exact
or limiting cases. These are operator-level relations, not equivalences of complete model
architectures.
\end{proposition}

\begin{proof}
Each case fixes the simplex coordinate $\boldsymbol\alpha$ in Eq.~\eqref{eq:pathint}.

\emph{(i) One-hop operator.} At the simplex vertex $\boldsymbol\alpha=\mathbf e_1$,
$M_\theta=\hat A$. A standard finite-logit softmax has strictly positive coordinates, so it
does not attain this boundary point exactly; sending the non-$k{=}1$ logits to
$-\infty$ approximates it arbitrarily closely. The resulting field approaches the gated
single-hop field
$\boldsymbol\gamma\odot\sigma(\mathcal W(\hat A\mathbf H))
-\delta\mathbf H$.

\emph{(ii) Continuous-time PAN.} Fix $\alpha_k=e^{-k/\tau}/Z$ (the Boltzmann path-integral
weights of PAN, with $Z=\sum_k e^{-k/\tau}$), independent of $\mathbf H$. Then
$M_\theta=\tfrac1Z\sum_k e^{-k/\tau}\hat A^k$ is a finite, normalised exponential-decay
path filter of PAN style, now applied continuously along the ODE.

\emph{(iii) State-independent simplex polynomial.} Let $\boldsymbol\alpha\in\Delta^L$ be a
learnable vector that does \emph{not} depend on $\mathbf H$ or $t$. Then
$M_\theta=\sum_k\alpha_k\hat A^k$ is a fixed nonnegative, normalised graph polynomial.
This resembles the operator form used by GPR-GNN but is a strict subset of unconstrained
GPR coefficients, which may be negative and need not sum to one.

These relations are claims about the spatial operator, not equality of complete model
architectures: encoders, decoders, gates, nonlinearities, and losses may differ. The
state-adaptive construction extends the listed simplex-constrained operator families by
allowing $\boldsymbol\alpha$ to vary with $(\mathbf H,t)$.
\end{proof}

\subsection{Proof of Proposition~\ref{prop:wl}
(Topology-Conditioned Field Separation)}
\label{app:wl}

For two node configurations, possibly on different normalized graph operators,
let $\mathbf d_i^{(L)}=[(\hat A^k)_{ii}]_{k=0}^{L}$ and
$\mathbf d_j'{}^{(L)}=[(\hat A'^k)_{jj}]_{k=0}^{L}$.
A common walk-length law gives $c_i=\boldsymbol\alpha^\top\mathbf d_i^{(L)}$
and $c'_j=\boldsymbol\alpha^\top\mathbf d_j'{}^{(L)}$.

\noindent\textbf{Proposition~\ref{prop:wl}} (Topology-conditioned field separation)\textbf{.}
\emph{Different closed-walk signatures admit a common
$\boldsymbol\alpha\in\operatorname{int}\Delta^L$ for which $c_i\ne c'_j$.
If the local states and nonzero transported activations agree, a gate with $a\ne0$
yields different vector-field updates.}

\begin{proof}
Write $\mathbf v=\mathbf d_i^{(L)}-\mathbf d_j'{}^{(L)}\ne0$.
Since both order-zero entries are one, $v_0=0$, and there is a
$q\in\{1,\ldots,L\}$ with $v_q\ne0$.
For $0<\eta<1/L$, choose
\[
\alpha_q^{(\eta)}=1-L\eta,\qquad
\alpha_k^{(\eta)}=\eta\quad(k\ne q).
\]
This law lies in $\operatorname{int}\Delta^L$ and satisfies
$(\boldsymbol\alpha^{(\eta)})^\top\mathbf v\to v_q\ne0$ as $\eta\downarrow0$.
Thus sufficiently small $\eta$ gives $c_i\ne c'_j$.
The choice is realizable by finite softmax logits $\log\alpha_k^{(\eta)}$.
Equal local states imply equal feature-norm and leak terms. For $a\ne0$,
strict monotonicity of the sigmoid then gives $\gamma_i\ne\gamma'_j$.
Writing the common transported activation as $\mathbf u\ne0$, we obtain
\[
f_{\theta,i}-f'_{\theta,j}
=(\gamma_i-\gamma'_j)\mathbf u\ne0,
\]
which proves the claim.
\end{proof}

\subsubsection{A 1-WL-indistinguishable canonical witness}
\label{app:wl-witness}
\noindent\textbf{Canonical witness.}
\emph{Let $C_6$ denote the 6-cycle and $2K_3$ the disjoint union of two
triangles. These graphs are indistinguishable by 1-WL from constant
initial features. After adding a unit self-loop at each node and applying
symmetric normalisation, their nodes have different length-$3$
closed-walk mass. Hence, with $L=3$, $\alpha_3>0$, and a nonconstant
centrality gate ($a\ne0$), there exist parameters for which the
scalar-gated field Eq.~\eqref{eq:field} separates this canonical pair.}

\begin{proof}
\emph{Step 1 (1-WL equivalence).}
Initialise every node with the same colour. In both $C_6$ and $2K_3$,
each node has exactly two neighbours. Hence, at the first 1-WL iteration,
every node receives the same multiset containing two copies of the common
initial colour and is assigned the same updated colour. Repeating this
argument inductively, every node in both graphs receives the same colour
at every iteration. Since both graphs contain six nodes, their colour
histograms are identical, and 1-WL cannot distinguish them
from constant initial features~\citep{xu2019gin}. Adding the same unit
self-loop to every node preserves this conclusion.

\emph{Step 2 (one-hop messages coincide under constant initial features).}
Let
\[
\mathbf H_0=\mathbf 1_N\mathbf h_0^\top,
\qquad
\mathbf h_0\in\mathbb R^d,
\]
so that every node has the same initial representation. After adding a
unit self-loop, both graphs are $3$-regular. Their symmetrically normalised
adjacency therefore satisfies
\[
\hat A
=
D^{-1/2}(A+I)D^{-1/2}
=
\frac{A+I}{3},
\qquad
\hat A\mathbf 1_N=\mathbf 1_N.
\]
Consequently,
\[
\hat A\mathbf H_0=\mathbf H_0,
\qquad
(\hat A-I)\mathbf H_0=\mathbf 0.
\]
Thus fixed one-hop operators such as $\hat A$ and $\hat A-I$ produce
identical per-node messages on the two graphs under constant initial
features. Ordinary one-hop transport therefore does not separate this
pair.

\emph{Step 3 (length-$3$ closed-walk statistics differ).}
We now add one unit self-loop to every node and apply symmetric
normalisation.

For the six-cycle $C_6$, let $A_{C_6}$ denote the adjacency matrix before
self-loops. The augmented adjacency is
\[
\widetilde A_{C_6}=A_{C_6}+I_6.
\]
Because every node of $C_6$ has two neighbours, each augmented degree is
$3$, and hence
\[
\widetilde D_{C_6}=3I_6.
\]
Therefore, the symmetrically normalised adjacency is
\[
\begin{aligned}
\hat A_{C_6}
&=
\widetilde D_{C_6}^{-1/2}
\widetilde A_{C_6}
\widetilde D_{C_6}^{-1/2}\\
&=
\frac{1}{\sqrt{3}}I_6
\left(I_6+A_{C_6}\right)
\frac{1}{\sqrt{3}}I_6\\
&=
\frac{I_6+A_{C_6}}{3}.
\end{aligned}
\]
Consequently,
\[
\hat A_{C_6}^{\,3}
=
\frac{
I_6+3A_{C_6}+3A_{C_6}^{2}+A_{C_6}^{3}
}{27}.
\]
Before self-loop augmentation, $C_6$ has no self-edges, so
\[
(A_{C_6})_{ii}=0.
\]
Each node has exactly two length-$2$ walks returning to itself, one through
each neighbour, and therefore
\[
(A_{C_6}^{2})_{ii}=2.
\]
Moreover, $C_6$ contains no triangles, so it has no length-$3$ closed
walks and
\[
(A_{C_6}^{3})_{ii}=0.
\]
It follows that, for every node $i$,
\[
(\hat A_{C_6}^{\,3})_{ii}
=
\frac{1+3\cdot 2}{27}
=
\frac{7}{27}.
\]

We next consider one triangle component $K_3$ of $2K_3$. Its adjacency
matrix before adding self-loops is
\[
A_{K_3}
=
\begin{bmatrix}
0&1&1\\
1&0&1\\
1&1&0
\end{bmatrix}.
\]
After adding one self-loop to every node,
\[
\widetilde A_{K_3}
=
A_{K_3}+I_3
=
\begin{bmatrix}
1&1&1\\
1&1&1\\
1&1&1
\end{bmatrix}
=
J_3,
\]
where
\[
J_3:=\mathbf 1_3\mathbf 1_3^\top
\]
is the $3\times3$ all-ones matrix. Each node is now connected to itself
and to the other two nodes, so
\[
\widetilde D_{K_3}=3I_3.
\]
Symmetric normalisation therefore gives
\[
\begin{aligned}
\hat A_{K_3}
&=
\widetilde D_{K_3}^{-1/2}
\widetilde A_{K_3}
\widetilde D_{K_3}^{-1/2}\\
&=
\frac{1}{\sqrt{3}}I_3
J_3
\frac{1}{\sqrt{3}}I_3\\
&=
\frac{J_3}{3}.
\end{aligned}
\]
Since
\[
J_3^2=3J_3,
\]
the normalised triangle block is idempotent:
\[
\hat A_{K_3}^{\,2}
=
\left(\frac{J_3}{3}\right)^2
=
\frac{J_3^2}{9}
=
\frac{J_3}{3}
=
\hat A_{K_3}.
\]
Hence
\[
\hat A_{K_3}^{\,k}
=
\hat A_{K_3},
\qquad k\geq1.
\]

Because $2K_3$ is the disjoint union of two triangles, we may order its
vertices so that the first three belong to one component and the last
three to the other. Since there are no edges between the components,
the normalised adjacency is block diagonal:
\[
\hat A_{2K_3}
=
\begin{bmatrix}
J_3/3 & 0_{3\times3}\\
0_{3\times3} & J_3/3
\end{bmatrix}.
\]
Powers of a block-diagonal matrix are computed independently within each
block. Moreover, since $J_3^2=3J_3$,
\[
\left(\frac{J_3}{3}\right)^3
= \left(\frac{J_3}{3}\right)^2
\left(\frac{J_3}{3}\right)=\frac{J_3}{3},
\]
so each block is idempotent and
\[
\hat A_{2K_3}^{\,3}
=
\operatorname{diag}\left(\frac{J_3}{3},\frac{J_3}{3}\right)
=
\hat A_{2K_3}.
\]
Every diagonal entry of $J_3/3$ is $1/3$. Hence, for every node $i$,
\[
(\hat A_{2K_3}^{\,3})_{ii}
=
\frac13
=
\frac{9}{27}.
\]

The two graphs nevertheless have identical diagonal statistics at orders
$k=0,1,2$. Indeed, for every node in either graph,
\[
(\hat A^0)_{ii}=1,
\qquad
(\hat A)_{ii}=\frac{1}{3},
\qquad
(\hat A^2)_{ii}=\frac{1}{3}.
\]
Therefore, their first differing diagonal path statistic occurs at order
$k=3$:
\[
(\hat A_{C_6}^{\,3})_{ii}
=
\frac{7}{27},
\qquad
(\hat A_{2K_3}^{\,3})_{ii}
=
\frac{9}{27}.
\]

At the common state
\[
\mathbf H_0=\mathbf 1_N\mathbf h_0^\top
\]
and the same time $t$, both graphs have the same number of nodes and the
same mean-pooled node representation. The path-attention network therefore
returns the same coefficients
\[
\boldsymbol\alpha
=
(\alpha_0,\alpha_1,\alpha_2,\alpha_3)
\]
for both graphs.

For the scalar structural statistic
\[
c_i
=
\sum_{k=0}^{3}
\alpha_k(\hat A^k)_{ii},
\]
the contributions at orders $k=0,1,2$ cancel when the two graphs are
compared. Hence
\[
\begin{aligned}
c_i(2K_3)-c_i(C_6)
&=
\alpha_3
\left[
(\hat A_{2K_3}^{\,3})_{ii}
-
(\hat A_{C_6}^{\,3})_{ii}
\right]\\
&=
\alpha_3
\left(
\frac{9}{27}-\frac{7}{27}
\right)\\
&=
\frac{2\alpha_3}{27}.
\end{aligned}
\]
Therefore,
\[
c_i(2K_3)>c_i(C_6)
\qquad
\text{whenever }
\alpha_3>0.
\]

\emph{Step 4 (the scalar-gated vector fields differ).}
Recall that the scalar-gated vector field is
\[
f_\theta(\mathbf H,t)
=
\boldsymbol\gamma(\mathbf H,t)
\odot
\sigma\!\left(
\mathcal W\!\left(
M_\theta(\mathbf H,t)\mathbf H
\right)
\right)
-
\delta\mathbf H,
\]
where each scalar gate $\gamma_i$ is broadcast across the feature
channels of node $i$.

At the common constant state
\[
\mathbf H_0=\mathbf 1_N\mathbf h_0^\top,
\]
the node-feature norm entering the gate is identical for $C_6$ and
$2K_3$. By Step~3, however, their structural statistics satisfy
\[
c_i(2K_3)-c_i(C_6)
=
\frac{2\alpha_3}{27}>0.
\]
The scalar gate has the form
\[
\gamma_i
=
\operatorname{sigmoid}
\!\left(
a\,c_i+\text{node-feature term}
\right).
\]
Because the node-feature term is the same for both graphs, $a\neq0$ and
the sigmoid is strictly monotone imply
\[
\gamma_i^{\,2K_3}
\neq
\gamma_i^{\,C_6}
\qquad
\text{for every node }i.
\]

It remains to verify that this gate difference acts on a common nonzero
nonlinear response. For either graph
$\mathcal G\in\{C_6,2K_3\}$, regularity and symmetric normalisation give
\[
\hat A_{\mathcal G}^{\,k}\mathbf 1_N
=
\mathbf 1_N,
\qquad k\geq0.
\]
Since the path weights are nonnegative and sum to one
($\alpha_k\geq0$ and $\sum_{k=0}^{3}\alpha_k=1$), they form a convex
combination of the path operators, and since
$\hat A_{\mathcal G}\mathbf 1_N=\mathbf 1_N$ for either regular graph
(which implies $\hat A_{\mathcal G}^{\,k}\mathbf 1_N=\mathbf 1_N$ for
every $k\geq0$), we have
\[
\begin{aligned}
M_\theta^{\mathcal G}(\mathbf H_0,t)\mathbf H_0
&=
\left(
\sum_{k=0}^{3}
\alpha_k\hat A_{\mathcal G}^{\,k}
\right)
\mathbf 1_N\mathbf h_0^\top\\
&=
\sum_{k=0}^{3}
\alpha_k
\left(
\hat A_{\mathcal G}^{\,k}\mathbf 1_N
\right)
\mathbf h_0^\top\\
&=
\sum_{k=0}^{3}
\alpha_k
\mathbf 1_N\mathbf h_0^\top
\qquad
(\hat A_{\mathcal G}^{\,k}\mathbf 1_N=\mathbf 1_N)\\
&=
\left(
\sum_{k=0}^{3}\alpha_k
\right)
\mathbf 1_N\mathbf h_0^\top\\
&=
\mathbf 1_N\mathbf h_0^\top
\qquad
\left(\sum_{k=0}^{3}\alpha_k=1\right)\\
&=
\mathbf H_0.
\end{aligned}
\]
Thus both graphs produce the same ungated nonlinear response
\[
\mathbf U_0
:=
\sigma\!\left(
\mathcal W(\mathbf H_0)
\right),
\]
and their vector fields are
\[
f_\theta^{\,C_6}(\mathbf H_0,t)
=
\boldsymbol\gamma^{\,C_6}
\odot\mathbf U_0
-
\delta\mathbf H_0
\]
and
\[
f_\theta^{\,2K_3}(\mathbf H_0,t)
=
\boldsymbol\gamma^{\,2K_3}
\odot\mathbf U_0
-
\delta\mathbf H_0.
\]
Subtracting gives the explicit difference
\[
f_\theta^{\,2K_3}(\mathbf H_0,t)
-
f_\theta^{\,C_6}(\mathbf H_0,t)
=
\left(
\boldsymbol\gamma^{\,2K_3}
-
\boldsymbol\gamma^{\,C_6}
\right)
\odot\mathbf U_0.
\]
To complete the existence argument, choose $\mathbf h_0$ and
$\mathcal W$ such that the common nonlinear response
\[
\mathbf U_0
=
\sigma\!\left(\mathcal W(\mathbf H_0)\right)
\]
is not identically zero. Since the scalar gates differ between the two graphs,
\[
\left(
\boldsymbol\gamma^{\,2K_3}
-
\boldsymbol\gamma^{\,C_6}
\right)
\odot \mathbf U_0
\neq \mathbf 0.
\]
Therefore,
\[
f_\theta^{\,2K_3}(\mathbf H_0,t)
\neq
f_\theta^{\,C_6}(\mathbf H_0,t).
\]

This completes the proof that there exist parameters for which the scalar-gated
\method{} vector field separates the 1-WL-indistinguishable pair
$C_6$ and $2K_3$. The optional FiLM gate in
Eq.~\eqref{eq:film} exposes the complete signature
\[
\mathbf s_i
=
\big[(\hat A^k)_{ii}\big]_{k=0}^{L}
\]
channel-wise, but is not required for this existence result.
\end{proof}

\subsection{Topological Intuition of the Centrality Gate}
\label{app:kite}

\begin{figure}[!htbp]
\centering
\setlength{\tabcolsep}{4.2pt}
\renewcommand{\arraystretch}{1.26}
\begin{minipage}[c]{0.52\linewidth}
  \centering
  \includegraphics[width=\linewidth,keepaspectratio]{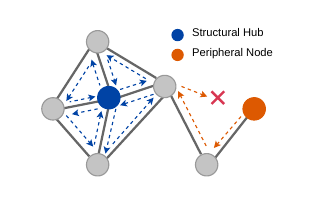}\\[-0.15em]
  {\small\textbf{(a)}~Kite topology.}
\end{minipage}\hfill
\begin{minipage}[c]{0.46\linewidth}
  \centering
  {\small\textbf{(b)}~Closed walks (loop-free).}\\[0.2em]
  \begin{tabular}{@{}l@{\hspace{1.2em}}ccc@{}}
  \toprule
  Walk length $k$ & $1$ & $2$ & $3$ \\
  \midrule
  \textbf{\color[HTML]{0043A5}{Structural hub}} & $0$ & $4$ & $8$ \\
  \textbf{\color[HTML]{DD5901}{Peripheral node}} & $0$ & $1$ & $0$ \\
  \bottomrule
  \end{tabular}
\end{minipage}
\vspace{-0.2em}
\caption{Quantitative complement to Figure~\ref{fig:wave-topology}(b). \bluenode{}: dense
$4$-cycle body; \orangenode{}: acyclic tail tip. Panel~(b) counts nontrivial closed walks in
the loop-free undirected graph. The gate uses the corresponding self-looped,
degree-normalized signatures, which combine motif contributions with degree weights.}
\label{fig:kite-topology}
\end{figure}

Figure~\ref{fig:wave-topology}(b) sketches how $\boldsymbol{\gamma}$ distinguishes a structural
hub from a peripheral branch; here we make that pictorial contrast \emph{computable}. On a
minimal \emph{kite} graph (Figure~\ref{fig:kite-topology})---a central \bluenode{} in a
$4$-cycle ``body,'' connected by spokes to all four cycle vertices, with a $2$-edge tail
ending at a degree-$1$ \orangenode{}---we first tabulate
nontrivial closed walks in the loop-free graph. These counts display the motif
contrast, while the gate score $c_i=\sum_k\alpha_k(\hat{A}^{k})_{ii}$
(Eq.~\eqref{eq:gate}) uses self-loop-augmented, degree-normalized walk masses.
Its values combine motif structure, self-loops, backtracking and degree weights.

\paragraph{Closed walks as local motifs.}
For any node $i$, the diagonal $(\hat{A}^{k})_{ii}$ counts weighted closed walks of length
$k$ that return to $i$---the same local motif statistics that enter subgraph
centrality~\citep{estrada2005subgraph} and path-integral graph
filters~\citep{pan2020}. Summing these diagonals with state-adaptive weights
$\alpha_k(\mathbf{H},t)$ yields our score $c_i$ in Eq.~\eqref{eq:gate}. This is a
finite-order analogue of the matrix-exponential subgraph-centrality score
$\big[e^{\hat{A}}\big]_{ii}$ used in subgraph centrality~\citep{estrada2008communicability}:
we never materialise $e^{\hat{A}}$, but the gate can learn to privilege nodes that sit in
dense, loop-rich motifs during continuous integration.

\paragraph{Hub vs.\ tail on the kite.}
In the loop-free kite, the \bluenode{} closes $4$ walks at $k{=}2$ and $8$ at $k{=}3$
(Figure~\ref{fig:kite-topology}(b)); each triangle contributes two length-$3$ closed
walks. The \orangenode{} has one length-$2$ backtracking walk and no length-$3$ closed
walks. After self-loop augmentation and symmetric normalization, both signatures
also reflect backtracking, self-loops and degree weights. Their ordering therefore
depends on the walk length and normalization. The learned coefficient $a$ determines
how this structural contrast modulates the update, allowing task-dependent emphasis
on the hub or peripheral node.

\paragraph{Node-wise modulation during continuous integration.}
The gate provides a destination-specific gain for the path-integral update
(Eq.~\eqref{eq:gate}). Its closed-walk score supplies a structural-role signal, while
the feature norm provides a state-dependent node signal. The learned signs of $a$ and
$b$ determine the direction of modulation; when $a,b>0$, larger $c_i$ or
$\lVert\mathbf h_i\rVert_2$ increases $\gamma_i$. The kite makes the structural contrast
explicit, and Figure~\ref{fig:sevir-combined} shows a qualitative radar overlay.
Controlled gate ablations in Appendices~\ref{app:controlled-springs} and~\ref{app:r1-gates}
assess predictive contributions.

\section{Experimental Protocols and Implementation}
\label{app:implementation}

Table~\ref{tab:datasets} summarises the forecasting environments.
The following subsections give the training algorithms, computational cost
and shared evaluation rules. The dataset sections report task-specific
preprocessing, comparisons and results.

\begin{table}[H]\centering\small
\setlength{\tabcolsep}{4pt}
\begin{tabular}{@{}llcl@{}}\toprule
Dataset & Graph nodes & History$\to$forecast & Partition\\\midrule
Graph-wave-Scale & $64$, circulant & $10\to20$ & Shared-support / source-disjoint\\
Springs & $10$, per trajectory & $10\to20$ & $8{,}000/1{,}000/1{,}000$ windows\\
Ocean $\Delta$SLA & $944$, geographic & $8\to4$ weeks & Chronological\\
SEVIR & $32^2$ latent nodes & $5\to2$ frames & Window / event partitions\\
EngRAD & $487$, geographic & $24\to24$ hours & $2018/2019/2020$\\
METR-LA & $207$, road graph & $12\to12$ steps & Chrono. $70/10/20$\\
PEMS-BAY & $325$, road graph & $12\to12$ steps & Chrono. $70/10/20$\\\bottomrule
\end{tabular}
\caption{Forecasting environments. Traffic steps are five minutes. Dataset sections specify each distinct evaluation protocol; SEVIR additionally includes a $5\to10$ stress test.}
\label{tab:datasets}
\end{table}

\subsection{End-to-End Training Procedure}
\label{app:train}
This appendix spells out the training pipeline summarised in \S\ref{sec:train}. Each ODE
solver call to $f_\theta$ is Algorithm~\ref{alg:piano}; Algorithms~\ref{alg:forward} and
\ref{alg:train} wrap it in encode--integrate--decode and the outer optimisation loop.
Mean pooling is performed separately over the nodes of each sample, with scalar
solver time $\tau(t)=t$. Algorithm~\ref{alg:piano} displays the full gate: gate-off
sets $\boldsymbol\gamma=\mathbf1$, feature-only sets $a=0$, and structure-only sets
$b=0$. The leak is $\delta=0$ for forecasting and Peptides and $\delta=0.1$ for
node-classification comparisons. Forecasting uses AdamW and static node classification
uses Adam. The declared
task protocol determines validation selection, stopping and checkpoint reporting;
final-epoch cohorts retain the prescribed final checkpoint and disable early stopping.
Scores maximized by a protocol are negated for the minimization criterion in
Algorithm~\ref{alg:train}.

\begin{algorithm}[t]
\caption{\method{} vector field $f_\theta(\mathbf{H},t)$ (one ODE-solver evaluation)}
\label{alg:piano}
\begin{algorithmic}[1]
\REQUIRE state $\mathbf{H}\in\mathbb{R}^{N\times d}$, time $t$, normalised sparse
adjacency $\hat{A}$, path order $L$, precomputed diagonals $\{\mathrm{diag}(\hat{A}^{k})\}_{k=0}^{L}$
\REQUIRE parameters: affine channel map $\mathcal W$, path-attention net $\mathrm{MLP}_\omega$, gate
scalars $a,b,b_0$, leak $\delta$
\STATE $\bar{\mathbf{h}} \leftarrow \mathrm{pool}(\mathbf{H})$
  \hfill\COMMENT{per-sample permutation-invariant node mean}
\STATE $\boldsymbol{\alpha} \leftarrow
  \mathrm{softmax}\big(\mathrm{MLP}_\omega[\,\bar{\mathbf{h}}\,\Vert\,\tau(t)\,]\big)$
  \hfill\COMMENT{path weights on the simplex $\Delta^L$}
\STATE $\mathbf{G} \leftarrow \alpha_L\,\mathbf{H}$
  \hfill\COMMENT{nested init at order $L$}
\FOR{$k = L-1$ \TO $0$}
  \STATE $\mathbf{G} \leftarrow \alpha_k\,\mathbf{H} + \hat{A}\,\mathbf{G}$
    \hfill\COMMENT{one SpMM, $\mathcal{O}(|E|\,d)$}
\ENDFOR
\STATE \textbf{// now } $\mathbf{G} = M_\theta(\mathbf{H},t)\,\mathbf{H}$
\STATE $\mathbf{Z} \leftarrow \sigma(\mathcal W(\mathbf G))$
  \hfill\COMMENT{channel mixing, $\sigma=$ GELU}
\STATE $c_i \leftarrow \sum_{k=0}^{L}\alpha_k\,(\hat{A}^{k})_{ii}$ \textbf{ for all } $i$
  \hfill\COMMENT{$\boldsymbol{\alpha}$-weighted centrality, reuses diagonals, $\mathcal{O}(LN)$}
\STATE $\gamma_i \leftarrow \mathrm{sigmoid}\big(a\,c_i + b\,\lVert\mathbf{h}_i\rVert_2 + b_0\big)$
  \hfill\COMMENT{per-node centrality gate}
\RETURN $\boldsymbol{\gamma}\odot\mathbf{Z}-\delta\,\mathbf{H}$
  \hfill\COMMENT{$= d\mathbf{H}/dt$; graph propagation $\mathcal{O}(L\,|E|\,d)$}
\end{algorithmic}
\end{algorithm}

\begin{algorithm}[t]
\caption{\method{} forward pass on one minibatch (predict $\hat{\mathbf{y}}$ from $\mathbf{x}$)}
\label{alg:forward}
\begin{algorithmic}[1]
\REQUIRE input $\mathbf{x}$ (task-specific shape), encoder $\mathcal{E}_\phi$, decoder
$\mathcal{D}_\psi$, vector field $f_\theta$ (Alg.~\ref{alg:piano}), integration times
$\{0,T\}$, solver method / tolerances $(\texttt{method},\texttt{rtol},\texttt{atol})$
\REQUIRE graph: sparse $\hat{A}$, precomputed $\{\mathrm{diag}(\hat{A}^{k})\}_{k=0}^{L}$
  (static adjacency, or $k$NN on the latent grid rebuilt when resolution changes)
\STATE $\mathbf{H}(0) \leftarrow \mathcal{E}_\phi(\mathbf{x})$
  \hfill\COMMENT{shape $[B,N,d]$ after flattening spatial/latent nodes}
\STATE bind $f_\theta$ to $(\hat{A},\{\mathrm{diag}(\hat{A}^{k})\})$; reset NFE counter
\IF{adjoint training}
  \STATE $\mathbf{H}(T) \leftarrow \mathrm{ODESolve}_{\mathrm{adj}}\!\big(f_\theta,\mathbf{H}(0),[0,T]\big)$
\ELSE
  \STATE $\mathbf{H}(T) \leftarrow \mathrm{ODESolve}\!\big(f_\theta,\mathbf{H}(0),[0,T]\big)$
\ENDIF
  \hfill\COMMENT{each internal step evaluates Alg.~\ref{alg:piano}}
\STATE $\hat{\mathbf{y}} \leftarrow \mathcal{D}_\psi\big(\mathbf{H}(T)\big)$
\RETURN $\hat{\mathbf{y}}$
\end{algorithmic}
\end{algorithm}

\begin{algorithm}[t]
\caption{Training \method{} by minimising the task-specific loss}
\label{alg:train}
\begin{algorithmic}[1]
\REQUIRE training set $\mathcal{D}_{\mathrm{train}}$, validation set $\mathcal{D}_{\mathrm{val}}$,
parameters $(\phi,\theta,\psi)$, task loss $\ell_{\mathrm{task}}$ (regression / classification),
optional mass weight $\lambda_{\mathrm{mass}}\ge 0$, optimiser hyperparameters, gradient clip
$c>0$, max epochs $E_{\max}$, optional early stopping with patience $P$
\STATE initialise $(\phi,\theta,\psi)$; build configured optimiser and (optional) LR scheduler
\STATE precompute $\{\mathrm{diag}(\hat{A}^{k})\}_{k=0}^{L}$ for each fixed graph
\STATE $\mathcal{L}_{\mathrm{best}} \leftarrow +\infty$;\quad $\texttt{wait} \leftarrow 0$
\FOR{$e = 1$ \TO $E_{\max}$}
  \STATE \textbf{// --- training epoch ---}
  \FOR{each minibatch $(\mathbf{x},\mathbf{y})$ in $\mathcal{D}_{\mathrm{train}}$}
    \STATE $\hat{\mathbf{y}} \leftarrow \textsc{PIANOForward}(\mathbf{x})$ \hfill\COMMENT{Alg.~\ref{alg:forward}}
    \STATE $\mathcal{L}_{\mathrm{batch}} \leftarrow \ell_{\mathrm{task}}(\hat{\mathbf{y}},\mathbf{y})$
    \IF{$\lambda_{\mathrm{mass}} > 0$}
      \STATE $\mathcal{L}_{\mathrm{batch}} \leftarrow \mathcal{L}_{\mathrm{batch}}
        + \lambda_{\mathrm{mass}}\,
        \mathbb{E}\!\big[\,|\mathrm{Mass}(\hat{\mathbf{y}})-\mathrm{Mass}(\mathbf{y})|
        /(|\mathrm{Mass}(\mathbf{y})|+\epsilon)\,\big]$
    \ENDIF
    \STATE zero gradients; back-propagate $\mathcal{L}_{\mathrm{batch}}$ (adjoint through ODE if enabled)
    \STATE clip gradient norm of $(\phi,\theta,\psi)$ to $c$
    \STATE optimiser step on $(\phi,\theta,\psi)$
  \ENDFOR
  \STATE \textbf{// --- validation (no gradients) ---}
  \STATE $\bar{\mathcal{L}}_{\mathrm{val}} \leftarrow$ protocol-defined validation score to minimise
  \STATE log task metrics on $\mathcal{D}_{\mathrm{val}}$ (e.g.\ CSI / SSIM for radar)
  \IF{LR scheduler active}
    \STATE scheduler step (on $\bar{\mathcal{L}}_{\mathrm{val}}$ or per epoch)
  \ENDIF
  \IF{$\bar{\mathcal{L}}_{\mathrm{val}} < \mathcal{L}_{\mathrm{best}}$}
    \STATE $\mathcal{L}_{\mathrm{best}} \leftarrow \bar{\mathcal{L}}_{\mathrm{val}}$; save checkpoint; $\texttt{wait}\leftarrow 0$
  \ELSE
    \STATE $\texttt{wait} \leftarrow \texttt{wait} + 1$
  \ENDIF
  \IF{early stopping enabled and $\texttt{wait} \ge P$}
    \STATE \textbf{break}
  \ENDIF
\ENDFOR
\RETURN checkpoint $(\phi,\theta,\psi)$ selected by the declared task protocol
\end{algorithmic}
\end{algorithm}

\subsection{Computational Complexity}
\label{app:complexity}
Let $C_{\mathrm{attn}}$ denote the cost of the path-attention MLP for one sample.
For one vector-field evaluation, the nested recursion performs $L$ SpMMs and therefore
costs $\mathcal O(L|E|d)$. The affine channel map costs $\mathcal O(Nd^2+Nd)$;
mean pooling, node norms, and elementwise gating cost $\mathcal O(Nd)$; and forming the
closed-walk score from stored diagonals costs $\mathcal O(LN)$. Thus the complete
unbatched vector-field cost is
\[
\mathcal O\!\left(L|E|d+Nd^2+C_{\mathrm{attn}}+LN+Nd\right).
\]
For batch size $B$ and $F$ vector-field evaluations chosen by the ODE solver, this becomes
$\mathcal O\!\left(BF(L|E|d+Nd^2+C_{\mathrm{attn}}+LN+Nd)\right)$, excluding the
task-specific encoder and decoder.

The gate stores $\{\operatorname{diag}(\hat A^k)\}_{k=0}^{L}$, requiring
$\mathcal O(LN)$ memory per graph. Our exact chunked routine propagates columns of the
identity through $\hat A$ and requires $\mathcal O(L|E|N)$ preprocessing work without
forming dense powers. This cost is paid once for a static graph and once per graph when
topology varies across samples.

\subsection{Evaluation Rules and Study Boundaries}
\label{app:r1-protocol-audit}
Each comparison retains its declared data, averaging and checkpoint rules.
Results are mean $\pm$ sample SD; bold identifies the best displayed mean.

\paragraph{Wave.}
The original archive contains $384$ unique training trajectories; all $360$
unique validation and $372$ unique test trajectories also occur in training.
We label this evaluation shared-support replication. The trained-controller
comparison uses a frozen source-disjoint split and training-only normalisation;
earlier disjoint studies retain their separate learning rates and update budgets.
Schedule interventions measure functional use of the learned weights.

\paragraph{SEVIR.}
The window-split forecasts use globally pooled CSI
(Appendix~\ref{app:sevir}). The event-disjoint attribution study uses MSE
on its bounded evaluation cohort (Appendix~\ref{app:r1-feedback}).

\paragraph{Baseline adapters and selection.}
These controlled architectural comparisons examine message-propagation
mechanisms, including multi-hop/path operators and differential-equation-inspired
dynamics, under the same task interface and encoder/readout design. Each model is
trained separately. PIANO uses state-conditioned redistribution across explicit
spatial orders; matched controller ablations separately test ongoing state feedback.
The propagation-core adaptations use common task interfaces: PAN omits PANPool,
PDE-GCN follows the paper equations, PH-DGN-C uses its conservative core, and SWAN
uses the documented tensor-shape/reverse-edge compatibility adjustments. Selected recipes use
the declared four-candidate validation search where completed; fixed variants are
identified in Appendix~\ref{app:r1-settings}. The EngRAD GRAND-nl/GREAD-BS bridges
use fixed LR $0.0003$, width $64$ and RK4 $T=1$ with zero hyperparameter search.

\paragraph{Additional tuning and attribution.}
The additional METR-LA LR $0.003$ cohort reuses one previously untested seed-$42$
validation checkpoint and trains nine additional seeds. The auxiliary Peptides
controller and gate studies retain their separate selection and initialization
histories (Appendix~\ref{app:r1-feedback}). Ocean LR $0.003$ is an additional ten-seed
cohort alongside the original LR $0.001$ reference. EngRAD controls reuse the ten
full-model references.

Ocean structure attribution keeps LR $0.001$ and the original training rule.
Ten feature-only fits set the structural scalar to zero ($43,082$ trainable
parameters) and reuse paired full-model references; full minus feature-only Mean ACC
is the primary contrast. Three predetermined validation checkpoints additionally
test removed/shuffled structure. Its exploratory $95\%$ interval family remains
separate from the earlier $98.75\%$ gate family and the tuning cohort
(Appendix~\ref{app:r1-ocean-followups}).

\begingroup
\subsection{Selected and fixed propagation settings}
\label{app:r1-settings}
Tables~\ref{tab:r1-settings-a}--\ref{tab:r1-settings-b} summarise $88$
method--dataset settings. $d$ denotes processor layers, $L$ the order,
$p$ the MixHop powers, $s$ the maximum shortest-path length, and $q\times h$
the number and size of dynamics steps. LR is the learning rate;
F/O denotes full/off gating (PubMed reports both with identical other settings).
$\dagger$ marks fixed supplementary choices; --- denotes no completed
comparison under the reported recipe.
For the common-interface settings in Tables~\ref{tab:r1-settings-a}--\ref{tab:r1-settings-b},
PIANO uses $T=1$, RK4 NFE $4$ and the evolving-state/time controller.
The interface width is $64$, except Peptides-func ($128$); Ocean adds $16$-dimensional
node identities. DReW uses relational sums with $\nu=1$; PathNN-SP uses one
deterministic shortest path per ordered pair. GraphCON has $\alpha=\gamma=1$,
PH-DGN-C uses $\alpha=\beta=0$; A-DGN lists SUM/GCN aggregation with damping $\gamma=0.1$. SWAN uses
AntiSymNaiveAggr without attention; SONAR uses symmetric normalization and
dissipation, with forcing disabled on Wave and enabled in the other reported settings.
MixHop divides the interface width across powers, except on Peptides-func,
where it uses $16$ channels per power and projects back to width $128$.

\begin{table}[!htbp]\centering
\begingroup\small\setlength{\tabcolsep}{2pt}
\begin{tabularx}{\textwidth}{@{}p{20mm}>{\raggedright\arraybackslash}X>{\raggedright\arraybackslash}X>{\raggedright\arraybackslash}X>{\raggedright\arraybackslash}X@{}}\toprule
Method & \shortstack{Wave\\shared support} & \shortstack{Ocean\\original LR $0.001$} & PubMed & ogbn-arxiv\\\midrule
MixHop & $d=2$; $p=$\newline$0,1,2,4,8$\newline LR $0.003$ & $d=2$; $p=0,1,2$$^{\dagger}$\newline LR $0.001$ & $d=2$; $p=0,1,2$\newline LR $0.01$ & $d=2$; $p=0,1,2$\newline LR $0.01$\\\addlinespace[1pt]
PAN conv. & $d=2,L=4$\newline LR $0.003$ & $d=2,L=3$$^{\dagger}$\newline LR $0.001$ & $d=2,L=3$\newline LR $0.01$ & $d=2,L=3$\newline LR $0.01$\\\addlinespace[1pt]
DReW & $d=4$\newline LR $0.003$ & $d=2$$^{\dagger}$\newline LR $0.001$ & $d=2$\newline LR $0.01$ & ---\\\addlinespace[1pt]
PathNN-SP & $s=8$$^{\dagger}$\newline LR $0.001$ & $s=2$$^{\dagger}$\newline LR $0.001$ & $s=2$\newline LR $0.01$ & ---\\\addlinespace[1pt]
\midrule
PDE-GCN & D, $d=2,h=0.001$\newline LR $0.003$ & D, $d=2,h=0.001$$^{\dagger}$\newline LR $0.001$ & M, $d=4,h=0.001$\newline LR $0.01$ & M, $d=4,h=0.0003$\newline LR $0.003$\\\addlinespace[1pt]
GraphCON & $20\!\times\!0.05$\newline LR $0.003$ & $20\!\times\!0.05$$^{\dagger}$\newline LR $0.001$ & $10\!\times\!0.05$\newline LR $0.01$ & $10\!\times\!0.05$\newline LR $0.01$\\\addlinespace[1pt]
A-DGN & $10\!\times\!0.1$; SUM\newline LR $0.003$ & $20\!\times\!0.05$; GCN$^{\dagger}$\newline LR $0.001$ & $10\!\times\!0.05$; GCN\newline LR $0.01$ & $20\!\times\!0.05$; GCN\newline LR $0.01$\\\addlinespace[1pt]
PH-DGN-C & $2\!\times\!0.05$$^{\dagger}$\newline LR $0.001$ & $10\!\times\!0.05$$^{\dagger}$\newline LR $0.001$ & $10\!\times\!0.05$\newline LR $0.003$ & $20\!\times\!0.05$\newline LR $0.003$\\\addlinespace[1pt]
SWAN & $20\!\times\!0.05$\newline LR $0.003$ & $20\!\times\!0.05$$^{\dagger}$\newline LR $0.001$ & $10\!\times\!0.05$\newline LR $0.01$ & $20\!\times\!0.05$\newline LR $0.01$\\\addlinespace[1pt]
SONAR & $20\!\times\!0.1$\newline LR $0.003$ & $10\!\times\!0.05$$^{\dagger}$\newline LR $0.001$ & $10\!\times\!0.05$\newline LR $0.01$ & ---\\\addlinespace[1pt]
\midrule
PIANO & $L=8$; O\newline LR $0.003$ & $L=3$; F$^{\dagger}$\newline LR $0.001$ & $L=3$; F/O\newline LR $0.01$ & $L=3$; O\newline LR $0.01$\\\addlinespace[1pt]
\bottomrule\end{tabularx}\endgroup
\caption{Propagation recipes: Wave shared support, the original Ocean LR $0.001$ cohort, PubMed and ogbn-arxiv. PIANO's additional Ocean setting is identified below.}
\label{tab:r1-settings-a}
\end{table}

\begin{table}[!htbp]\centering
\begingroup\small\setlength{\tabcolsep}{2pt}
\begin{tabularx}{\textwidth}{@{}p{20mm}>{\raggedright\arraybackslash}X>{\raggedright\arraybackslash}X>{\raggedright\arraybackslash}X>{\raggedright\arraybackslash}X@{}}\toprule
Method & Peptides cost study & METR-LA & PEMS-BAY & EngRAD\\\midrule
MixHop & $d=2$; $p=0,1,2$\newline LR $0.001$ & $d=4$; $p=$\newline$0,1,2,4$\newline LR $0.001$ & $d=4$; $p=$\newline$0,1,2,4$\newline LR $0.001$ & $d=2$; $p=0,1,2$\newline LR $0.0003$\\\addlinespace[1pt]
PAN conv. & $d=4,L=10$\newline intermediate $98$\newline LR $0.001$ & $d=2,L=3$\newline LR $0.001$ & $d=4,L=3$\newline LR $0.001$ & $d=2,L=3$\newline LR $0.0003$\\\addlinespace[1pt]
DReW & $d=4$\newline LR $0.001$ & $d=4$\newline LR $0.001$ & $d=4$\newline LR $0.001$ & $d=2$\newline LR $0.0003$\\\addlinespace[1pt]
PathNN-SP & $s=4$\newline LR $0.001$ & $s=4$\newline LR $0.001$ & $s=2$\newline LR $0.001$ & $s=2$\newline LR $0.0003$\\\addlinespace[1pt]
\midrule
PDE-GCN & D, $d=2,h=0.001$\newline LR $0.001$ & M, $d=4,h=0.001$\newline LR $0.001$ & M, $d=4,h=0.001$\newline LR $0.001$ & D, $d=2,h=0.0003$\newline LR $0.0003$\\\addlinespace[1pt]
GraphCON & $10\!\times\!0.05$\newline LR $0.001$ & $20\!\times\!0.05$\newline LR $0.001$ & $20\!\times\!0.05$\newline LR $0.001$ & $20\!\times\!0.05$\newline LR $0.0003$\\\addlinespace[1pt]
A-DGN & $20\!\times\!0.05$; GCN\newline LR $0.001$ & $20\!\times\!0.05$; GCN\newline LR $0.001$ & $20\!\times\!0.05$; GCN\newline LR $0.001$ & $10\!\times\!0.05$; GCN\newline LR $0.0003$\\\addlinespace[1pt]
PH-DGN-C & $20\!\times\!0.05$\newline LR $0.001$ & $10\!\times\!0.05$\newline LR $0.001$ & $10\!\times\!0.05$\newline LR $0.001$ & $10\!\times\!0.05$\newline LR $0.0003$\\\addlinespace[1pt]
SWAN & $20\!\times\!0.05$\newline LR $0.001$ & $20\!\times\!0.05$\newline LR $0.001$ & $20\!\times\!0.05$\newline LR $0.001$ & $10\!\times\!0.05$\newline LR $0.0003$\\\addlinespace[1pt]
SONAR & $10\!\times\!0.05$\newline LR $0.001$ & --- & --- & $10\!\times\!0.05$\newline LR $0.0003$\\\addlinespace[1pt]
\midrule
PIANO & $L=3$; O\newline LR $0.001$ & $L=5$; O\newline LR $0.001$ & $L=3$; O\newline LR $0.001$ & $L=3$; O\newline LR $0.0003$\\\addlinespace[1pt]
\bottomrule\end{tabularx}\endgroup
\caption{Propagation recipes for the Peptides-func cost study and the METR-LA, PEMS-BAY and EngRAD processor comparisons. PIANO's additional PEMS-BAY setting is identified below.}
\label{tab:r1-settings-b}
\label{tab:r1-settings-c}
\end{table}

\paragraph{Peptides-func cost-study configurations.}
The Peptides-func column specifies the compact node-feature architectures profiled
in Table~\ref{tab:peptides-adapted-resources}: official splits, all nine categorical atom features, no bond attributes,
width $128$, batch $32$, AdamW with weight decay $10^{-5}$, cosine decay, an
$80$-epoch ceiling and patience $20$. Validation AP selects the checkpoint before
the final test evaluation. Each model maps the nine atom categories to
$128$-dimensional node embeddings, applies its method-specific graph processor,
and uses mean pooling followed by a two-layer MLP ($128\to128\to10$, GELU and
dropout $0.1$). Encoder and prediction-head architectures are kept the same;
each model learns its own parameters end to end. These are task adaptations,
distinct from the native
published LRGB training configurations. The separate higher-order controller study
is described in Appendix~\ref{app:r1-feedback}.

\paragraph{Relation to released LRGB configurations.}
Published LRGB systems combine their propagation mechanisms with
model-specific feature processing, depth, normalisation, residual connections and
readouts~\citep{sonar2025,drew2023,phdgn2025}. For example, the released SONAR
LRGB configuration aggregates bond features and uses $300$ epochs with batch $128$;
the selected no-PE DReW-GCN configuration uses $23$ layers and $300$ epochs;
the shipped conservative PH-DGN configuration uses $64$ iterations and $250$ epochs.
The settings in Tables~\ref{tab:r1-settings-a}--\ref{tab:r1-settings-b} describe our
common-interface adaptations and retain their own evaluation scope. The released
implementations are available from the authors' repositories:
\href{https://github.com/gravins/SONAR}{SONAR},
\href{https://github.com/BenGutteridge/DRew}{DReW/MixHop}, and
\href{https://github.com/simonheilig/porthamiltonian-dgn}{PH-DGN}.

\paragraph{Peptides-func benchmark protocol.}
\label{app:r1-native-settings}
The benchmark in Table~\ref{tab:peptides-native-standard}
follows the no-PE DReW training rules~\citep{drew2023}: official splits, nine
atom-feature categories, no bond features, batch $128$, and $300$ epochs.
PIANO uses AdamW with LR $0.001$ and zero weight decay, with
ReduceLROnPlateau on validation BCE loss (factor $0.5$, patience $20$,
minimum LR $10^{-5}$); the highest validation AP selects the checkpoint.
This cohort is separate from the width-$128$, batch-$32$ adaptations above.
The comparison systems retain their released configurations: SONAR includes
bond-feature aggregation and has $623{,}186$ parameters~\citep{sonar2025};
the conservative PH-DGN-C rerun uses the released $250$-epoch configuration,
whereas its paper describes a $300$-epoch ceiling~\citep{phdgn2025}.
Thus the table identifies cited variants and reruns rather than assuming
identical feature policies and schedules across all systems.

The selected PIANO has three independent width-$279$, order-$10$ ODE
blocks, with the gate off and BatchNorm only after each complete solve.
Each block integrates over $[0,1]$ using RK4 with four vector-field evaluations;
the complete forward pass uses twelve evaluations and $120$ sparse
matrix--feature multiplications. Mean pooling feeds a three-layer MLP
($279\to279\to279\to10$, ReLU between hidden layers), for $499{,}717$
trainable parameters. There is no extra residual addition outside the ODE
solution. Table~\ref{tab:peptides-native-resources} profiles this selected model.

Selection compares four predefined configurations: one width-$592$ ODE
block with a linear readout, or three width-$279$ blocks with an MLP readout,
each at order $3$ or $10$. All twelve pilots (four configurations times seeds
$42,1,2$) complete $300$ epochs with validation-only checkpoint selection and
no test access; mean best validation AP selects the configuration
(Table~\ref{tab:peptides-native-selection}). Three fresh final runs, seeds
$30,95,12$, then each evaluate their validation-selected checkpoint once on
the test split. Two order-$10$ pilots underwent recorded RTX-to-GV100
checkpoint migrations: each restored completed epoch $20$ and replayed epochs
$21$--$23$, retaining $303$ history rows and all original records.
The three final runs each completed $300$ epochs without migration or replay.
Isolated resource measurements are reported separately in
Tables~\ref{tab:peptides-native-resources} and~\ref{tab:peptides-adapted-resources}.

Fixed choices are the Wave length-$8$ PathNN-SP/two-step PH-DGN-C
variants and the uniform Ocean LR $0.001$ cohort. Other selected recipes use
the declared validation search.
Controller/gate studies and additional tuning have their own experiment recipes.
\paragraph{Additional completed cohorts.}
METR-LA GRAND-nl/GREAD-BS use fixed width-$64$, AdamW LR $0.001$,
RK4 $T=1$/NFE $4$, batch $32$ and the $80$-epoch/patience-$15$ traffic recipe.
The matched Ocean bridges use the original $944$-node support, $16$-dimensional
identities, LR $0.001$ and $40$-epoch final evaluation; historical GRAND remains separate.
PIANO\textquotesingle s Ocean LR $0.003$ is selected using three validation seeds
before ten paired final tests; the reported baseline cohorts retain LR $0.001$.
The reported EngRAD SONAR setting uses $10$ steps of size $0.05$ and
LR $0.0003$. The additional PEMS-BAY PIANO setting retains $L=3$ and gate-off
propagation, selecting LR $0.003$ with three validation fits before ten test
evaluations (Appendix~\ref{sec:r1-pems-tuning}). These cohorts retain their own
selection histories.
\paragraph{Main-table labels and reported settings.}
The main paper uses GRAND as a family label. The retained PubMed result is
GRAND-l, with fixed-graph linear diffusion; the forecasting rows and the state-dependent
operator in Table~\ref{tab:operator-comparison} use the nonlinear GRAND variant.
Table~\ref{tab:r1-baselines} uses PIANO\textquotesingle s separately selected Ocean LR $0.003$
and the original baseline cohorts. The original PIANO LR $0.001$ reference remains
in Appendix~\ref{app:ocean}. These entries have different selection budgets;
the comparison concerns the reported recipes, with PIANO\textquotesingle s selection
details in Appendix~\ref{app:r1-ocean-followups}.
\endgroup

\section{Controlled Mechanism Experiments}
\label{app:controlled}
Graph-wave-Scale tests adaptive spatial range and Springs tests
structural gating. Graph-wave-Speed controls for local propagation rate.
The original Wave archive has exact cross-split repeats and is treated as
shared-support replication. The source-disjoint controller comparison is in
Appendix~\ref{app:r1-feedback}.

\paragraph{Mechanism-figure details.}
In Figure~\ref{fig:r1-controlled-overview}, panel~(a) shows ten-seed
means and sample SDs for the gate-off Wave controller ladder at $(L,T)=(8,1)$,
with hollow markers for individual fits. Panel~(b) gives the effective radius
for 200 matched held-out families at one checkpoint
($\operatorname{Spearman}(\rho,\rho_\alpha)=0.943$).
Panel~(c) shows medians and interquartile ranges across three independently
trained models for the schedule interventions. Panel~(d) shows ten-seed paired
MSE ratios relative to the full model in each Springs coupling regime, with
sample SDs.

\subsection{Controlled-benchmark protocols}
\label{app:controlled-protocol}

\paragraph{NRI Springs.}
Each trajectory follows the NRI Springs protocol~\citep{nri2018} with a
newly sampled interaction graph. The benchmark contains $N=10$
particles, each represented by
$(x,y,\dot{x},\dot{y})$, with ten observed frames and twenty forecast
frames. The train/validation/test split is $8000/1000/1000$.

For connected particles, the pairwise spring force is proportional to
$\kappa A_{ij}(\mathbf p_j-\mathbf p_i)$.
At the same displacement, $\kappa=1.0$ yields ten times the force at
$\kappa=0.1$. The settings use the same graph-generation process.

Our mechanism-matched Springs experiments use the known-graph setting:
the sampled ground-truth interaction graph is provided to \method{},
One-hop Graph ODE, GRAND-nl, HOPE, and the learned-fixed and Boltzmann
controls. Broader forecasting baselines with fixed or learned graph
parameterisations are reported separately as contextual comparisons.
This isolates the ability to use the interaction topology from the
separate problem of inferring it. Because the graph is resampled across
trajectories, particles can occupy different structural roles and
exhibit different closed-walk masses. Springs therefore provides the
principal controlled test of the structural statistic
\[
c_i(\mathbf H,t)
=
\sum_{\ell=0}^{L}
\alpha_\ell(\mathbf H,t)(\hat A^\ell)_{ii}
\]
in Eq.~\eqref{eq:gate}, and of its node-wise modulation through
$\boldsymbol{\gamma}$ in Eq.~\eqref{eq:field}. The stiffness
$\kappa$ does not change $c_i$ directly; instead, it controls how
strongly the sampled graph affects the particle dynamics.

\paragraph{Model and optimisation settings.}
Except in the dedicated $L\times T$ analysis, Springs experiments use
the gate-enabled state--time controller
$\boldsymbol{\alpha}(\mathbf H,t)$ with
$L=8$ and integration horizon $T=0.5$. This configuration has $41.1$K
trainable parameters. In Table~\ref{tab:r1-controlled-original}, PIANO
uses one fourth-order Runge--Kutta (RK4) step over the integration horizon.
We train for forty epochs with batch size $64$, monitor validation MSE
and evaluate the final epoch on the test set.

\paragraph{Graph-wave family.}
Graph-wave is our frozen synthetic forecasting benchmark for
distinguishing two explanations for a broad spatial response. A
disturbance may reach distant nodes because those nodes interact
directly, or because the same local interaction propagates more rapidly
through successive graph hops. These mechanisms can produce visually
similar forecast footprints, but they require different forms of model
adaptation.

Both Graph-wave variants use the same fixed degree-$4$ circulant graph
with $N=64$, node features $(u,\dot u)$, ten observed frames, and
twenty forecast frames. The train/validation/test splits contain
$7998/999/999$ trajectories for Scale and $8000/1000/1000$ for Speed.
We estimate feature normalisation from each training set.

\textbf{Graph-wave-Scale} varies the spatial reach of the underlying interaction:
different regimes place strong direct influence on different
graph-distance ranges. It is therefore the principal benchmark for
testing whether the state-conditioned path weights
$\boldsymbol{\alpha}(\mathbf H,t)$ adapt the effective propagation
order in $M_\theta(\mathbf H,t)$.

\textbf{Graph-wave-Speed} instead keeps the same local spatial operator and
changes only how rapidly its effect propagates. It serves as a control
for the alternative explanation that the controller merely detects
differences in dynamical rate rather than adapting the spatial
interaction order.

Unless stated otherwise, Graph-wave comparisons use the gate-off
setting with $(L,T)=(8,1)$; the
$\boldsymbol{\alpha}(\mathbf H,t)$ model has $33.4$K trainable
parameters. PIANO uses the same RK4 scheme, batch size and training
budget as on Springs. For each of the ten seeds on each variant, the
final weights coincide with the weights at the lowest validation MSE.
The shared
topology and the mathematical construction of the two variants are
given in Appendix~\ref{app:graphwave-construction}.

\subsection{Construction and interpretation of Graph-wave}
\label{app:graphwave-construction}

We now formalise the two Graph-wave generators introduced in
Appendix~\ref{app:controlled-protocol} and relate them to the mechanisms
of \method{}. Both variants use the same fixed circulant lattice
\[
G=C_{64}(1,2),
\qquad
i\longleftrightarrow i\pm1,\;i\pm2
\pmod{64},
\]
which has degree four, $128$ undirected edges, and diameter $16$.
The forecasting model observes $G$ and the trajectory history, but not
the latent simulator parameter $\rho$ or $\nu$.

\begin{figure}[t]
\centering
\includegraphics[width=\linewidth]
{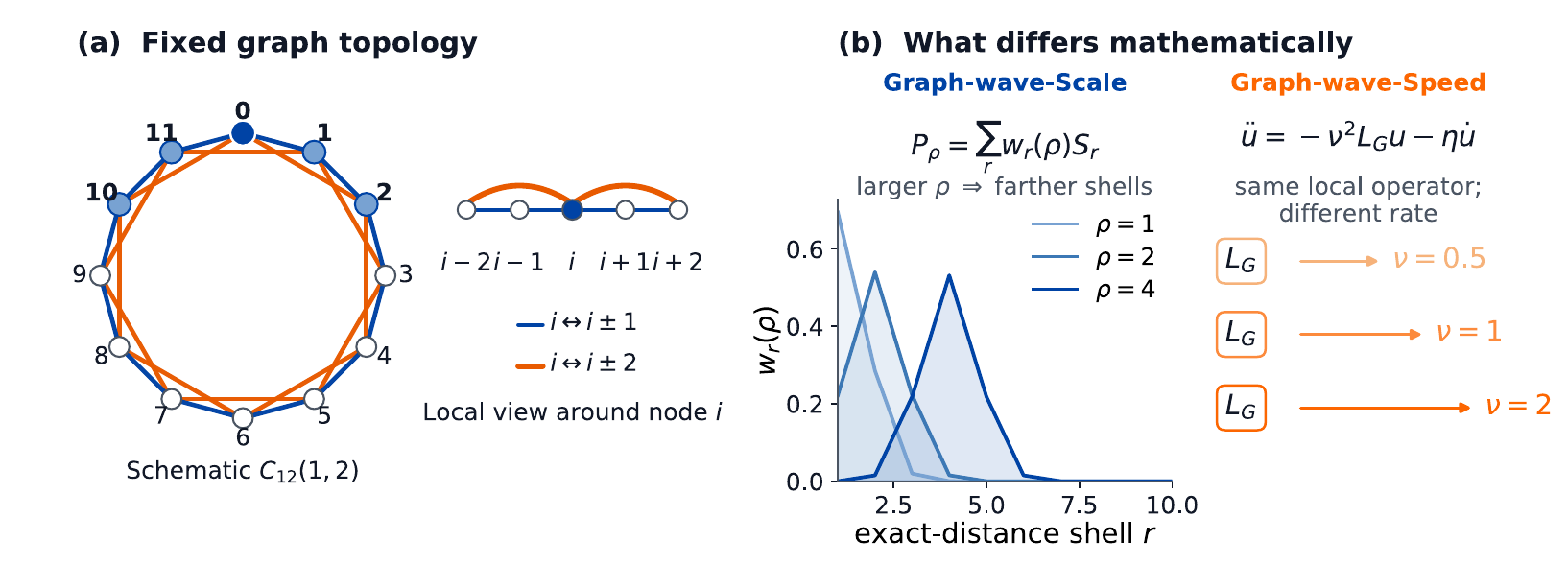}
\caption{\textbf{Topology and generative distinction of Graph-wave.}
\textbf{(a)} Both variants use the same fixed degree-$4$ circulant
lattice. The displayed $C_{12}(1,2)$ graph is a readable schematic of
the frozen $C_{64}(1,2)$ benchmark graph: blue edges connect
$i$ to $i\pm1$, and orange edges connect $i$ to $i\pm2$ modulo the
number of nodes.
\textbf{(b)} Graph-wave-Scale changes the spatial operator by shifting
direct interaction mass towards more distant exact-distance shells as
$\rho$ increases. Graph-wave-Speed instead retains the same local
Laplacian $L_G$ and changes only its coefficient $\nu^2$. Scale
therefore changes which graph regions directly influence a node,
whereas Speed changes how rapidly the same local interaction propagates.}
\label{fig:graphwave-definition}
\end{figure}

\paragraph{Graph-wave-Scale: changing spatial interaction range.}
For each graph distance $r$, define the shell matrix
\[
S_r(i,j)
=
\mathbf{1}\!\left[d_G(i,j)=r\right],
\]
and let $\widetilde S_r$ denote its row-normalised form. Thus,
$(\widetilde S_r\mathbf u)_i$ is the average displacement of nodes
lying at exact graph distance $r$ from node $i$. With
$R=\operatorname{diam}(G)=16$, we construct the scale-dependent
interaction operator
\[
P_\rho
=
\sum_{r=1}^{R}
w_r(\rho)\widetilde S_r,
\qquad
w_r(\rho)
=
\frac{
\exp\!\left[-(r-\rho)^2/(2\sigma_\rho^2)\right]
}{
\sum_{q=1}^{R}
\exp\!\left[-(q-\rho)^2/(2\sigma_\rho^2)\right]
},
\]
where $\sigma_\rho=0.75$ and
$\rho\in\{1,2,4\}$. The displacement field evolves according to
\[
\ddot{\mathbf u}(t)
=
-\omega^2\bigl(I-P_\rho\bigr)\mathbf u(t)
-\eta\dot{\mathbf u}(t),
\qquad
\omega=1.
\]

For node $i$, $(P_\rho\mathbf u)_i$ combines the current displacements
on the exact-distance shells surrounding $i$. When $\rho$ is small,
most interaction mass is assigned to nearby shells; increasing $\rho$
shifts this mass towards more distant shells. Consequently, $\rho$
changes which graph distances directly influence the instantaneous
acceleration of a node. This is fundamentally different from retaining
a local operator and merely allowing its influence to propagate faster
through repeated local interactions.

The latent scale $\rho$ and the corresponding operator $P_\rho$ are
used only by the simulator and are not provided to the forecasting
model. To isolate the effect of spatial range, trajectories are
organised into matched families that share the graph, source node,
pulse sign, and initial condition, and differ only in $\rho$.
Comparisons within a family therefore reflect a change in the
interaction range rather than a change in the initial disturbance.

\paragraph{Connection to \method{}.}
The mechanism through which \method{} can adapt its spatial reach is
the state-conditioned path mixture
\[
M_\theta(\mathbf H,t)
=
\sum_{\ell=0}^{L}
\alpha_\ell(\mathbf H,t)\hat A^\ell
\]
in Eq.~\eqref{eq:pathint}. Each power $\hat A^\ell$ represents
$\ell$-step graph propagation, and assigning more weight to larger
$\ell$ expands the effective receptive field of
$M_\theta(\mathbf H,t)$. Graph-wave-Scale therefore tests whether
$\boldsymbol{\alpha}(\mathbf H,t)$ adapts the effective propagation
order to the latent spatial regime indicated by the observed
trajectory.

To isolate this path-selection mechanism, the node-wise gate
$\boldsymbol{\gamma}$ in Eq.~\eqref{eq:field} is disabled by setting
$\boldsymbol{\gamma}=\mathbf 1$. The resulting comparison therefore
evaluates the adaptive spatial operator
$M_\theta(\mathbf H,t)$ without additional modulation from the
closed-walk statistic $c_i(\mathbf H,t)$.

\paragraph{Graph-wave-Speed: changing temporal propagation rate.}
Graph-wave-Speed uses the same fixed local graph Laplacian in every
regime:
\[
\ddot{\mathbf u}(t)
=
-\nu^2L_G\mathbf u(t)
-\eta\dot{\mathbf u}(t),
\qquad
\nu\in\{0.5,1,2\}.
\]
For a fixed state $\mathbf u(t)$, changing $\nu$ rescales the local
restoring acceleration by $\nu^2$. Relative to $\nu=1$, the coefficient
is one quarter as large for $\nu=0.5$ and four times as large for
$\nu=2$. Thus, larger $\nu$ makes the same local interaction act more
rapidly: its influence can accumulate through more successive graph
hops within the same physical time.

Crucially, $L_G$ is identical across all Speed regimes. Changing $\nu$
does not introduce direct coupling to new graph-distance shells or
alter which nodes interact instantaneously. It changes only the rate at
which the fixed local dynamics evolve. Graph-wave-Speed therefore
separates a faster-moving local wave from the genuinely different
spatial interaction operators used in Graph-wave-Scale.

\paragraph{Connection to \method{}.}
Graph-wave-Speed changes the magnitude and characteristic timescale of
the derivatives that the learned vector field
$f_\theta(\mathbf H,t)$ in Eq.~\eqref{eq:field} must reproduce, while
the simulator's spatial operator remains fixed. It therefore provides a
rate-control experiment for the state-conditioned path weights
$\boldsymbol{\alpha}(\mathbf H,t)$. In particular, it tests whether
changes in the learned path mixture can be induced merely by observing
a faster-propagating wavefront, even when the underlying direct spatial
coupling has not changed.

This control is important for interpreting Graph-wave-Scale. A broader
forecast footprint alone does not establish that the model has inferred
a broader direct interaction range, because faster local propagation can
also reach more distant nodes within a finite horizon. Graph-wave-Speed
therefore helps distinguish generic sensitivity to dynamical rate from
adaptation to the changing spatial operator tested by
Eq.~\eqref{eq:pathint}.

As in Graph-wave-Scale, the node-wise gate
$\boldsymbol{\gamma}$ in Eq.~\eqref{eq:field} is disabled by setting
$\boldsymbol{\gamma}=\mathbf 1$. The adaptive path mixture
$M_\theta(\mathbf H,t)$ remains active, but the closed-walk statistic
$c_i(\mathbf H,t)$ does not modulate the vector field. The experiment
therefore does not evaluate the structural gate.

Graph-wave-Speed should also not be interpreted as a direct test of the
integration horizon $T$. The model-side value of $T$ is fixed across
the Speed regimes. The simulator parameter $\nu$ changes how rapidly
the physical process evolves, whereas $T$ specifies how long the
learned vector field is integrated.

\begin{figure}[t]
  \centering
  \includegraphics[width=\linewidth]
  {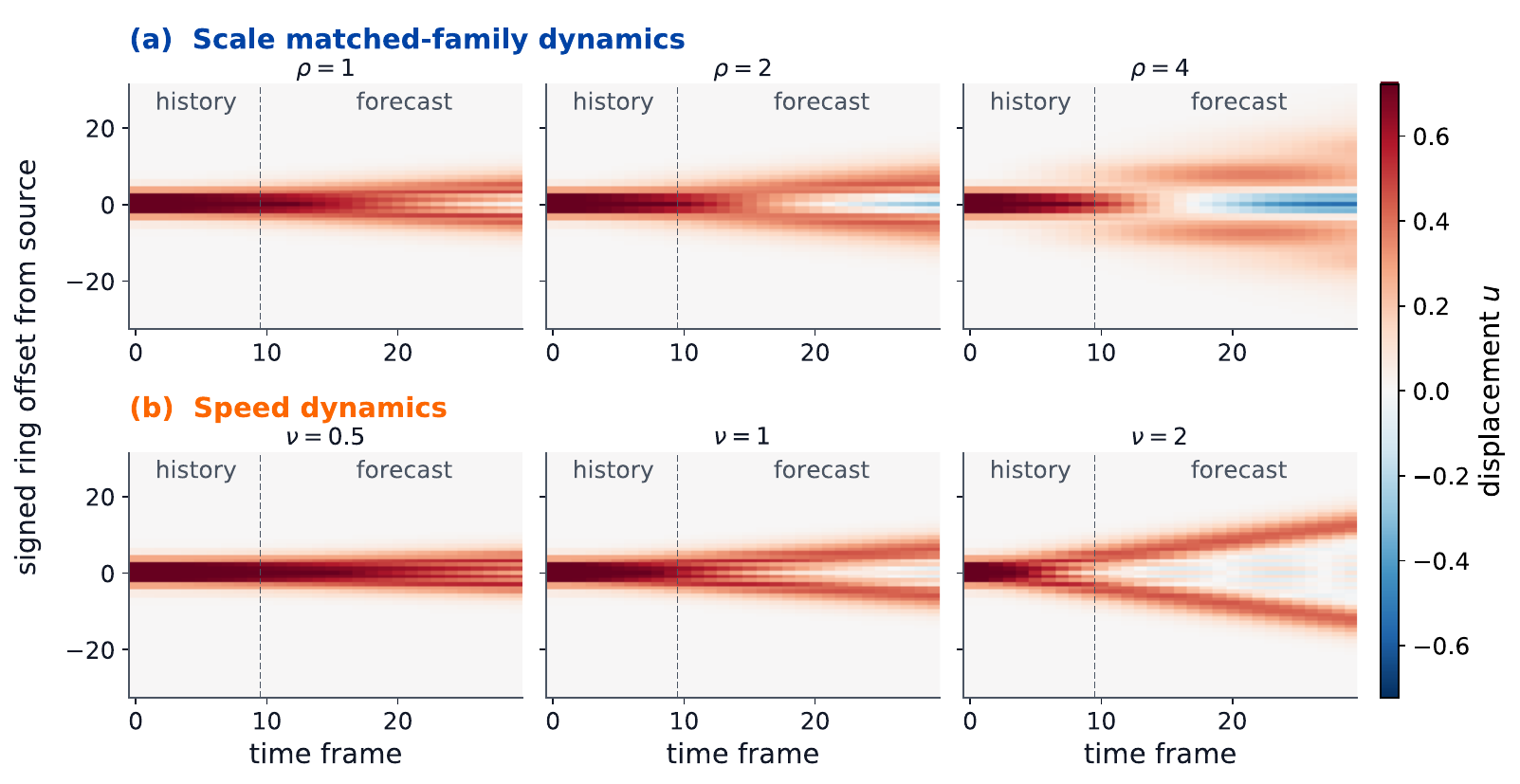}
  \caption{\textbf{Representative Graph-wave dynamics.}
  Nodes are ordered by signed circular displacement from the source, so
  the source appears at vertical offset zero. Colour denotes signed
  displacement $u$, and the dashed line separates the ten observed frames
  from the twenty forecast frames.
  \textbf{(a)} Graph-wave-Scale trajectories start from the same matched
  pulse but use different shell operators. Increasing $\rho$ shifts
  direct interaction mass towards more distant shells and produces a
  broader nonlocal response.
  \textbf{(b)} Graph-wave-Speed uses the same local Laplacian in every
  regime. Increasing $\nu$ causes the wavefront to travel farther within
  the same time horizon through faster accumulation of local
  interactions, rather than through new direct coupling to distant
  shells.}
  \label{fig:graphwave-dynamics}
  \end{figure}
  
  The two variants isolate different explanations for spatially broad
  dynamics. In Graph-wave-Scale, the simulator's spatial operator changes,
  directly probing whether the adaptive mixture
  $M_\theta(\mathbf H,t)$ in Eq.~\eqref{eq:pathint} selects an appropriate
  propagation order. In Graph-wave-Speed, the spatial operator remains
  local and fixed, while only the rate of the generated dynamics changes.
  It therefore controls for the possibility that
  $\boldsymbol{\alpha}(\mathbf H,t)$ responds primarily to the apparent
  speed of the trajectory rather than to its direct spatial interaction
  range.
  
  Graph-wave-Scale is consequently the principal benchmark for
  state-adaptive spatial-order selection. Graph-wave-Speed provides a
  complementary rate-control benchmark; the Scale-specific correlation and
  path-schedule interventions are then used to establish that the learned
  path weights are associated with, and functionally relevant to, the
  latent spatial regime.
  
\paragraph{Visualisation protocol.}
For visualisation, nodes are re-indexed by signed circular offset from
  the source,
  \[
  -\frac{N}{2},\ldots,-1,0,1,\ldots,\frac{N}{2}-1.
  \]
  Positive and negative offsets correspond to the two directions around
  the periodic ring. All panels use a shared colour scale centred at zero.
  The displayed trajectories are representative qualitative examples;
  all forecasting metrics are computed on the complete frozen test set.

\subsection{Complete forecasting comparison}
\label{app:controlled-comparisons}

\begin{table}[t]
\centering
\small
\setlength{\tabcolsep}{3.2pt}
\begin{tabular}{lcccc}
\toprule
Model
& Springs $\kappa{=}0.1$
& Springs $\kappa{=}1.0$
& Graph-wave-Scale
& Trainable params \\
& $(\times10^{-4})$
& $(\times10^{-3})$
& $(\times10^{-5})$
& (Scale / Springs) \\
\midrule
Graph WaveNet
 & 18.0\pmv{1.3} & 62.2\pmv{1.0}
 & 5.01\pmv{1.15} & 62.3K$^{\dagger}$ / 63.9K$^{\ddagger}$ \\
AGCRN
 & 14.2\pmv{1.4} & 48.4\pmv{5.7}
 & 42.3\pmv{4.7} & 752.0K$^{\dagger}$ / 761.8K$^{\ddagger}$ \\
LSTM
 & 21.4\pmv{0.6} & 156\pmv{2}
 & 59.3\pmv{5.6} & 53.3K$^{\dagger}$ / 56.4K$^{\ddagger}$ \\
\midrule
STGODE
 & 14.3\pmv{0.6} & 69.1\pmv{1.5}
 & 14.3\pmv{1.5} & 136.8K$^{\dagger}$ / 142.1K$^{\ddagger}$ \\
One-hop Graph ODE
 & 9.35\pmv{0.57}
 & 4.31\pmv{0.16}
 & 55.5\pmv{2.0}
 & 28.6K$^{\dagger}$ / 36.3K$^{\ddagger}$ \\
GRAND-nl
 & 11.7\pmv{0.2} & 55.0\pmv{0.7}
 & 105\pmv{4} & 32.6K$^{\dagger}$ / 40.3K$^{\ddagger}$ \\
STG-NCDE
 & 16.0\pmv{3.6} & 80.7\pmv{15.1}
 & 46.3\pmv{26.4} & 378.2K$^{\dagger}$ / 388.2K$^{\ddagger}$ \\
HOPE
 & 10.4\pmv{0.9} & 6.64\pmv{0.26}
 & 71.7\pmv{4.2} & 28.6K$^{\dagger}$ / 36.3K$^{\ddagger}$ \\
GG-ODE
 & 349\pmv{61} & 137\pmv{7}
 & 28.5\pmv{9.4} & 149.8K$^{\dagger}$ / 150.1K$^{\ddagger}$ \\
CSG-ODE
 & 22.4\pmv{1.5} & 48.6\pmv{4.4}
 & \textbf{3.26}\pmv{0.58} & 553.7K$^{\dagger}$ / 548.3K$^{\ddagger}$ \\
Learned fixed $\boldsymbol{\alpha}$
 & 7.56\pmv{0.74}
 & \secondbest{3.98}\pmv{0.16}
 & 8.61\pmv{1.37}
 & 28.6K$^{\dagger}$ / 36.3K$^{\ddagger}$ \\
Boltzmann fixed $\boldsymbol{\alpha}$
 & \textbf{3.81}\pmv{0.67}
 & 7.07\pmv{0.40}
 & ---
 & --- / 36.3K$^{\ddagger}$ \\
\method{}
 & \secondbest{5.28}\pmv{0.75}
 & \textbf{3.79}\pmv{0.13}
 & \secondbest{3.79}\pmv{0.65}
 & 33.4K$^{\dagger}$ / 41.1K$^{\ddagger}$ \\
\bottomrule
\end{tabular}
\caption{\textbf{Controlled forecasting MSE.}
Results are mean $\pm$ sample SD over ten seeds. Rows above the midrule
are discrete or recurrent forecasters; rows below are continuous-time
graph models and mechanism controls.
Graph-wave-Scale uses one fixed adjacency shared by all trajectories.
For Springs, \method{}, One-hop Graph ODE, GRAND-nl, HOPE, and the
learned-fixed and Boltzmann controls receive the observed
per-trajectory adjacency. Graph WaveNet, STGODE, GG-ODE, and CSG-ODE
use a mean-training global adjacency because their implementations
assume a shared graph; AGCRN and STG-NCDE learn adaptive graphs, and
LSTM is graph-free. Springs comparisons across these graph-access
groups are therefore contextual rather than strictly matched.
The learned fixed controller uses one trainable global mixture
$\boldsymbol{\alpha}=\operatorname{softmax}(\mathbf z)$ independent of
state and time. The Boltzmann controller uses the non-trainable
low-order prior $\alpha_\ell\propto e^{-\ell}$ and is evaluated only on
Springs. For the Boltzmann controller, the reported count excludes its
nine non-trainable path logits.
Bold and underlined entries denote the best and second-best
displayed means in each column.
Graph-wave-Speed is reported separately in
Appendix~\ref{app:controlled-speed}.
$^{\dagger}$Graph-wave-Scale with
$\boldsymbol{\gamma}=\mathbf 1$;
$^{\ddagger}$Springs with the node-wise gate enabled where applicable.}
\label{tab:controlled-main}
\end{table}

Table~\ref{tab:controlled-main} reports the principal comparison.
On Graph-wave-Scale, CSG-ODE obtains the lowest mean MSE, followed by
\method{} and Graph WaveNet. Relative to \method{}, CSG-ODE is better on
seven of ten matched seeds, with paired mean difference
\[
\operatorname{MSE}_{\mathrm{CSG\text{-}ODE}
}
-
\operatorname{MSE}_{\method{}}
\approx
-5.3\times10^{-6},
\]
but uses approximately $16.6\times$ as many trainable parameters.
The result therefore supports a favourable accuracy--parameter
trade-off rather than absolute superiority in Scale MSE.

The exact gate-off Scale / gate-on Springs parameter counts for the
controlled models are:
$28{,}586/36{,}306$ for One-hop and HOPE,
$32{,}617/40{,}337$ for GRAND-nl,
$28{,}595/36{,}316$ for the learned fixed controller, and
$33{,}395/41{,}118$ for \method{}.
The Boltzmann controller has $36{,}316$ total parameters on Springs, of
which $36{,}307$ are trainable because its nine path logits are frozen.
Table~\ref{tab:controlled-main} reports rounded counts.

\subsection{Graph-wave controller ablations and interventions}
\label{app:controlled-controllers}

\begin{table}[!htbp]
\centering
\small
\setlength{\tabcolsep}{3.5pt}
\begin{tabular}{lccc}
\toprule
Controller
& Scale MSE ($\times10^{-5}$) $\downarrow$
& Params
& Relative MSE \\
\midrule
$\boldsymbol{\alpha}(H)$
& $3.81\pmv{0.62}$ & 33.3K & $1.01$ \\
$\boldsymbol{\alpha}(t)$
& $8.30\pmv{1.19}$ & 29.3K & $2.19$ \\
Wide $\boldsymbol{\alpha}(t)$
& $8.57\pmv{0.93}$ & 31.4K & $2.26$ \\
Learned fixed $\boldsymbol{\alpha}$
& $8.61\pmv{1.37}$ & 28.6K & $2.27$ \\
Uniform $\boldsymbol{\alpha}$
& $11.7\pmv{1.5}$ & 28.6K & $3.09$ \\
One-hop Graph ODE
& $55.5\pmv{2.0}$ & 28.6K & $14.6$ \\
GRAND-nl
& $105\pmv{4}$ & 32.6K & $27.7$ \\
HOPE
& $71.7\pmv{4.2}$ & 28.6K & $18.9$ \\
$\boldsymbol{\alpha}(H,t)$
& $\mathbf{3.79}\pmv{0.65}$ & 33.4K & $1.00$ \\
\bottomrule
\end{tabular}
\caption{Graph-wave-Scale gate-off controller ladder with
$(L,T)=(8,1)$. Results are mean $\pm$ sample SD over ten seeds; relative MSE is
normalised by $\boldsymbol{\alpha}(H,t)$.
Learned fixed $\boldsymbol{\alpha}$ denotes a trainable global mixture
$\boldsymbol{\alpha}=\operatorname{softmax}(\mathbf z)$ independent of
state and time.}
\label{tab:controlled-ladder}
\end{table}

For a representative checkpoint (seed $42$), the learned effective
radius tracks both the hidden interaction scale and the empirical
$90\%$-energy propagation radius across $200$ matched held-out families:
\[
\operatorname{Spearman}(\rho,\rho_\alpha)
=
\operatorname{Spearman}(r_{0.9},\rho_\alpha)
=
0.943.
\]
Correlation alone does not establish that the learned schedule affects
the forecast, so we also intervene on $\boldsymbol{\alpha}$. At each
matched solver time, we replace only the simplex-normalised path-weight
vector while retaining the recipient state, network parameters, and all
remaining vector-field computations; donor schedules are evaluated at
the same integration time.

For seed $42$, native MSE $3.44\times10^{-5}$ increases to
$8.44\times10^{-2}$ after same-family schedule permutation and to
$1.33$--$2.30\times10^{-1}$ under local--nonlocal cross-swaps.
Replication with independently trained seeds $42$, $1$, and $2$
confirms the effect: the median native MSE is
$3.46\times10^{-5}$, compared with $2.20\times10^{-1}$ under the
local-to-nonlocal intervention. Thus, the learned path profile has a
functional effect on prediction rather than serving only as a
correlated diagnostic. This shared-support intervention does not isolate the added
value of ongoing feedback over an input-conditioned frozen schedule. The separately
retrained $H_0$ and $H_0,t$ controls in Appendix~\ref{app:r1-feedback} address that
comparison; their declared paired intervals include zero.

\subsection{Springs component and gate ablations}
\label{app:controlled-springs}

\begin{table}[!htbp]
\centering
\small
\setlength{\tabcolsep}{3.2pt}
\begin{tabular}{llcc}
\toprule
Path weights
& Gate
& $\kappa=0.1$ ($\times10^{-4}$)
& $\kappa=1.0$ ($\times10^{-3}$) \\
\midrule
Adaptive $\boldsymbol{\alpha}(H,t)$
& On
& $5.28\pmv{0.75}$
& $3.79\pmv{0.13}$ \\
Adaptive $\boldsymbol{\alpha}(H,t)$
& Off
& $9.09\pmv{0.35}$
& $3.78\pmv{0.13}$ \\
\addlinespace
Learned fixed $\boldsymbol{\alpha}$
& On
& $7.56\pmv{0.74}$
& $3.98\pmv{0.16}$ \\
Learned fixed $\boldsymbol{\alpha}$
& Off
& $7.52\pmv{0.74}$
& $3.98\pmv{0.16}$ \\
\addlinespace
Boltzmann fixed $\boldsymbol{\alpha}$
& On
& $3.81\pmv{0.67}$
& $7.07\pmv{0.40}$ \\
Boltzmann fixed $\boldsymbol{\alpha}$
& Off
& $3.79\pmv{0.64}$
& $7.06\pmv{0.39}$ \\
\bottomrule
\end{tabular}
\caption{
Springs path-controller and gate ablation over ten seeds.
The learned fixed controller uses a trainable global mixture
$\boldsymbol{\alpha}=\operatorname{softmax}(\mathbf z)$ independent of
state and time. The Boltzmann controller uses the non-trainable prior
$\alpha_\ell\propto e^{-\ell}$.
}
\label{tab:ablation}
\end{table}

The expanded ablation distinguishes a trainable static controller from
a hand-specified low-order prior. At $\kappa=0.1$, the full adaptive
model improves upon the learned-fixed gate-on controller by
$2.28\times10^{-4}$ MSE, with a paired $95\%$ interval of
approximately $\pm4.5\times10^{-5}$. This difference should not be
attributed to path adaptation alone: removing the gate increases the
adaptive controller's MSE to $9.09\times10^{-4}$, whereas the
learned-fixed result remains essentially unchanged at
$7.52\times10^{-4}$. The weak-coupling gain therefore reflects an
interaction between state-adaptive path selection and topology-aware
gating. The Boltzmann schedule remains strongest overall, indicating
that its predefined low-order bias is particularly well matched to this
regime.

At $\kappa=1.0$, the gate has negligible effect for all three path
controllers. The adaptive controller improves over the learned fixed
mixture by $1.90\times10^{-4}$, with a paired $95\%$ interval of
approximately $\pm5.4\times10^{-5}$, while both substantially
outperform the Boltzmann prior. This regime therefore provides the
cleaner evidence that state-adaptive path selection improves upon a
trainable trajectory-independent mixture.

\begin{table}[!htbp]
\centering
\small
\setlength{\tabcolsep}{3.5pt}
\begin{tabular}{lcc}
\toprule
Gate variant
& $\kappa=0.1$ ($\times10^{-4}$)
& $\kappa=1.0$ ($\times10^{-3}$) \\
\midrule
Full & $5.28\pmv{0.75}$ & $3.79\pmv{0.13}$ \\
Structure-only & $\mathbf{4.38}\pmv{0.19}$ & $3.96\pmv{0.25}$ \\
Feature-only & $9.12\pmv{0.35}$ & $3.79\pmv{0.12}$ \\
Shuffled $c_i$ & $8.85\pmv{0.38}$ & $3.79\pmv{0.13}$ \\
No gate & $9.09\pmv{0.35}$ & $3.78\pmv{0.13}$ \\
\bottomrule
\end{tabular}
\caption{Springs gate decomposition over ten seeds. At $\kappa=0.1$,
correctly aligned closed-walk information is load-bearing; at $\kappa=1.0$,
full and feature-only means coincide at the displayed precision.}
\label{tab:springs-gate}
\end{table}

At $\kappa=0.1$, the improvement of the full gate over the feature-only
variant remains substantial across tertiles of
$V_c=\operatorname{Var}_i(c_i)$
($|\Delta|\approx3.6$--$4.0\times10^{-4}$), but does not increase
monotonically with $V_c$. We therefore interpret this result as evidence
that correctly aligned structural information matters, not that the
benefit scales monotonically with the heterogeneity statistic.

\subsection{Path order and integration horizon}
\label{app:controlled-lt}

\begin{table}[!htbp]
\centering
\small
\setlength{\tabcolsep}{4pt}
\begin{tabular}{lcccc}
\toprule
$L\backslash T$ & $0.5$ & $1.0$ & $2.0$ & $4.0$ \\
\midrule
1 & $45.4$ & $27.0$ & $19.6$ & $17.2$ \\
2 & $36.9$ & $20.8$ & $11.1$ & $9.28$ \\
4 & $9.72$ & $8.16$ & $6.17$ & $4.57$ \\
8 & $5.42$ & $3.79$ & $2.65$ & $\mathbf{2.56}$ \\
\bottomrule
\end{tabular}
\caption{Graph-wave-Scale test MSE ($\times10^{-5}$) across maximum
path order $L$ and integration horizon $T$ for
$\boldsymbol{\alpha}(H,t)$ with the gate disabled. Cell $(8,1)$ uses
ten seeds; all other cells use three seeds.}
\label{tab:t4}
\end{table}

On Graph-wave-Scale, increasing either $L$ or $T$ reduces the displayed
mean MSE, with diminishing returns at larger values. The
validation-selected canonical setting $(8,1)$ remains close to the
best-performing region while retaining a shorter integration horizon
than $(8,2)$ or $(8,4)$. The grid supports complementary,
task-dependent effects of $L$ and $T$; it does not establish
interchangeability.

On Springs with $\kappa=0.1$ (three seeds, gate enabled), increasing $T$
does not consistently improve prediction. In particular, the Boltzmann
fixed schedule degrades as $T$ grows, while the canonical
$(L,T)=(8,0.5)$ setting remains near-best for that controller. The
interaction between path order and integration horizon is therefore
dataset-dependent.

\subsection{Size, symmetry, source, and topology sensitivity}
\label{app:topology}

\begin{table}[!htbp]
\centering
\small
\setlength{\tabcolsep}{3.5pt}
\begin{tabular}{lccc}
\toprule
Controller
& $N=64$ (10 seeds)
& $N=128$ (5 seeds)
& $N=256$ (3 seeds) \\
\midrule
$\boldsymbol{\alpha}(H,t)$
& $3.79\pmv{0.65}\times10^{-5}$
& $1.14\pmv{0.22}\times10^{-5}$
& $2.09\pmv{0.40}\times10^{-6}$ \\
$\boldsymbol{\alpha}(t)$
& $8.30\pmv{1.19}\times10^{-5}$
& $1.58\pmv{0.17}\times10^{-5}$
& $1.85\pmv{0.33}\times10^{-6}$ \\
Learned fixed $\boldsymbol{\alpha}$
& $8.61\pmv{1.37}\times10^{-5}$
& $1.91\pmv{0.22}\times10^{-5}$
& $2.22\pmv{0.22}\times10^{-6}$ \\
One-hop
& $5.55\pmv{0.20}\times10^{-4}$
& $1.92\pmv{0.15}\times10^{-4}$
& $5.39\pmv{0.84}\times10^{-5}$ \\
\bottomrule
\end{tabular}
\caption{Circulant Graph-wave-Scale size sensitivity with the gate
disabled. Because the discretisation changes with $N$, comparisons
should be made within each column; absolute MSE is not directly
comparable across sizes.
Learned fixed $\boldsymbol{\alpha}$ denotes a trainable global mixture
independent of state and time.}
\label{tab:controlled-size}
\end{table}

At $N=128$,
\[
\frac{
\operatorname{MSE}_{\alpha(t)}
}{
\operatorname{MSE}_{\alpha(H,t)}
}
=
1.38,
\]
so state conditioning remains beneficial. At $N=256$, based on only
three seeds, the corresponding ratio is $0.88$, and the time-only
controller has a slightly lower mean. We therefore treat the
$N=256$ ordering as provisional rather than claiming monotonic size
robustness.

A circular relabelling test gives an MSE ratio of approximately $1.000$,
supporting permutation consistency on the circulant graph. With $16$ of
the $64$ source nodes held out from training, three-seed MSE is
$6.62\pmv{1.29}\times10^{-5}$, compared with
$3.96\pmv{1.08}\times10^{-5}$ for a standard checkpoint evaluated on
the same held-out-source test set. The degradation is $1.67\times$ but
does not indicate collapse. For the calibrated $\rho=4$ trajectories,
approximately $9.8\%$ of the energy mass reaches offsets affected by
periodic wrap-around, confirming that wrap-around is present but not
dominant.

\begin{table}[!htbp]
\centering
\small
\setlength{\tabcolsep}{3.2pt}
\begin{tabular}{lccc}
\toprule
Controller
& Circulant
& Toroidal
& Random regular \\
\midrule
$\boldsymbol{\alpha}(H,t)$
& $3.79\pmv{0.65}\times10^{-5}$
& $2.76\pmv{0.24}\times10^{-5}$
& $1.63\pmv{0.56}\times10^{-4}$ \\
Wide $\boldsymbol{\alpha}(t)$
& $8.57\pmv{0.93}\times10^{-5}$
& $2.00\pmv{0.53}\times10^{-5}$
& $1.16\pmv{0.20}\times10^{-4}$ \\
Learned fixed $\boldsymbol{\alpha}$
& $8.61\pmv{1.37}\times10^{-5}$
& $1.82\pmv{0.38}\times10^{-5}$
& $2.04\pmv{0.74}\times10^{-4}$ \\
One-hop
& $5.55\pmv{0.20}\times10^{-4}$
& $4.40\pmv{0.82}\times10^{-5}$
& $1.89\pmv{0.18}\times10^{-4}$ \\
\midrule
$r_{\mathrm{topo}}$
& $2.26$ & $0.72$ & $0.71$ \\
\bottomrule
\end{tabular}
\caption{Within-topology Graph-wave-Scale training with degree-matched
graphs and ten seeds per controller. We define
$r_{\mathrm{topo}}
=
\operatorname{MSE}_{\mathrm{wide}\text{-}t}/
\operatorname{MSE}_{\alpha(H,t)}$; values above one favour state
conditioning.
Learned fixed $\boldsymbol{\alpha}$ denotes a trainable global mixture
independent of state and time.}
\label{tab:controlled-topology}
\end{table}

State conditioning clearly improves performance on the circulant graph
but not on the tested toroidal or random-regular graphs. Off-circulant
diagnostics nevertheless show that the controller remains associated
with latent $\rho$ and that schedule swapping still perturbs the
forecast, so the result is not explained solely by an inability to
infer the scale variable. We therefore treat the circulant graph as the
positive mechanism-isolation setting and report the off-circulant
results as a limitation. Zero-shot topology transfer is not claimed.

\subsection{Graph-wave-Speed and legacy Graph-wave}
\label{app:controlled-speed}

\begin{table}[!htbp]
\centering\small
\setlength{\tabcolsep}{4pt}
\begin{tabular}{@{}lccccc@{}}\toprule
Controller & $\boldsymbol\alpha(H,t)$ & $\boldsymbol\alpha(H)$ & $\boldsymbol\alpha(t)$ & Learned fixed $\boldsymbol\alpha$ & Uniform $\boldsymbol\alpha$\\\midrule
$10^5$MSE$\downarrow$ & $\mathbf{1.87}\pmv{0.16}$ & $1.99\pmv{0.25}$ & $3.02\pmv{0.49}$ & $2.90\pmv{0.39}$ & $2.92\pmv{0.34}$\\\bottomrule
\end{tabular}
\caption{Graph-wave-Speed, gate off and $(L,T)=(8,1)$: mean $\pm$ sample SD over ten seeds. This fixed-local-operator test varies propagation rate; the principal spatial-order study uses Scale. Learned fixed $\boldsymbol\alpha$ is a global trainable mixture independent of state and time.}
\label{tab:controlled-speed}
\end{table}

The matched One-hop, GRAND-nl, and HOPE baselines obtain
$8.89\pmv{1.10}\times10^{-4}$,
$6.45\pmv{2.27}\times10^{-3}$, and
$4.07\pmv{0.24}\times10^{-3}$, respectively. Relative to
$\boldsymbol{\alpha}(H,t)$, GRAND-nl is approximately $345\times$
worse on Speed. The legacy $N=20$ Graph-wave results are retained only
for historical continuity and are not mixed into
Table~\ref{tab:controlled-main}.

\subsection{Graph-access fairness}
\label{app:controlled-nri}

The mechanism-matched Springs comparisons use the per-trajectory
ground-truth adjacency for \method{}, One-hop Graph ODE, GRAND-nl,
HOPE, and the learned-fixed and Boltzmann controls. The broader table
also includes models whose canonical implementations use a
mean-training global graph, models that learn an adaptive graph, and a
graph-free LSTM. These rows are retained as contextual forecasting
baselines but are not interpreted as a strictly graph-access-matched
ranking.

Original NRI belongs to a separate latent-graph setting because it must
infer the interaction graph. We omit NRI and NRI-oracle rather than
mixing that setting with the observed-graph mechanism comparison
without a protocol-compatible implementation.

\subsection{Graph-wave-Scale: shared-support replication}
\label{sec:r1-wave-comparison}
The fixed $64$-node circulant task predicts $20$ frames from $10$ observations.
These sample-weighted scores replicate the original shared-support archive using
$4,960$ updates and batch $64$; the source-disjoint controller study is reported
separately in Appendix~\ref{app:r1-feedback}. PathNN-SP length $8$ and PH-DGN-C with
two iterations are fixed supplementary recipes. PIANO has lower mean error than the
four multi-hop/path comparators; A-DGN and SONAR have lower means in this replication. Propagation recipes are in Appendix~\ref{app:r1-settings}.

\begin{table}[!htbp]\centering\small
\setlength{\tabcolsep}{4pt}
\begin{minipage}[t]{0.49\linewidth}\centering
\textit{Baselines}\par\smallskip
\begin{tabular}{@{}lrr@{}}\toprule
Model & Params & MSE ($\times10^{-5}$)$\downarrow$\\\midrule
MixHop & 32.7K & \ensuremath{6.177\,{\scriptstyle\pm 0.974}} \\
PAN convolution & 32.8K & \ensuremath{26.543\,{\scriptstyle\pm 4.138}} \\
DReW & 140.9K & \ensuremath{5.299\,{\scriptstyle\pm 0.699}} \\
PathNN-SP & 57.7K & \ensuremath{8.204\,{\scriptstyle\pm 1.464}} \\
PDE-GCN & 32.6K & \ensuremath{19.263\,{\scriptstyle\pm 2.649}} \\
\bottomrule\end{tabular}\end{minipage}\hfill
\begin{minipage}[t]{0.49\linewidth}\centering
\textit{Baselines and PIANO}\par\smallskip
\begin{tabular}{@{}lrr@{}}\toprule
Model & Params & MSE ($\times10^{-5}$)$\downarrow$\\\midrule
GraphCON & 32.7K & \ensuremath{29.724\,{\scriptstyle\pm 4.515}} \\
A-DGN & 32.7K & \ensuremath{2.178\,{\scriptstyle\pm 0.433}} \\
PH-DGN-C & 28.6K & \ensuremath{13.561\,{\scriptstyle\pm 1.866}} \\
SWAN & 36.8K & \ensuremath{21.839\,{\scriptstyle\pm 4.098}} \\
SONAR & 49.3K & \ensuremath{\mathbf{1.733}\,{\scriptstyle\pm 0.973}} \\
\midrule
PIANO & 33.4K & \ensuremath{3.893\,{\scriptstyle\pm 0.621}} \\
\bottomrule\end{tabular}\end{minipage}
\caption{Graph-wave-Scale: shared-support replication, mean $\pm$ sample SD over ten seeds. Bold ranks all displayed means.}
\label{tab:r1-wave}
\end{table}

\subsection{Matched initial-state controllers}
\label{sec:r1-feedback-controls}
\label{app:r1-feedback}
We independently train full $\alpha(H(t),t)$, frozen $\alpha(H_0,0)$ and
initial-state/time $\alpha(H_0,t)$ controllers with identical capacity, solver and
training/checkpoint rules within each dataset. All use four RK4 field evaluations;
controller calls are $4/1/4$, and frozen-controller gradients are retained.
Learned-global-fixed instead optimizes one input-independent simplex vector and removes
the controller network: Wave/SEVIR capacity falls from $33,393/69,910$ to
$28,593/65,430$ parameters. The analytical Boltzmann prior is nonlearnable.

The supplementary shared trainable-mixture reference gives
$10^5$MSE $7.650\pm0.747$ on source-disjoint Wave and
$10^3$MSE $6.6023\pm0.1021$ on bounded SEVIR. Its reduced capacity distinguishes
this input-independent-mixture comparison from the matched feedback controls.

\begin{table}[htbp]\centering\small

\begin{tabularx}{\textwidth}{@{}>{\raggedright\arraybackslash}Xrrrr@{}}\toprule
Dataset / metric & Full $H(t),t$ & Frozen $H_0$ & Initial $H_0,t$ & Params/arm\\\midrule
Wave source-disjoint; $10^5$MSE & $\mathbf{3.874}{\scriptscriptstyle\,\pm 0.620}$ & $4.087{\scriptscriptstyle\,\pm 0.686}$ & $4.144{\scriptscriptstyle\,\pm 0.823}$ &33,393\\
Wave shared support; $10^5$MSE & $\mathbf{3.893}{\scriptscriptstyle\,\pm 0.621}$ & $4.175{\scriptscriptstyle\,\pm 0.825}$ & $4.206{\scriptscriptstyle\,\pm 0.856}$ &33,393\\
Bounded SEVIR; $10^3$MSE & $\mathbf{6.6036}{\scriptscriptstyle\,\pm 0.0572}$ & $6.6199{\scriptscriptstyle\,\pm 0.1002}$ & $6.6147{\scriptscriptstyle\,\pm 0.0622}$ &69,910\\
PubMed; accuracy (\%) & $89.640{\scriptscriptstyle\,\pm 0.550}$ & $89.632{\scriptscriptstyle\,\pm 0.684}$ & $\mathbf{89.670}{\scriptscriptstyle\,\pm 0.500}$ &40,903\\
ogbn-arxiv; accuracy (\%) & $67.300{\scriptscriptstyle\,\pm 0.573}$ & $\mathbf{67.385}{\scriptscriptstyle\,\pm 0.460}$ & $67.199{\scriptscriptstyle\,\pm 0.658}$ &19,500\\
Peptides-func; AP & $0.5990{\scriptscriptstyle\,\pm 0.0061}$ & $0.6007{\scriptscriptstyle\,\pm 0.0103}$ & $\mathbf{0.6044}{\scriptscriptstyle\,\pm 0.0099}$ &66,645\\
\bottomrule\end{tabularx}
\caption{Trained controllers, mean $\pm$ sample SD over ten paired fits; gates off.}
\label{tab:r1-feedback}
\end{table}

Full lowers source-disjoint Wave mean MSE by $5.2\%/6.5\%$ relative to the
initial-state controls; other effects are smaller or task dependent. All twelve
full-minus-control $97.5\%$ paired fitted-seed bootstrap intervals include zero,
leaving the additional feedback benefit uncertain in these six settings; equivalence was not tested.

Source-disjoint Wave uses gate-off $L=8$, $T=1$ and $4,960$ updates; the shared-support
replication remains separate. Bounded SEVIR uses $1,024/256/512$ disjoint train/validation/test
events, four windows per event and $5\to2$ forecasts at $128\times128$ resolution.
Its protocol is separate from the original full-volume SEVIR comparison.

\paragraph{EngRAD extension.}
Ten independently trained paired controls share the gate-off architecture, $56,188$ parameters, RK4 solver and forecasting recipe; full-model references are reused.

\begin{table}[!htbp]\centering\small
\setlength{\tabcolsep}{8pt}
\begin{tabular}{@{}lccc@{}}\toprule
Controller & Full $\alpha(H(t),t)$ & $H_0$-frozen & $H_0,t$-conditioned\\\midrule
Std. MAE$\downarrow$ & \ensuremath{0.422762\,{\scriptstyle\pm 0.001359}} & \ensuremath{0.422762\,{\scriptstyle\pm 0.001353}} & \ensuremath{0.422762\,{\scriptstyle\pm 0.001354}}\\
\bottomrule\end{tabular}
\caption{EngRAD controller variants, mean $\pm$ sample SD over ten paired seeds.}
\label{tab:r1-engrad-feedback}
\end{table}

The three means are nearly identical. Both separately declared $97.5\%$ paired fitted-seed bootstrap intervals include zero, characterizing the small observed feedback effect; equivalence was not tested.

\paragraph{Peptides-func applicability.}
Peptides studies use official splits, nine categorical atom features and no bond
features~\citep{lrgb2022}, interface width $128$, batch $32$, an $80$-epoch ceiling
and validation-AP checkpointing. The architectural cohort uses LR $0.001$ and
patience $20$; the separate gate-off controller study uses $L=10$, LR $0.003$
and patience $20$. PIANO component controls share that study's LR and training rule;
host-matched MixHop/PAN retain their selected recipes, with fixed-recipe hardware
bridges for two migrated seeds. Evolving-state PIANO reaches AP $0.5990$, versus
$0.5815$ for one-hop ($585$ fewer parameters) and $0.6155$ for host-matched MixHop.
This supports useful multi-order propagation while additional feedback gains remain
uncertain. The independently initialized gate cohort remains separate.

\paragraph{Ocean trained-controller extension.}
The comparison retains the selected full-gate $L=3$, LR $0.003$ recipe:
eight observed and four forecast weeks on 944 nodes, 16-dimensional node
identities, 43,083 parameters, batch 16 and forty epochs. Ten completed
full-model references are reused; the two initial-state arms train independently
with identical initialization, minibatch order, optimizer, scheduler and
final-epoch checkpoint rule. Each solve uses four RK4 field evaluations,
with controller calls $4/1/4$ and differentiable caches cleared after every solve.
The full gate is retained in every arm. Mean ACC is the primary metric;
lead-wise ACC is reported descriptively. Evaluation-only validation
interventions remain separate from these trained test results.
\begin{table}[!htbp]\centering\small
\setlength{\tabcolsep}{5pt}
\begin{tabular}{@{}lccc@{}}\toprule
Controller & ACC$_{+1}\uparrow$ & ACC$_{+4}\uparrow$ & Mean ACC$\uparrow$\\\midrule
$H_0$-frozen & 0.78414\pmv{0.00071} & 0.32996\pmv{0.00157} & 0.52311\pmv{0.00097}\\
$H_0,t$-conditioned & 0.78413\pmv{0.00071} & 0.33002\pmv{0.00157} & 0.52315\pmv{0.00097}\\
Full $\alpha(H(t),t)$ & \textbf{0.78454}\pmv{0.00075} & \textbf{0.33182}\pmv{0.00177} & \textbf{0.52451}\pmv{0.00130}\\
\bottomrule\end{tabular}
\caption{Ocean trained controllers, mean $\pm$ sample SD over ten paired seeds per arm. Bold marks the best mean in each metric.}
\label{tab:r1-ocean-feedback-leads}
\end{table}
\noindent\begin{minipage}{\linewidth}
Full-minus-control Mean ACC contrasts are $H_0$: +0.001395, $[+0.000899,+0.001887]$, 10/10 favorable pairs; $H_0,t$: +0.001353, $[+0.000878,+0.001799]$, 10/10 favorable pairs. These are the separately declared $97.5\%$ paired fitted-seed percentile bootstrap intervals, with one million resamples; they are not fresh-event population intervals.
\end{minipage}\par

\subsection{Feature and structural gating}
\label{sec:r1-gate-decomposition}
\label{app:r1-gates}
Each task independently trains full, feature-only, structure-only and disabled
gates with its declared initialization. The structure-specific comparison is full
minus feature-only. Peptides uses centered initialization; these attribution cohorts
remain separate from the architectural comparisons.

\begin{table}[htbp]\centering\small

\begin{tabularx}{\textwidth}{@{}>{\raggedright\arraybackslash}Xrrrr@{}}\toprule
Dataset / metric & Full & Feature only & Structure only & Gate off\\\midrule
PubMed accuracy(\%)$\uparrow$ & $89.599{\scriptscriptstyle\,\pm 0.583}$ & $89.432{\scriptscriptstyle\,\pm 0.766}$ & $\mathbf{89.701}{\scriptscriptstyle\,\pm 0.634}$ & $89.640{\scriptscriptstyle\,\pm 0.550}$\\
ogbn-arxiv accuracy(\%)$\uparrow$ & $67.076{\scriptscriptstyle\,\pm 0.709}$ & $67.250{\scriptscriptstyle\,\pm 0.474}$ & $\mathbf{67.340}{\scriptscriptstyle\,\pm 0.497}$ & $67.300{\scriptscriptstyle\,\pm 0.573}$\\
Bounded SEVIR $10^3$MSE$\downarrow$ & $6.6199{\scriptscriptstyle\,\pm 0.1012}$ & $6.6242{\scriptscriptstyle\,\pm 0.0899}$ & $6.6061{\scriptscriptstyle\,\pm 0.0929}$ & $\mathbf{6.6036}{\scriptscriptstyle\,\pm 0.0572}$\\
Peptides-func AP$\uparrow$ & $\mathbf{0.6001}{\scriptscriptstyle\,\pm 0.0082}$ & $0.5963{\scriptscriptstyle\,\pm 0.0096}$ & $0.5917{\scriptscriptstyle\,\pm 0.0103}$ & $0.5990{\scriptscriptstyle\,\pm 0.0061}$\\
\bottomrule\end{tabularx}
\caption{Gate variants, mean $\pm$ sample SD over ten fits per arm; bold ranks each dataset.}
\label{tab:r1-gates}
\end{table}

All four full-minus-feature-only $98.75\%$ paired fitted-seed bootstrap intervals
include zero. The gate is therefore presented as optional and task dependent:
weak-coupling Springs demonstrates selective structural use, while the inspected
arxiv gates are nearly open and SEVIR structural modulation is weak.
Candidate utility conditions are variation in closed-walk signatures, predictive
structural information beyond features, and a gate responsive to that information.
These are working hypotheses motivated by the Springs and arxiv diagnostics.

\subsection{Mechanism Validation Experiments}
\label{app:mechval}
\paragraph{Optional PIANO-FiLM diagnostic.}
Forecasting uses the scalar gate Eq.~\eqref{eq:gate}. For static structural diagnostics
only, PIANO-FiLM replaces it with the channel-wise map
\begin{equation}
\tilde{\mathbf h}_i
=\big(1+\mathrm{MLP}_\gamma(\mathbf s_i)\big)\odot\mathbf h_i
+\mathrm{MLP}_\beta(\mathbf s_i),
\qquad
\mathbf s_i=\big[(\hat A^k)_{ii}\big]_{k=0}^{L},
\label{eq:film}
\end{equation}
where $\mathrm{MLP}_\gamma,\mathrm{MLP}_\beta:\mathbb R^{L+1}\to\mathbb R^d$.
This optional variant exposes the complete closed-walk signature channel-wise; it is not
needed for Proposition~\ref{prop:wl} and is not used in the forecasting tables.

The experiments below are mechanism diagnostics, not leaderboard runs. They test
controlled direct coupling and closed-walk structure while reporting limitations and
inconclusive settings explicitly.

\subsubsection{Controlled direct-coupling diagnostics}
\begin{figure}[!htbp]
\centering
\includegraphics[width=\linewidth]{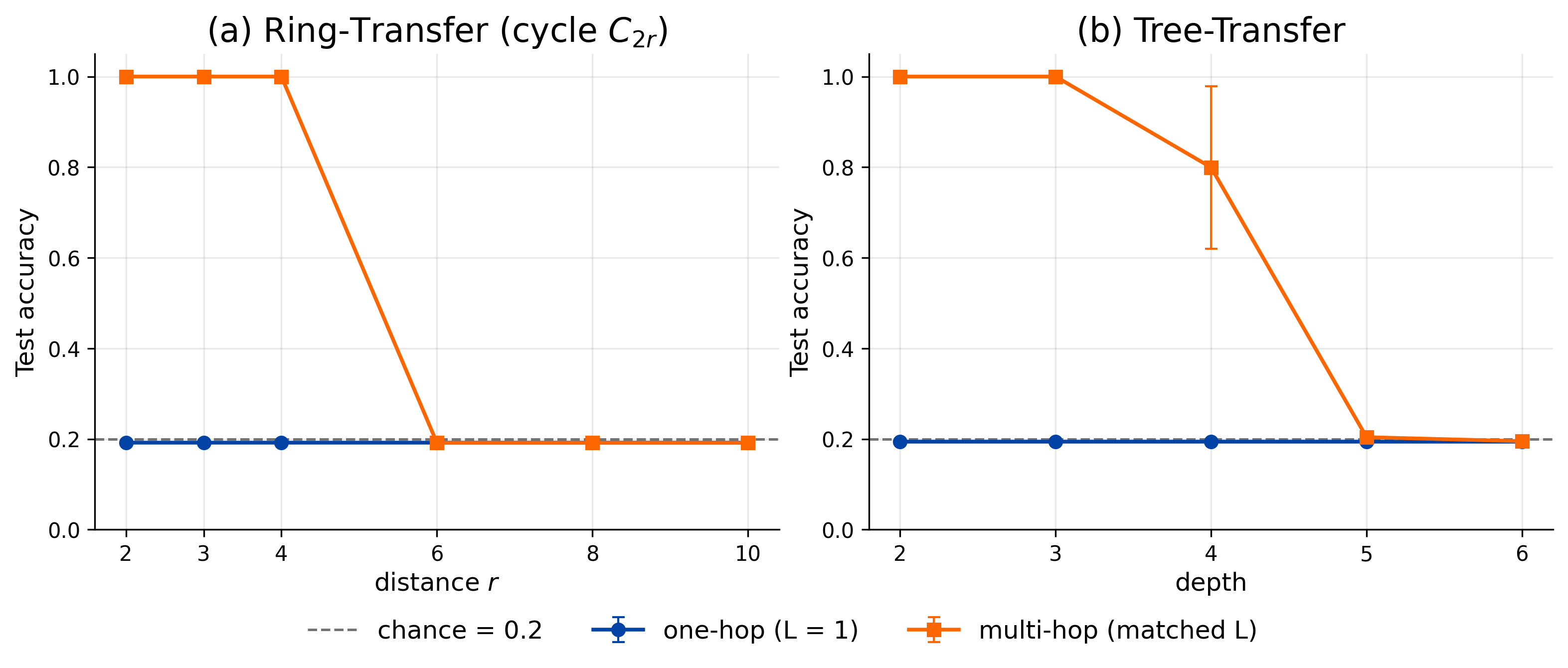}
\caption{Ring- and Tree-Transfer direct-coupling diagnostic. One-hop remains at chance;
multi-hop solves shallow distances.}
\label{fig:oversquashing}
\end{figure}

\paragraph{Controlled transfer tasks.}
Figure~\ref{fig:oversquashing} reports Ring-Transfer (cycle $C_{2r}$) and Tree-Transfer
(propagate a one-hot label across graph distance $r$). Protocol: fixed uniform
$\boldsymbol\alpha$, gate off, single explicit Euler step so available reach is at most
$L$ hops; $10$
seeds. A one-hop operator ($L{=}1$) stays at chance for every
$r\ge2$; the multi-hop path integral ($L{=}\min(r,10)$, $\alpha_r{>}0$) solves the task up
to $r{=}4$, directly instantiating the coupling term $\alpha_r[\hat A^r]_{ij}$ discussed in
Section~\ref{sec:theory}. Tree-Transfer replicates the short-range separation on a second
topology (tree bottlenecks shrink normalised path weights faster than rings).

\begin{table}[!htbp]
\centering
\small
\setlength{\tabcolsep}{5pt}
\begin{tabular}{lcc}
\toprule
Task & one-hop ($L{=}1$) & multi-hop operator$^\dagger$ \\
\midrule
\multicolumn{3}{l}{\emph{Ring-Transfer (cycle $C_{2r}$, test accuracy)}} \\
\quad $r{=}2$--$4$ & 0.191 & \textbf{1.000} \\
\quad $r{=}6$--$10$ & 0.191 & 0.191 \\
\midrule
\multicolumn{3}{l}{\emph{Tree-Transfer (test accuracy)}} \\
\quad depth $2$--$3$ & 0.194 & \textbf{1.000} \\
\quad depth $4$ & 0.194 & 0.799 \\
\quad depth $\ge5$ & 0.194 & $\approx0.20$ \\
\bottomrule
\end{tabular}
\caption{Controlled direct-coupling diagnostics: displayed test-accuracy means over
$10$ seeds (seed-wise SDs omitted). One-hop remains at chance ($1/5$); multi-hop solves
short distances then degrades as normalised path weights shrink. $^\dagger$Fixed uniform
$\boldsymbol\alpha$, gate off, one Euler step.}
\label{tab:transfer}
\end{table}

These controlled results support only short-range direct coupling; they do not establish a
distance-independent sensitivity bound or general over-squashing mitigation.

\subsubsection{Closed-walk structural diagnostics (Proposition~\ref{prop:wl})}
\paragraph{Deterministic count.}
The length-$3$ closed-walk diagonal separates $C_6$ from $2K_3$:
\[
(\hat{A}^3)_{ii}
=
\frac{7}{27}
\quad\text{for }C_6,
\qquad
(\hat{A}^3)_{ii}
=
\frac{9}{27}
\quad\text{for }2K_3.
\]
Because their diagonal statistics agree for $k=0,1,2$, the scalar gate
score satisfies
\[
c_i(2K_3)-c_i(C_6)
=
\frac{2\alpha_3}{27}>0
\]
whenever $\alpha_3>0$, matching Appendix~\ref{app:wl}.

\paragraph{FiLM gate on learned tasks.}
The scalar gate of Eq.~\eqref{eq:gate} rescales message magnitude, whereas the separate
PIANO-FiLM diagnostic exposes the full signature
$\mathbf{s}_i=[(\hat A^{k})_{ii}]_{k=0}^{L}$ per channel. The FiLM variant has substantially
lower displayed mean MAE on triangle counting and ZINC
(Tables~\ref{tab:expr}--\ref{tab:zinc-ablate}). Scalar-gate,
no-gate, and GIN triangle-counting means are all approximately $1.03$; no statistical
equivalence is claimed. On CSL, all tested models remain at chance.

\begin{table}[!htbp]
\centering\small
\begin{minipage}[t]{0.55\linewidth}
\vspace{0pt}\centering
\setlength{\tabcolsep}{3pt}
\begin{tabular}{@{}lr@{}}\toprule
Model ($L{=}3$) & \shortstack{Triangle-count\\MAE$\downarrow$}\\\midrule
GIN (1-WL)~\citep{xu2019gin} & 1.036\pmv{0.043}\\
GRAND-graph$^\dagger$ & 1.037\\
GraphCON-graph$^\dagger$ & 1.272\\
GREAD-graph$^\dagger$ & 1.037\\
\method{} + scalar gate & 1.034\pmv{0.042}\\
\method{} no gate & 1.034\pmv{0.042}\\
\method{} + FiLM gate & \textbf{0.325}\pmv{0.109}\\\bottomrule
\end{tabular}
\caption{Triangle counting, mean $\pm$ sample SD over ten seeds. FiLM's mean is $68.6\%$ lower than the scalar gate's. $^\dagger$Seed-wise uncertainty was unavailable.}
\label{tab:expr}
\end{minipage}\hfill
\begin{minipage}[t]{0.42\linewidth}
\vspace{0pt}\centering
\setlength{\tabcolsep}{3pt}
\begin{tabular}{@{}lr@{}}\toprule
ZINC variant & Test MAE$\downarrow$\\\midrule
One-hop & 0.634\pmv{0.032}\\
Fixed $\alpha$ & 0.654\pmv{0.006}\\
No gate & 0.619\pmv{0.006}\\
Scalar gate & 0.619\pmv{0.007}\\
\method{} + FiLM gate & \textbf{0.548}\pmv{0.007}\\\bottomrule
\end{tabular}
\caption{ZINC, mean $\pm$ sample SD over ten seeds. Scalar/no-gate means are $0.619$; FiLM is $11.5\%$ lower. One-hop and fixed-$\alpha$ means are higher; comparisons are descriptive.}
\label{tab:zinc-ablate}
\end{minipage}
\end{table}

\section{Ocean \texorpdfstring{$\Delta$SLA}{Delta SLA} Details}
\label{app:ocean}

\subsection{Protocol and quantitative context}
\label{app:ocean-setup}
Table~\ref{tab:ocean} consolidates historical reference forecasts and the expanded matched graph comparison. Table~\ref{tab:ocean-runtime} reports the historical and new isolated runtime audits in separate blocks.

\begin{figure}[t]
\centering
\includegraphics[width=\linewidth]{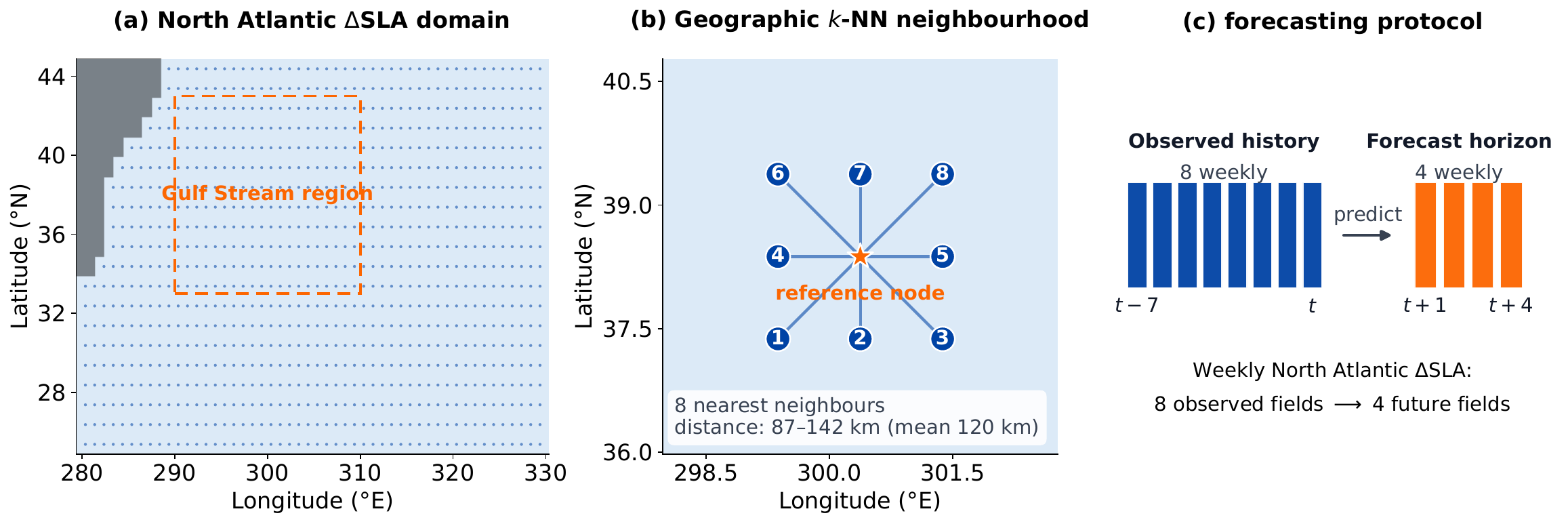}
\caption{
\textbf{North Atlantic $\Delta$SLA forecasting setup.}
\textbf{(a)} Forecast domain and highlighted Gulf Stream region; dots
denote the approximately $944$ valid ocean nodes.
\textbf{(b)} Geographic $8$-nearest-neighbour connectivity around one
reference node, with neighbour distances ranging from approximately
$87$ to $142\,\mathrm{km}$.
\textbf{(c)} Eight observed weekly fields are used to forecast the
following four weeks.
}
\label{fig:ocean-setup}
\end{figure}

We forecast weekly North Atlantic $\Delta$SLA derived from the {AVISO}
absolute sea-surface height product hosted on {NOAA} {CoastWatch}
{ERDDAP} (\texttt{erdTAssh1day})~\citep{aviso_erdTAssh1day}, restricted to
a Gulf Stream domain spanning $25$--$45^\circ\mathrm{N}$ and
$280$--$330^\circ\mathrm{E}$ after longitude wrapping
(Figure~\ref{fig:ocean-setup}).
All methods share the same upstream weeks, region crop, coarsening
($c{=}4$), ocean mask, week-over-week $\Delta$SLA with train-only
normalisation, chronological $70/10/20$ split, and $8{\to}4$ windows.
Approximately $N{=}944$ ocean cells are retained; ACC is always computed
on these cells. Graph models receive the corresponding node tensor and a
symmetric spherical $8$-NN adjacency (mean edge length
$\approx 120\,\mathrm{km}$). Native-grid models receive the coarsened
raster with land zeroed and are scored by restricting predictions to the
same mask.

\paragraph{Forecast metric.}
For predictions $\hat y_{bhi}$ and targets $y_{bhi}$ on retained ocean nodes,
the implemented ACC is
\[
c_{bh}=\frac{\sum_i\hat y_{bhi}y_{bhi}}
{\sqrt{\sum_i\hat y_{bhi}^2}\sqrt{\sum_i y_{bhi}^2}},\qquad
\operatorname{ACC}_{+h}=\frac1J\sum_{j=1}^J\frac1{|B_j|}\sum_{b\in B_j}c_{bh}.
\]
Here $B_j$ is the $j$th evaluation batch and $J$ is the number of batches.
The metric uses uncentered spatial cosine with equal weight per batch.
Mean ACC averages the four forecast leads.

\begin{algorithm}[t]
\caption{Raster $\Delta$SLA $\rightarrow$ spherical $k$-NN graph
(Ocean protocol).}
\label{alg:ocean-knn}
\begin{algorithmic}[1]
\REQUIRE weekly SLA field $S\in\mathbb{R}^{T\times H_0\times W_0}$;
region box; coarsen $c{=}4$; ocean-fraction threshold $\tau{=}0.5$;
$k{=}8$; chrono split ratios $0.7/0.1/0.2$
\ENSURE node series $X\in\mathbb{R}^{T\times N\times 1}$; binary adj.\
$A\in\{0,1\}^{N\times N}$; mask $M\in\{0,1\}^{H\times W}$ with
$N=\sum_{ij}M_{ij}$
\STATE Crop $S$ to the North Atlantic box; keep weeks in $[1993,2011]$
\STATE Invalid / land: set $|S|{>}50$ to NaN
\STATE Compute the fine-grid ocean fraction
$f\leftarrow\mathrm{Mean}_{t}\,\mathbf{1}[S_{t}\ \mathrm{finite}]$
\STATE Take $c\times c$ block means of $f$ and $S$, ignoring NaNs in $S$.
Use the coarse coordinates $(\varphi,\lambda)$ and shape $(H,W)$
\STATE Retain cells
$M_{ij}\leftarrow \mathbf{1}[f_{ij}>\tau]\land\mathbf{1}[S_{\cdot,ij}\ \mathrm{all\ finite}]$
\STATE Flatten retained cells to nodes $i=1,\ldots,N$ with coords
$(\varphi_i,\lambda_i)$ and series $Y_{t,i}\leftarrow S_{t,ij}$
\STATE Split weeks chronologically into $70/10/20$ training, validation and test sets
\STATE Compute $\Delta$SLA as $Y_{t,i}\leftarrow Y_{t,i}-Y_{t-1,i}$ (first week zero).
Estimate $\sigma$ from training differences, excluding the first week
\STATE Clip all splits to $\pm 3\sigma$. Set $X\leftarrow Y/\sigma_{\mathrm{train}}$
using the standard deviation of the clipped training values
\STATE Spherical distances
$d_{ij}\leftarrow\mathrm{Haversine}((\varphi_i,\lambda_i),(\varphi_j,\lambda_j))$
\STATE For each $i$: connect to $k$ nearest $j\neq i$; set
$A\leftarrow\max(A,A^\top)$ (symmetric binary $k$-NN)
\STATE Build $8{\to}4$ sliding windows within each split
\STATE \textbf{Optional (\method{} / matched ODE):}
$\hat A\leftarrow D^{-1/2}(A+I)D^{-1/2}$
\STATE \textbf{Native-grid branch:} keep full field
$G_{t,:,:}\leftarrow$ scatter $X_{t,\cdot}$ onto $M$; land${=}0$;
models consume $(B,8,1,H,W)$ and are scored via
$\widehat Y[\ldots,M{=}1]$
\end{algorithmic}
\end{algorithm}

\begin{table}[t]
\centering
\small
\setlength{\tabcolsep}{2.5pt}
\begin{tabular}{@{}>{\raggedright\arraybackslash}p{2.3cm}%
>{\raggedright\arraybackslash}p{3.0cm}%
>{\raggedright\arraybackslash}p{2.4cm}%
>{\raggedright\arraybackslash}p{2.8cm}%
>{\raggedright\arraybackslash}p{2.2cm}@{}}
\toprule
Family & Models & Input & Spatial structure & Land handling \\
\midrule
Native-grid
& ConvLSTM, OceanNet, MgNO, Swin-UNet
& $B{\times}8{\times}1{\times}H{\times}W$
& raster operators; optional static mask channel
& land${=}0$; masked loss; ACC on $M{=}1$ \\
\midrule
Discrete / recurrent forecasters
& STGCN, Graph WaveNet, AGCRN, LSTM
& $B{\times}8{\times}N{\times}1$
& physical $k$-NN $A$ (GWN: +learned adj.; AGCRN: learned only; LSTM: none)
& nodes = ocean cells only \\
\midrule
Continuous-time graph
& STGODE, STG-NCDE, GG-ODE, CSG-ODE, GRAND-nl, HOPE, \method{}
& $B{\times}8{\times}N{\times}1$
& physical $k$-NN; \method{}/matched use $\hat A$;
STG-NCDE adaptive; CSG-ODE physical$+$latent mix
& nodes = ocean cells only \\
\bottomrule
\end{tabular}
\caption{
Shared upstream preprocessing with family-specific tensor layout and
spatial inductive bias. All methods are scored on the same
$N{\approx}944$ retained ocean cells.
}
\label{tab:ocean-preprocess}
\end{table}

For all reported canonical PIANO results, the base propagation matrix is the
self-loop-augmented, symmetrically normalised operator
\[
\hat A
=
D^{-1/2}(A+I)D^{-1/2}.
\]
Consequently, $\hat A^k$ in Eq.~\eqref{eq:pathint} represents a
normalised length-$k$ walk operator on the geographic graph.
The state-dependent coefficients
$\boldsymbol\alpha(\mathbf H,t)$ determine the relative contribution of
these propagation orders, while
$\boldsymbol\gamma(\mathbf H,t)$ modulates the resulting nonlinear
update node-wise.

Native-grid baselines use compact default configurations (not a full
hyperparameter search) and reload validation-selected checkpoints.
They comprise ConvLSTM~\citep{convlstm2015} and forecasting adaptations of
OceanNet (FNO--PEC)~\citep{oceannet2024}, MgNO~\citep{mgno2024}, and
Swin-UNet~\citep{swinunet2023}; tables use the short names OceanNet,
MgNO, and Swin-UNet for the three adaptations under the shared
$8{\to}4$ $\Delta$SLA protocol.

Runtime measurements in Table~\ref{tab:ocean-runtime} use the same GPU
(Quadro RTX~8000) on the seed-$42$ checkpoint at each model's native
batch size ($B{=}16$, except CSG-ODE at $B{=}8$). Train time is mean
$\pm$ sample SD over three timed epochs after one warmup epoch
(forward + backward + optimiser). Inference uses the full test loader and
each audit's recorded batch/sample denominator after five warmup batches with CUDA
synchronisation. Peak$_\mathrm{tr}$ reports peak training memory in MiB ($2^{20}$ bytes),
including the historical values previously labelled MB.
Native-grid rows use the raster datamodule with ocean masking.
The new eleven-model audit profiles each seed-$42$ checkpoint in isolation,
including a fresh PIANO anchor. Its primary inference column retains the historical
nominal-batch denominator: elapsed time divided by test batches and native batch
size ($192$ nominal samples for $188$ actual samples at $B=16$). The actual-sample
alternative is retained in the experiment records.

\subsection{Accuracy, forecast horizon, and resource efficiency}
\label{app:ocean-performance}

\begin{table}[!htbp]\centering\small
\setlength{\tabcolsep}{2.8pt}
\resizebox{\linewidth}{!}{\begin{tabular}{@{}lrrrrrr@{}}\toprule
Model & Params & ACC$_{+1}\uparrow$ & ACC$_{+2}\uparrow$ & ACC$_{+3}\uparrow$ & ACC$_{+4}\uparrow$ & Mean ACC$\uparrow$\\\midrule
\multicolumn{7}{@{}l}{\textit{Native-grid references}}\\
ConvLSTM & 112.0K & \ensuremath{0.767\,{\scriptstyle\pm 0.004}} & \ensuremath{\mathbf{0.569}\,{\scriptstyle\pm 0.005}} & \ensuremath{\mathbf{0.482}\,{\scriptstyle\pm 0.004}} & \ensuremath{\mathbf{0.369}\,{\scriptstyle\pm 0.006}} & \ensuremath{\mathbf{0.547}\,{\scriptstyle\pm 0.004}} \\
OceanNet & 1.05M & \ensuremath{0.724\,{\scriptstyle\pm 0.004}} & \ensuremath{0.446\,{\scriptstyle\pm 0.002}} & \ensuremath{0.388\,{\scriptstyle\pm 0.003}} & \ensuremath{0.273\,{\scriptstyle\pm 0.002}} & \ensuremath{0.458\,{\scriptstyle\pm 0.002}} \\
MgNO & 736.6K & \ensuremath{0.763\,{\scriptstyle\pm 0.004}} & \ensuremath{0.515\,{\scriptstyle\pm 0.007}} & \ensuremath{0.436\,{\scriptstyle\pm 0.003}} & \ensuremath{0.320\,{\scriptstyle\pm 0.005}} & \ensuremath{0.508\,{\scriptstyle\pm 0.003}} \\
Swin-UNet & 1.64M & \ensuremath{0.567\,{\scriptstyle\pm 0.003}} & \ensuremath{0.374\,{\scriptstyle\pm 0.007}} & \ensuremath{0.321\,{\scriptstyle\pm 0.007}} & \ensuremath{0.251\,{\scriptstyle\pm 0.005}} & \ensuremath{0.378\,{\scriptstyle\pm 0.004}} \\
\midrule
\multicolumn{7}{@{}l}{\textit{Discrete/recurrent references}}\\
STGCN & 189.8K & \ensuremath{0.743\,{\scriptstyle\pm 0.003}} & \ensuremath{0.446\,{\scriptstyle\pm 0.005}} & \ensuremath{0.350\,{\scriptstyle\pm 0.007}} & \ensuremath{0.225\,{\scriptstyle\pm 0.006}} & \ensuremath{0.441\,{\scriptstyle\pm 0.005}} \\
Graph WaveNet & 82.9K & \ensuremath{0.779\,{\scriptstyle\pm 0.001}} & \ensuremath{0.521\,{\scriptstyle\pm 0.002}} & \ensuremath{0.436\,{\scriptstyle\pm 0.002}} & \ensuremath{0.322\,{\scriptstyle\pm 0.003}} & \ensuremath{0.515\,{\scriptstyle\pm 0.002}} \\
AGCRN & 754.7K & \ensuremath{0.758\,{\scriptstyle\pm 0.001}} & \ensuremath{0.477\,{\scriptstyle\pm 0.001}} & \ensuremath{0.402\,{\scriptstyle\pm 0.002}} & \ensuremath{0.298\,{\scriptstyle\pm 0.002}} & \ensuremath{0.484\,{\scriptstyle\pm 0.001}} \\
LSTM & 50.7K & \ensuremath{0.747\,{\scriptstyle\pm 0.000}} & \ensuremath{0.416\,{\scriptstyle\pm 0.001}} & \ensuremath{0.343\,{\scriptstyle\pm 0.001}} & \ensuremath{0.235\,{\scriptstyle\pm 0.001}} & \ensuremath{0.435\,{\scriptstyle\pm 0.000}} \\
\midrule
\multicolumn{7}{@{}l}{\textit{Original continuous-time references}}\\
STGODE & 115.7K & \ensuremath{0.773\,{\scriptstyle\pm 0.000}} & \ensuremath{0.492\,{\scriptstyle\pm 0.001}} & \ensuremath{0.401\,{\scriptstyle\pm 0.001}} & \ensuremath{0.279\,{\scriptstyle\pm 0.001}} & \ensuremath{0.486\,{\scriptstyle\pm 0.001}} \\
GRAND-nl & 26.4K & \ensuremath{0.752\,{\scriptstyle\pm 0.001}} & \ensuremath{0.429\,{\scriptstyle\pm 0.001}} & \ensuremath{0.343\,{\scriptstyle\pm 0.001}} & \ensuremath{0.234\,{\scriptstyle\pm 0.001}} & \ensuremath{0.440\,{\scriptstyle\pm 0.001}} \\
STG-NCDE & 389.1K & \ensuremath{0.694\,{\scriptstyle\pm 0.019}} & \ensuremath{0.359\,{\scriptstyle\pm 0.057}} & \ensuremath{0.281\,{\scriptstyle\pm 0.046}} & \ensuremath{0.189\,{\scriptstyle\pm 0.036}} & \ensuremath{0.381\,{\scriptstyle\pm 0.034}} \\
HOPE & 22.4K & \ensuremath{0.766\,{\scriptstyle\pm 0.001}} & \ensuremath{0.484\,{\scriptstyle\pm 0.001}} & \ensuremath{0.395\,{\scriptstyle\pm 0.001}} & \ensuremath{0.278\,{\scriptstyle\pm 0.001}} & \ensuremath{0.481\,{\scriptstyle\pm 0.000}} \\
GG-ODE & 149.6K & \ensuremath{0.738\,{\scriptstyle\pm 0.011}} & \ensuremath{0.501\,{\scriptstyle\pm 0.010}} & \ensuremath{0.428\,{\scriptstyle\pm 0.007}} & \ensuremath{0.320\,{\scriptstyle\pm 0.007}} & \ensuremath{0.498\,{\scriptstyle\pm 0.007}} \\
CSG-ODE & 1.47M & \ensuremath{0.760\,{\scriptstyle\pm 0.002}} & \ensuremath{0.480\,{\scriptstyle\pm 0.004}} & \ensuremath{0.415\,{\scriptstyle\pm 0.004}} & \ensuremath{0.298\,{\scriptstyle\pm 0.009}} & \ensuremath{0.489\,{\scriptstyle\pm 0.004}} \\
\midrule
\multicolumn{7}{@{}l}{\textit{Matched expanded graph comparison}}\\
MixHop & 42.8K & \ensuremath{0.7747\,{\scriptstyle\pm 0.0012}} & \ensuremath{0.5178\,{\scriptstyle\pm 0.0016}} & \ensuremath{0.4314\,{\scriptstyle\pm 0.0010}} & \ensuremath{0.3233\,{\scriptstyle\pm 0.0014}} & \ensuremath{0.5118\,{\scriptstyle\pm 0.0010}} \\
PAN convolution & 42.8K & \ensuremath{0.4152\,{\scriptstyle\pm 0.0025}} & \ensuremath{0.2399\,{\scriptstyle\pm 0.0020}} & \ensuremath{0.1510\,{\scriptstyle\pm 0.0031}} & \ensuremath{0.0876\,{\scriptstyle\pm 0.0038}} & \ensuremath{0.2234\,{\scriptstyle\pm 0.0019}} \\
DReW & 76.0K & \ensuremath{0.7824\,{\scriptstyle\pm 0.0009}} & \ensuremath{0.5351\,{\scriptstyle\pm 0.0016}} & \ensuremath{0.4456\,{\scriptstyle\pm 0.0015}} & \ensuremath{\underline{0.3319}\,{\scriptstyle\pm 0.0015}} & \ensuremath{0.5238\,{\scriptstyle\pm 0.0010}} \\
PathNN-SP & 67.7K & \ensuremath{\underline{0.7826}\,{\scriptstyle\pm 0.0006}} & \ensuremath{0.5322\,{\scriptstyle\pm 0.0015}} & \ensuremath{0.4426\,{\scriptstyle\pm 0.0012}} & \ensuremath{0.3251\,{\scriptstyle\pm 0.0021}} & \ensuremath{0.5206\,{\scriptstyle\pm 0.0009}} \\
PDE-GCN & 42.6K & \ensuremath{0.7709\,{\scriptstyle\pm 0.0004}} & \ensuremath{0.5035\,{\scriptstyle\pm 0.0008}} & \ensuremath{0.4142\,{\scriptstyle\pm 0.0010}} & \ensuremath{0.2994\,{\scriptstyle\pm 0.0009}} & \ensuremath{0.4970\,{\scriptstyle\pm 0.0006}} \\
GraphCON & 42.8K & \ensuremath{0.7732\,{\scriptstyle\pm 0.0005}} & \ensuremath{0.5065\,{\scriptstyle\pm 0.0016}} & \ensuremath{0.4148\,{\scriptstyle\pm 0.0019}} & \ensuremath{0.2960\,{\scriptstyle\pm 0.0018}} & \ensuremath{0.4976\,{\scriptstyle\pm 0.0013}} \\
A-DGN & 42.7K & \ensuremath{0.7782\,{\scriptstyle\pm 0.0006}} & \ensuremath{0.5199\,{\scriptstyle\pm 0.0014}} & \ensuremath{0.4339\,{\scriptstyle\pm 0.0011}} & \ensuremath{0.3203\,{\scriptstyle\pm 0.0013}} & \ensuremath{0.5131\,{\scriptstyle\pm 0.0009}} \\
PH-DGN-C & 38.6K & \ensuremath{0.7763\,{\scriptstyle\pm 0.0006}} & \ensuremath{0.5188\,{\scriptstyle\pm 0.0021}} & \ensuremath{0.4308\,{\scriptstyle\pm 0.0018}} & \ensuremath{0.3238\,{\scriptstyle\pm 0.0022}} & \ensuremath{0.5124\,{\scriptstyle\pm 0.0012}} \\
SWAN & 46.8K & \ensuremath{0.7780\,{\scriptstyle\pm 0.0006}} & \ensuremath{0.5196\,{\scriptstyle\pm 0.0021}} & \ensuremath{0.4336\,{\scriptstyle\pm 0.0017}} & \ensuremath{0.3186\,{\scriptstyle\pm 0.0014}} & \ensuremath{0.5125\,{\scriptstyle\pm 0.0013}} \\
SONAR & 67.7K & \ensuremath{0.7780\,{\scriptstyle\pm 0.0015}} & \ensuremath{0.5272\,{\scriptstyle\pm 0.0042}} & \ensuremath{0.4345\,{\scriptstyle\pm 0.0046}} & \ensuremath{0.3065\,{\scriptstyle\pm 0.0032}} & \ensuremath{0.5115\,{\scriptstyle\pm 0.0033}} \\
PIANO & 43.1K & \ensuremath{0.7761\,{\scriptstyle\pm 0.0006}} & \ensuremath{0.5132\,{\scriptstyle\pm 0.0011}} & \ensuremath{0.4279\,{\scriptstyle\pm 0.0016}} & \ensuremath{0.3198\,{\scriptstyle\pm 0.0012}} & \ensuremath{0.5093\,{\scriptstyle\pm 0.0010}} \\
\midrule
\multicolumn{7}{@{}l}{\textit{Fixed-recipe matched bridges}}\\
GRAND-nl (matched) & 42.6K & \ensuremath{0.7623\,{\scriptstyle\pm 0.0006}} & \ensuremath{0.4594\,{\scriptstyle\pm 0.0015}} & \ensuremath{0.3639\,{\scriptstyle\pm 0.0020}} & \ensuremath{0.2530\,{\scriptstyle\pm 0.0021}} & \ensuremath{0.4597\,{\scriptstyle\pm 0.0014}} \\
GREAD-BS & 34.4K & \ensuremath{0.7632\,{\scriptstyle\pm 0.0004}} & \ensuremath{0.4594\,{\scriptstyle\pm 0.0013}} & \ensuremath{0.3666\,{\scriptstyle\pm 0.0013}} & \ensuremath{0.2586\,{\scriptstyle\pm 0.0015}} & \ensuremath{0.4620\,{\scriptstyle\pm 0.0010}} \\
\midrule
\multicolumn{7}{@{}l}{\textit{Additional validation-selected LR 0.003}}\\
PIANO & 43.1K & \ensuremath{\mathbf{0.7845}\,{\scriptstyle\pm 0.0007}} & \ensuremath{\underline{0.5354}\,{\scriptstyle\pm 0.0017}} & \ensuremath{\underline{0.4462}\,{\scriptstyle\pm 0.0014}} & \ensuremath{0.3318\,{\scriptstyle\pm 0.0018}} & \ensuremath{\underline{0.5245}\,{\scriptstyle\pm 0.0013}} \\
\bottomrule\end{tabular}}
\caption{Ocean $8\to4$-week accuracy, mean $\pm$ sample SD over ten seeds. Bold/underline mark the best/second-best displayed means across all rows. Historical precision is retained; LR $0.003$ has a separate validation-selection budget. Params count trainable parameters in the matched blocks.}
\label{tab:ocean}\label{tab:ocean-leads}\label{tab:r1-ocean}
\end{table}

\begin{figure}[t]
\centering
\includegraphics[width=\linewidth]{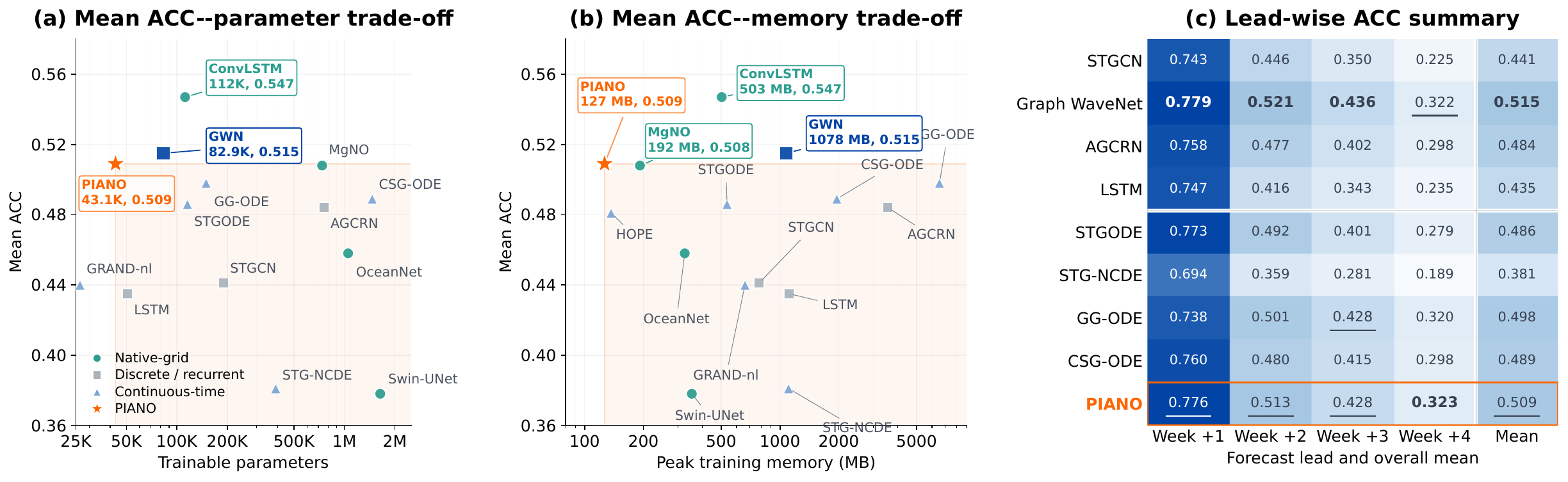}
\caption{
\textbf{Original forecast accuracy and resource efficiency on weekly North
Atlantic $\Delta$SLA.}
Results are means over ten seeds.
\textbf{(a)} Mean ACC versus trainable parameters across native-grid,
discrete / recurrent, and continuous-time graph forecasters. The
lightly shaded region contains models that use at least as many
parameters as \method{} while obtaining no higher Mean ACC.
HOPE, \method{}, Graph WaveNet, and ConvLSTM occupy successive points
on the displayed accuracy--parameter Pareto frontier.
\textbf{(b)} Mean ACC versus peak training memory under the same
evaluation protocol. The shaded region contains models that use at
least as much peak training memory as \method{} while obtaining no
higher Mean ACC. \method{} has the lowest peak training memory among the original
models shown.
\textbf{(c)} Lead-wise and four-week Mean ACC for graph-based
forecasters. Bold and underlined entries indicate the best and
second-best results, respectively, within the continuous-time graph
family; the discrete / recurrent rows are shown as contextual
references.
}
\label{fig:ocean-performance}
\end{figure}

Table~\ref{tab:ocean} reports all four forecast leads and their mean for the reported cohorts. Historical references retain their checkpoint policies and precision; the eleven matched graph models share LR $0.001$, $40$ epochs and final-epoch evaluation. Fixed-recipe GRAND-nl/GREAD-BS bridges use the same node-identity shell and remain separate from historical GRAND. PIANO's separately selected LR $0.003$ setting reaches $0.5245\pm0.0013$ Mean ACC with $43.1$K parameters; its additional selection budget is disclosed in Appendix~\ref{app:r1-ocean-followups}. The original LR $0.001$ runtime anchor measures $0.790\pm0.006$ s/epoch, $0.415$ ms per nominal sample and $126.7$ MiB. New bridge runtimes remain unmeasured. Figure~\ref{fig:ocean-performance} retains the original accuracy--resource audit as historical context.

\begin{table}[!htbp]\centering\small
\setlength{\tabcolsep}{3pt}
\resizebox{\linewidth}{!}{\begin{tabular}{@{}lrrrrrr@{}}\toprule
Model & Params & $B$ & Train (s/ep) & Infer (ms/b) & Infer (ms/sample) & Peak$_{\rm tr}$ (MiB)\\\midrule
\multicolumn{7}{@{}l}{\textit{Historical audit: native-grid forecasters}}\\
ConvLSTM & 112.0K & 16 & 1.33\pmv{0.10} & 11.0 & 0.69 & 503 \\
OceanNet & 1.05M & 16 & 2.92\pmv{0.08} & 26.1 & 1.63 & 325 \\
MgNO & 736.6K & 16 & 0.39\pmv{0.12} & 2.6 & 0.16 & 192 \\
Swin-UNet & 1.64M & 16 & 1.06\pmv{0.05} & 16.8 & 1.05 & 354 \\
\midrule
\multicolumn{7}{@{}l}{\textit{Historical audit: discrete / recurrent forecasters}}\\
STGCN & 189.8K & 16 & 1.91\pmv{0.04} & 18.0 & 1.13 & 781 \\
Graph WaveNet & 82.9K & 16 & 2.06\pmv{0.06} & 19.7 & 1.23 & 1078 \\
AGCRN & 754.7K & 16 & 6.60\pmv{0.02} & 46.4 & 2.90 & 3571 \\
LSTM & 50.7K & 16 & 0.79\pmv{0.01} & 11.9 & 0.75 & 1113 \\
\midrule
\multicolumn{7}{@{}l}{\textit{Historical audit: continuous-time graph models}}\\
STGODE & 115.7K & 16 & 1.23\pmv{0.10} & 10.4 & 0.65 & 536 \\
GRAND-nl & 26.4K & 16 & 3.41\pmv{0.40} & 46.7 & 2.92 & 662 \\
STG-NCDE & 389.1K & 16 & 26.40\pmv{0.06} & 183.6 & 11.47 & 1106 \\
HOPE & 22.4K & 16 & 2.05\pmv{0.06} & 35.8 & 2.24 & 137 \\
GG-ODE & 149.6K & 16 & 13.03\pmv{0.01} & 126.7 & 7.92 & 6550 \\
CSG-ODE & 1.47M & 8 & 6.41\pmv{0.01} & 24.4 & 3.05 & 1954 \\
\midrule
\multicolumn{7}{@{}l}{\textit{New isolated matched graph audit}}\\
MixHop & 42.8K & 16 & 0.295\pmv{0.006} & 1.887 & 0.118 & 85.8 \\
PAN convolution & 42.8K & 16 & 0.426\pmv{0.004} & 3.000 & 0.188 & 114.9 \\
DReW & 76.0K & 16 & 0.657\pmv{0.021} & 8.416 & 0.526 & 127.2 \\
PathNN-SP & 67.7K & 16 & 11.763\pmv{0.002} & 111.622 & 6.976 & 1048.1 \\
PDE-GCN & 42.6K & 16 & 0.321\pmv{0.002} & 2.496 & 0.156 & 191.7 \\
GraphCON & 42.8K & 16 & 1.875\pmv{0.009} & 23.099 & 1.444 & 389.9 \\
A-DGN & 42.7K & 16 & 1.497\pmv{0.003} & 19.002 & 1.188 & 321.9 \\
PH-DGN-C & 38.6K & 16 & 1.077\pmv{0.003} & 11.147 & 0.697 & 140.6 \\
SWAN & 46.8K & 16 & 2.110\pmv{0.002} & 24.086 & 1.505 & 264.4 \\
SONAR & 67.7K & 16 & 3.024\pmv{0.0005} & 31.045 & 1.940 & 1606.8 \\
PIANO & 43.1K & 16 & 0.790\pmv{0.006} & 6.633 & 0.415 & 126.7 \\
\bottomrule\end{tabular}}
\caption{Ocean runtime on Quadro RTX 8000, seed $42$. Historical and new isolated audits retain separate cohorts. The eleven-model matched audit includes a reprofiled PIANO anchor and uses nominal-batch sample denominators. Params count trainable parameters in the matched audit.}
\label{tab:ocean-runtime}
\end{table}

\subsection{State-adaptive spatial computation}
\label{app:ocean-mechanism}

Figure~\ref{fig:ocean-mechanism} provides mechanism-level diagnostics
of the two adaptive controls introduced by \method{}:
$\boldsymbol{\alpha}(\mathbf H,t)$ selects the relative contribution of
different propagation orders, whereas
$\boldsymbol{\gamma}(\mathbf H,t)$ modulates the nonlinear update
node-wise.

All panels use the canonical ocean checkpoint trained with
\[
\hat A
=
D^{-1/2}(A+I)D^{-1/2},
\]
where $A=A^\top$ is the symmetrized binary geographic $k$-NN adjacency
and $D$ is the degree matrix of $A+I$. Thus the diagnostics correspond
directly to the normalized operator in Eq.~\eqref{eq:pathint} and the
closed-walk score in Eq.~\eqref{eq:gate}.

\paragraph{Adaptive path-scale selection.}
Figure~\ref{fig:ocean-mechanism}(a) shows the complete path-weight
trajectory for the high-activity case~$\#157$. At the beginning of
integration, the learned operator assigns approximately $0.73$ mass to
the one-hop term and $0.27$ to the three-hop term. As the latent state
evolves, the three-hop contribution decreases continuously, while the
one-hop contribution increases toward approximately $0.98$. The zero-
and two-hop weights remain numerically close to zero and therefore
largely overlap the horizontal axis.

The corresponding pointwise spatial operator therefore changes from a
mixture of local and non-local propagation to an almost purely one-hop
operator. Because the coefficients remain on the probability simplex,
\[
M_\theta(\mathbf H,t)
=
\sum_{k=0}^{L}
\alpha_k(\mathbf H,t)\hat A^k
\]
is, for each fixed $(\mathbf H,t)$, a convex mixture of the normalized
powers. Hence the pointwise operator remains non-expansive as established
by Lemma~\ref{lem:spec}. This operator-level property does not by itself
imply that the complete nonlinear vector field or its ODE flow is
contractive.

Figure~\ref{fig:ocean-mechanism}(b) summarizes each mixture through the
effective path order
\[
\bar k(\mathbf H,t)
=
\sum_{k=0}^{L}
k\,\alpha_k(\mathbf H,t).
\]
We compare three cases selected from their data characteristics rather
than their prediction errors: median activity, high activity, and high
temporal change. Their initial effective orders are approximately
$1.27$, $1.54$, and $1.71$, respectively, and decrease to approximately
$1.01$, $1.04$, and $1.05$ by the end of integration.

The high-activity and high-change cases therefore begin with broader
spatial mixtures than the median-activity case, before all three
trajectories move toward predominantly one-hop propagation. Since the
cases share the same learned network, integration interval, and time
encoding, their different values at identical integration times provide
direct empirical evidence that the state-dependent input in
Eq.~\eqref{eq:alpha} affects the selected propagation scale. This is a
diagnostic of instantaneous adaptive scale selection, not an empirical
test of the frozen linear-flow approximation theorem.

\paragraph{Structural gate diagnostics.}
Let the pre-sigmoid gate logit implicit in Eq.~\eqref{eq:gate} be
\begin{equation}
    \ell_i(t)
    :=
    a\,c_i(\mathbf H(t),t)
    +
    b\,\lVert\mathbf h_i(t)\rVert_2
    +
    b_0,
    \qquad
    \gamma_i(t)
    =
    \operatorname{sigmoid}\!\big(\ell_i(t)\big).
    \label{eq:ocean-gate-logit}
\end{equation}
To separate relative node-wise modulation from the graph-wide logit
level, we inspect the centred quantity
\begin{equation}
    \widetilde{\ell}_i(t)
    :=
    \ell_i(t)-\overline{\ell}(t),
    \qquad
    \overline{\ell}(t)
    :=
    \frac{1}{N}\sum_{j=1}^{N}\ell_j(t).
    \label{eq:ocean-centered-logit}
\end{equation}
This centring is used only for visualization and does not modify the
gate evaluated by the model. Positive
$\widetilde{\ell}_i(t)$ indicates an above-average gate input at the
same integration time, while negative values indicate relatively weaker
modulation.

Figure~\ref{fig:ocean-mechanism}(c) relates the normalized closed-walk
score
\[
c_i(t)
=
\sum_{k=0}^{L}
\alpha_k(\mathbf H(t),t)(\hat A^k)_{ii}
\]
to $\widetilde{\ell}_i(t)$ at $t=0$, $T/2$, and $T$. The displayed
scores remain approximately within $0.075$--$0.11$, consistently with
the normalized formulation and the bound $0\leq c_i(t)\leq1$. Light
points show the complete node distributions, and solid curves show
binned medians.

The broad vertical spread at similar values of $c_i(t)$ is expected:
the structural score is only one of the two node-dependent terms in
Eq.~\eqref{eq:ocean-gate-logit}. The evolving feature norm
$\lVert\mathbf h_i(t)\rVert_2$ also contributes to the logit. Panel~(c)
therefore examines how the topology-derived score relates to the learned
gate input; it does not imply that structural centrality alone determines
the gate.

\paragraph{Relative spatial modulation.}
Figure~\ref{fig:ocean-mechanism}(d) maps
$\widetilde{\ell}_i(t)$ at the beginning, midpoint, and end of
integration. Orange regions receive above-average gate logits at the
corresponding integration time, whereas blue regions receive
below-average logits. The titles retain the absolute graph-wide mean
and complete node-wise range:
\[
\overline{\ell}(0)=4.17,
\qquad
\overline{\ell}(T/2)=4.82,
\qquad
\overline{\ell}(T)=6.41,
\]
with ranges
\[
[2.00,22.21],
\qquad
[2.36,23.90],
\qquad
[2.97,28.41].
\]

All displayed logits are positive. Consequently, the corresponding
sigmoid gates are predominantly open: even the minimum logit is $2.00$
at $t=0$ and $2.97$ at $t=T$. The centred maps should therefore be
interpreted as visualizations of the relative pre-sigmoid spatial
preference and node ordering, rather than as evidence of equally large
differences in the final multiplicative gains $\gamma_i(t)$.

The centred patterns remain geographically structured and evolve during
integration. Regions with above-average logits partially align with the
high-$\lvert\Delta\mathrm{SLA}\rvert$ contours, suggesting that the
learned gate responds to spatially organized activity. This relationship
is descriptive rather than causal because both the normalized
closed-walk score and the latent feature norm contribute to the gate.

Together, the four panels support the intended separation of roles:
\[
\boldsymbol{\alpha}(\mathbf H,t)
\quad\text{selects the relative spatial scale of propagation,}
\]
whereas
\[
\boldsymbol{\gamma}(\mathbf H,t)
\quad\text{modulates the nonlinear update across nodes.}
\]
The observed variation over integration time, input cases, and spatial
locations demonstrates learned state-adaptive behaviour rather than
repeated application of one fixed propagation profile. These panels are
mechanism visualizations, not causal tests of component utility; the
performance contribution of each adaptive component is assessed through
the corresponding controlled ablations. For real-data gating, the matched
full-versus-feature-only contrasts in Appendix~\ref{app:r1-gates} leave the additional
benefit of the structural term unresolved; these visualizations do not establish it.

\subsection{Qualitative forecasts across lead time}
\label{app:ocean-qualitative}

\begin{figure}[t]
\centering
\includegraphics[width=\linewidth]{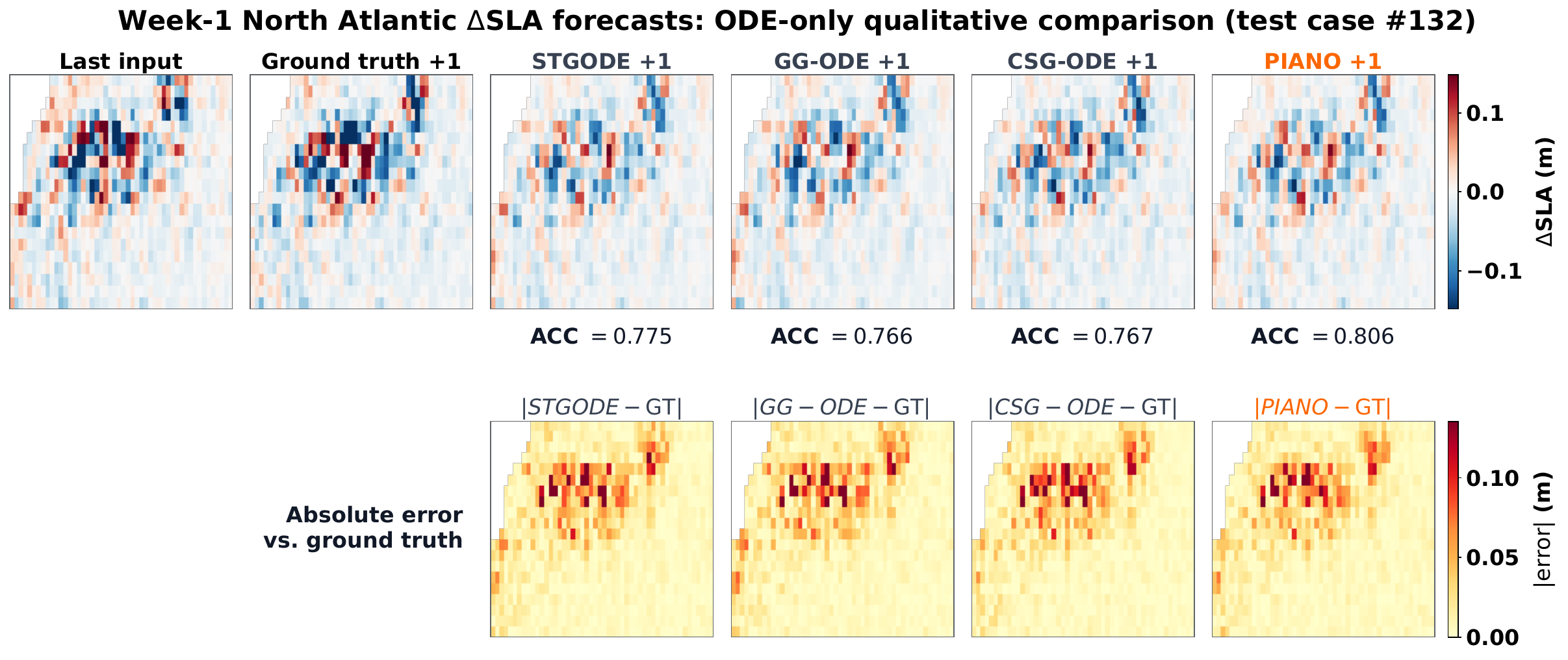}

\includegraphics[width=\linewidth]{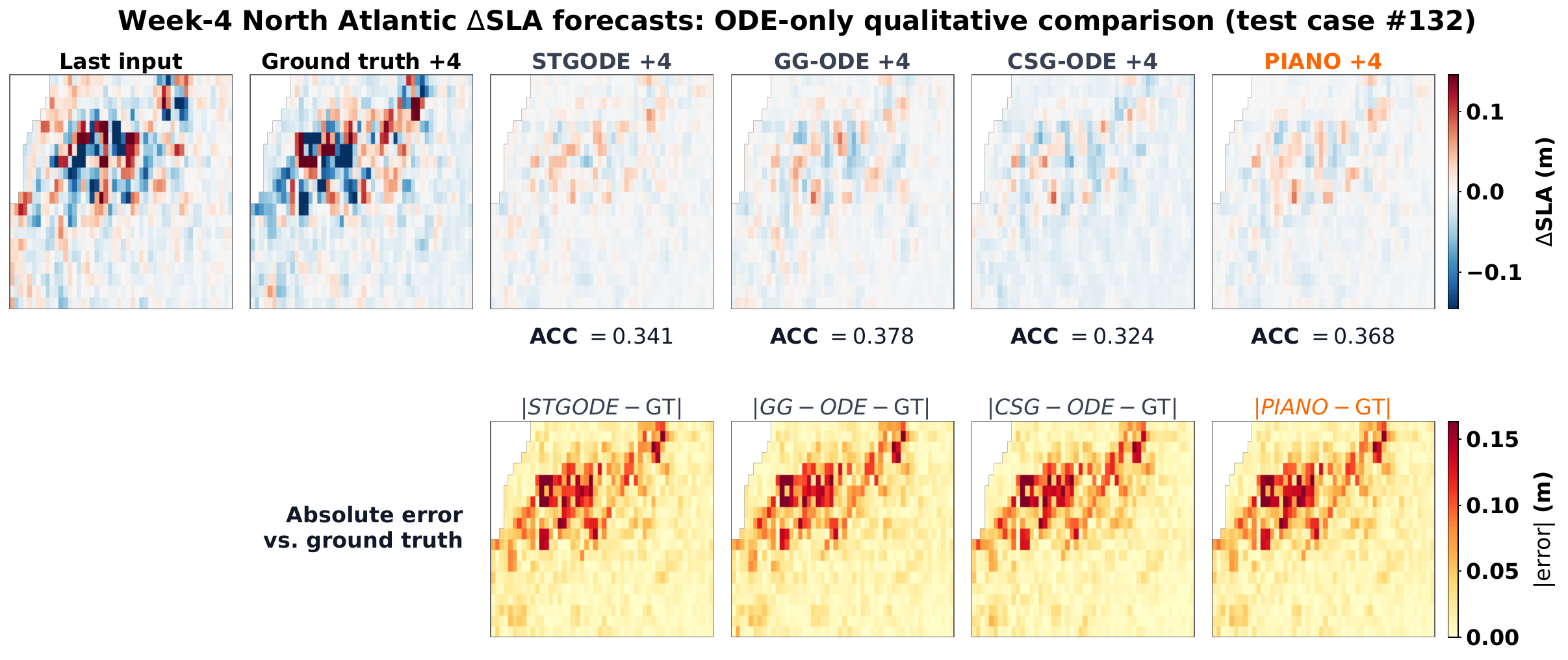}
\caption{
\textbf{ODE-only qualitative North Atlantic $\Delta$SLA forecasts on
test case~$\#132$.}
Within each block, the upper row shows the final input, ground truth,
and predictions from STGODE, GG-ODE, CSG-ODE, and \method{}, while the
lower row shows absolute errors against the corresponding ground truth.
Signed fields share one zero-centred colour scale within each lead, and
error maps share one nonnegative scale. ACC and RMSE values are
sample-specific; aggregate performance over ten seeds is reported in
Table~\ref{tab:ocean}.
}
\label{fig:ocean-qual}
\end{figure}

Figure~\ref{fig:ocean-qual} compares continuous-time graph forecasters
on the same held-out test case, case~$\#132$, at short and long forecast
leads. Restricting the visualization to ODE-based models narrows the
comparison to alternative continuous-time spatial dynamics, including
the one-hop field of STGODE, the learned graph dynamics of GG-ODE and
CSG-ODE, and the adaptive multi-order field of \method{}.

For each lead, the upper row shows the final observed field, the
corresponding ground truth, and forecasts from STGODE, GG-ODE, CSG-ODE,
and \method{}. The lower row shows absolute errors relative to the same
ground truth. Within each lead, all signed fields share one zero-centred
colour scale and all error maps share one nonnegative scale. The ACC and
RMSE values reported below each forecast are sample-specific rather than
seed-averaged results.

At week~$+1$, \method{} attains the highest displayed sample ACC
($0.801$) and the lowest RMSE ($0.0283\,\mathrm{m}$) among the four ODE
models. Its forecast preserves the location and elongated spatial
support of the dominant mesoscale anomaly while reducing the displayed
absolute error. The week~$+4$ comparison exposes the expected
accumulation of amplitude and structural errors over a longer horizon.
It is included to show how the same models behave as forecast difficulty
increases, rather than to select only a favorable short-lead example.

\begin{figure}[t]
  \centering
  \includegraphics[width=\linewidth]{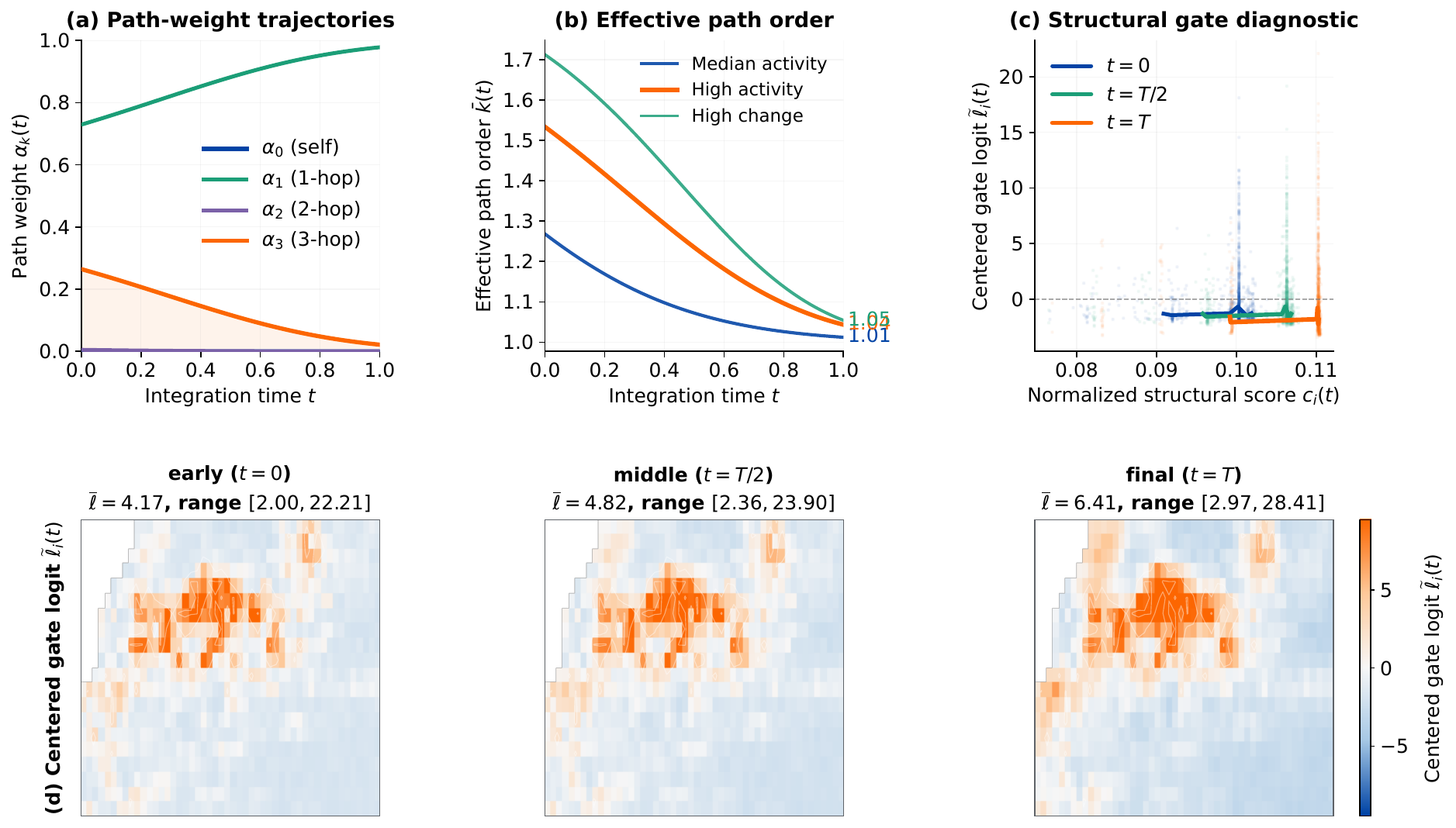}
  \caption{
  \textbf{State-adaptive spatial computation on North Atlantic
  $\Delta$SLA.}
  All panels use the canonical self-loop-augmented, symmetrically
  normalised graph.
  \textbf{(a)} Path-weight trajectories for high-activity case~$\#157$,
  shifting from mixed one- and three-hop propagation toward predominantly
  one-hop propagation.
  \textbf{(b)} Effective path order for median-activity, high-activity,
  and high-change inputs, showing input-dependent scale selection.
  \textbf{(c)} Normalised structural score versus centred gate logit at
  $t=0$, $T/2$, and $T$; curves show binned medians.
  \textbf{(d)} Centred gate-logit maps at the same times; white contours
  mark high-$|\Delta\mathrm{SLA}|$ regions. Titles report the absolute
  logit mean and range, and the shared colour scale is percentile-clipped.
  }
  \label{fig:ocean-mechanism}
\end{figure}

Together, the two horizons provide a qualitative view of how the
learned continuous dynamics propagate mesoscale structure. Their
behavior is consistent with the state-adaptive spatial computation
examined in Figure~\ref{fig:ocean-mechanism}, but the forecast maps alone
do not establish that the adaptive path weights or gate cause the
observed differences. Aggregate conclusions are based on the ten-seed
results in Table~\ref{tab:ocean} and
Figure~\ref{fig:ocean-performance}; component-level evidence comes from
the controlled ablations.

\subsection{Expanded graph comparison protocol}
\label{sec:r1-ocean-comparison}
The matched block in Table~\ref{tab:ocean} shares the $944$-node graph,
$8\to4$-week temporal/node-identity interface, batch $16$ and final-epoch evaluation.
Propagation cores retain their declared mechanisms and fixed recipes
(Appendix~\ref{app:r1-settings}). The LR $0.003$ setting has a separate
validation-selection budget; its selection and gate controls follow below.
\subsection{Additional Ocean optimization and gate controls}
\label{app:r1-ocean-followups}

\paragraph{Validation-selected learning rate.}
The additional PIANO setting retains the original graph, temporal/node-identity interface, full gate, $43{,}083$ parameters, $40$ epochs and final-epoch evaluation. LR $0.003$ is selected before testing using three paired validation seeds, each improving final-epoch validation Mean ACC over LR $0.001$. Those checkpoints receive one registered test each, supplemented by seven independently trained seeds. Mean ACC improves from $0.5093\pm0.0010$ to $0.5245\pm0.0013$; week-1/week-4 ACC reaches $0.7845\pm0.0007$/$0.3318\pm0.0018$.

The reported baseline cohorts retain their original LR $0.001$ recipes. PIANO's additional validation selection has a distinct budget, so the comparison characterizes these disclosed configurations. Table~\ref{tab:r1-ocean} retains the original PIANO reference and the selected setting separately. Isolated runtime measurements use the original-reference checkpoints; the historical ConvLSTM Mean ACC remains $0.547\pm0.004$.

\paragraph{Structure-specific control.}
At the original LR $0.001$, ten paired full/feature-only fits yield Mean ACC $0.509255/0.509263$. Full minus feature-only is $-0.00000871$, with an exploratory $95\%$ paired interval $[-0.00003447,+0.00001704]$. These nearly identical means characterize the optional gate under this protocol. This exploratory comparison remains separate from the gate family in Appendix~\ref{app:r1-gates} and from the additional-learning-rate cohort.

\section{SEVIR Radar-Nowcasting Experiments}
\label{app:r1-sevir-section}
\label{app:sevir}
\subsection{Forecasting performance and evaluation protocol}

The short-horizon model encodes $128\times128$ VIL frames on a
$32\times32$ latent grid with a fixed coordinate-based $8$-NN graph. The
$5\to2$ forecast uses VIL scaled by $255$. The historical protocol partitions
2018 windows for training and validation, allowing windows from the same
event in both, and tests on 2019 events. The event-level split below tests
sensitivity to this dependence. The bounded-event attribution study has
its own protocol (Appendix~\ref{app:r1-feedback}).

\paragraph{Metrics.}
Forecast MSE is averaged over the evaluated pixels and leads. At normalized VIL
threshold $q$, $\operatorname{CSI@}q=\operatorname{TP}_q/
(\operatorname{TP}_q+\operatorname{FP}_q+\operatorname{FN}_q)$; the
window-split tables pool these contingency counts globally across all evaluated
samples, pixels and forecast leads.

\begin{table}[htbp]
\centering\small
\setlength{\tabcolsep}{5pt}
\begin{tabular}{@{}lrrrr@{}}\toprule
Model & Params & $10^3$MSE$\downarrow$ & CSI@0.5$\uparrow$ & CSI@0.7$\uparrow$\\\midrule
SimVP & 309K & 5.72\pmv{0.23} & 0.6653\pmv{0.0371} & 0.6869\pmv{0.0449}\\
Earthformer & 2.0M & 6.52\pmv{0.50} & 0.6406\pmv{0.0438} & 0.6506\pmv{0.0592}\\\midrule
Graph WaveNet & 171.2K & \textbf{5.59}\pmv{0.06} & \textbf{0.7288}\pmv{0.0015} & \textbf{0.7711}\pmv{0.0124}\\
CGNN-graph & 61.3K & 5.89\pmv{0.14} & 0.7115\pmv{0.0126} & 0.7382\pmv{0.0050}\\
STGODE-graph & 65.4K & 5.87\pmv{0.04} & 0.7171\pmv{0.0016} & 0.7403\pmv{0.0011}\\
GRAND-nl & 69.5K & 5.82\pmv{0.03} & 0.7192\pmv{0.0012} & 0.7393\pmv{0.0055}\\
HOPE & 65.4K & 5.80\pmv{0.04} & 0.7202\pmv{0.0019} & 0.7420\pmv{0.0015}\\
Latent CNN-only & 69.6K & 5.80\pmv{0.04} & 0.7190\pmv{0.0006} & 0.7418\pmv{0.0008}\\
One-hop Graph ODE & 65.4K & 5.79\pmv{0.05} & 0.7202\pmv{0.0028} & 0.7397\pmv{0.0073}\\
PIANO & 69.9K & 5.66\pmv{0.08} & 0.7273\pmv{0.0050} & 0.7423\pmv{0.0063}\\\bottomrule
\end{tabular}
\caption{SEVIR $5\to2$ results. MSE uses ten window-split seeds; globally pooled CSI uses five. All values are mean $\pm$ sample SD.}
\label{tab:r1-sevir-original}
\end{table}

\paragraph{Historical runtime.}
PIANO requires $539.9\pm3.3$ seconds per extrapolated epoch,
$1.79$ ms/sample at inference and $349$ MB peak training memory.
The matched one-hop model requires $397.3\pm1.1$ seconds, $1.32$ ms/sample
and $287$ MB under this audit.

\paragraph{Longer horizons and event-level validation.}
Table~\ref{tab:r1-sevir-long-original} extends the forecast from two
to ten frames under the window-split protocol. A separate event-level
training and validation split has 7,167 and 398 events (308,181 and 17,114
windows) and retains the 2019 test set. Its five-seed official-test MSEs are
$0.00546\pm0.00017$ for SimVP, $0.00566\pm0.00017$ for Graph WaveNet,
$0.00581\pm0.00005$ for the latent CNN-only backbone, and
$0.00572\pm0.00021$ for PIANO.

\begin{table}[htbp]
\centering\small
\setlength{\tabcolsep}{6pt}
\begin{tabular}{@{}lrrr@{}}\toprule
Model & $10^3$MSE$\downarrow$ & CSI@0.5$\uparrow$ & CSI@0.7$\uparrow$\\\midrule
Latent CNN-only & 16.07\pmv{0.06} & 0.4405\pmv{0.0011} & 0.3803\pmv{0.0042}\\
Graph WaveNet & 16.31\pmv{0.76} & 0.4485\pmv{0.0116} & 0.4275\pmv{0.0305}\\
SimVP & 16.84\pmv{1.36} & \textbf{0.4680}\pmv{0.0090} & \textbf{0.4628}\pmv{0.0136}\\
PIANO & \textbf{15.27}\pmv{0.10} & 0.4641\pmv{0.0019} & 0.3817\pmv{0.0083}\\\bottomrule
\end{tabular}
\caption{SEVIR window-split $5\to10$ stress test. MSE uses ten seeds and globally pooled CSI five; values are mean $\pm$ sample SD.}
\label{tab:r1-sevir-long-original}
\end{table}

\subsection{Qualitative forecasts}
\label{app:extrafigs}

\begin{figure}[!htbp]
\centering
\includegraphics[width=0.95\linewidth]{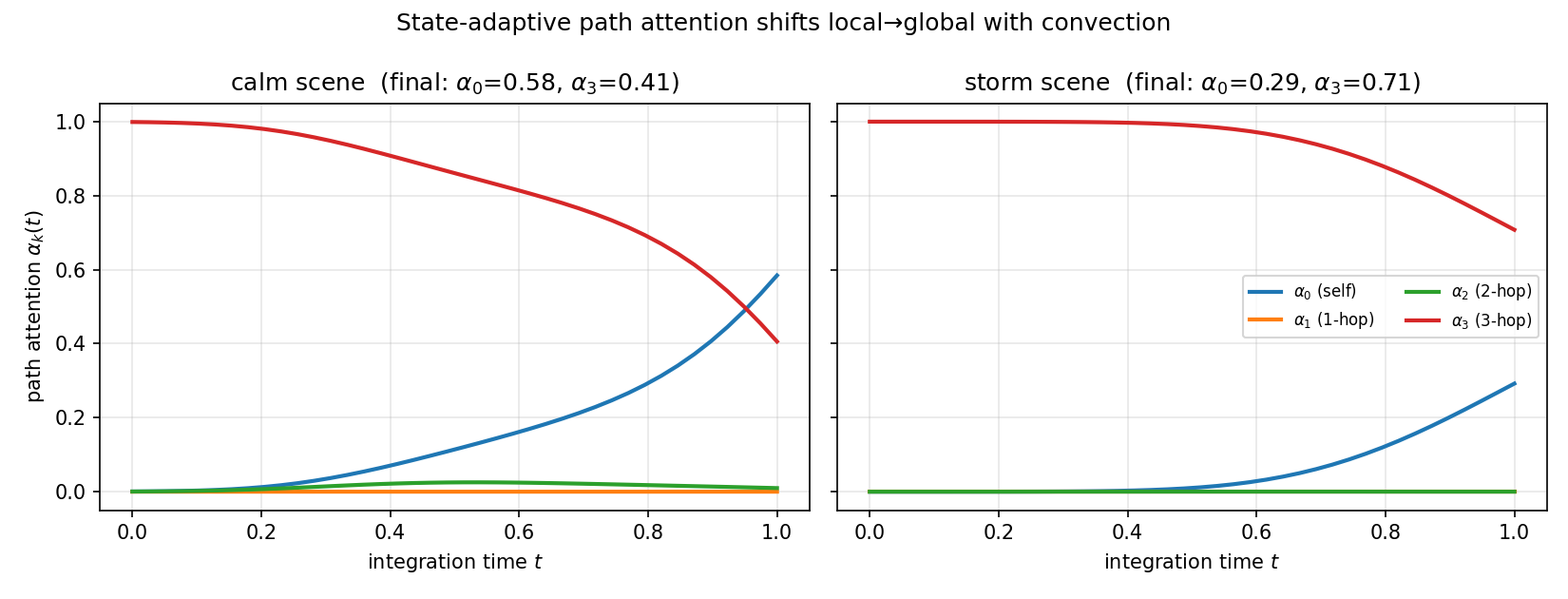}
\caption{Qualitative SEVIR diagnostic of adaptive path weights
$\boldsymbol{\alpha}(t)$: the displayed calm and convective cases place different mass on
hop orders. Complementary trained-controller comparisons are in Appendix~\ref{app:r1-feedback}.}
\label{fig:alpha}
\end{figure}

\begin{figure}[!htbp]
\centering
\includegraphics[width=0.95\textwidth]{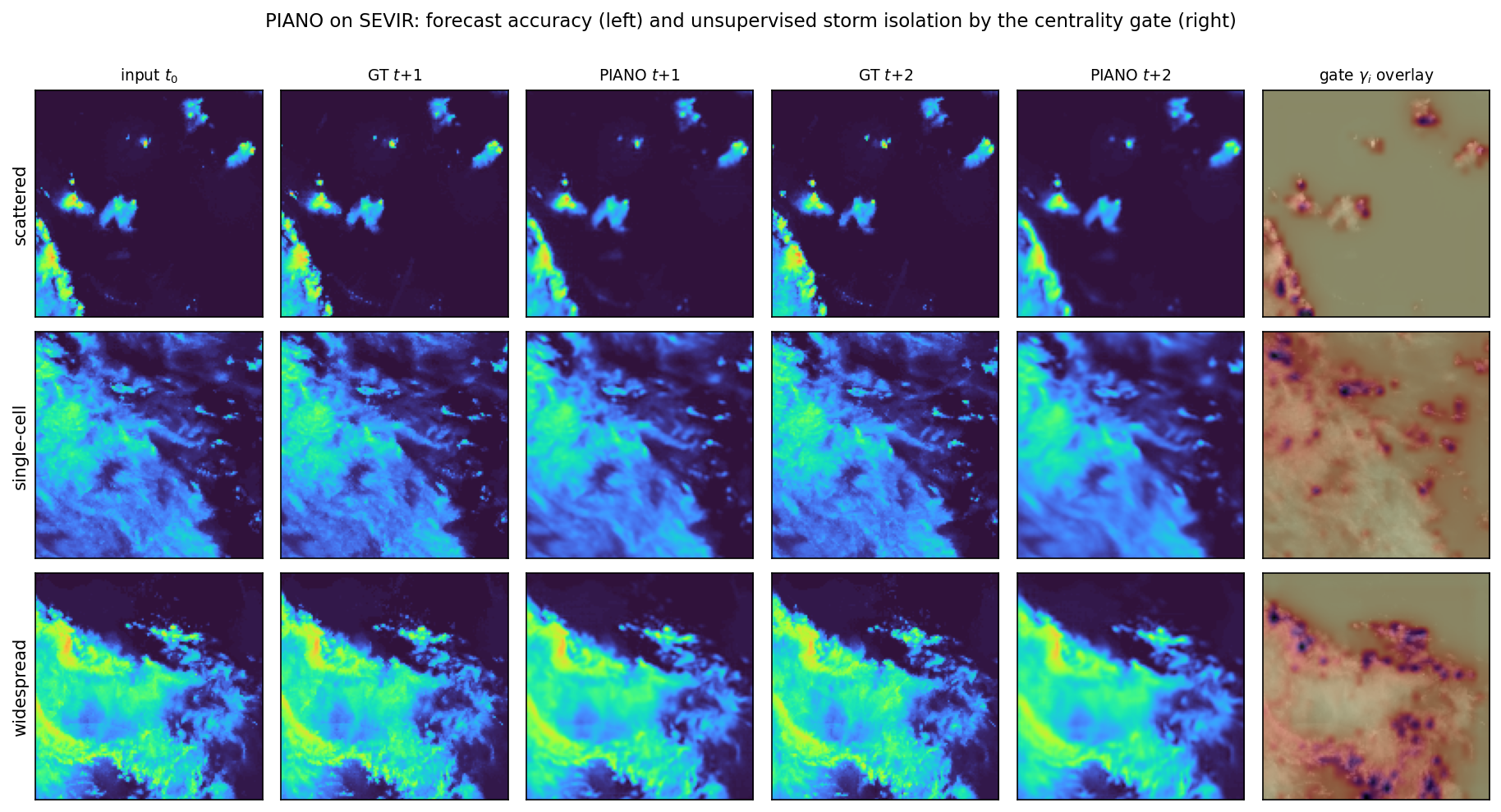}
\caption{SEVIR nowcasts and qualitative unsupervised $\gamma_i$ storm-core overlays.
The overlays illustrate learned gate behaviour; matched gate comparisons appear in
Appendix~\ref{app:r1-gates}.}
\label{fig:sevir-combined}
\end{figure}

\subsection{SEVIR Component and Functional-Use Analysis}
\label{app:sevir-abl}

The historical window-split $5{\to}2$ study reports a completed ten-seed
$2\times2$ comparison of walk-length controller adaptivity and node gating,
together with a matched latent CNN-only control (Table~\ref{tab:sevir-abl-status}).
Performance differences are small, on the order of $10^{-4}$ MSE, consistent with
the fixed, nearly regular latent grid.
The separately bounded stable-event attribution study in
Appendices~\ref{app:r1-feedback} and~\ref{app:r1-gates} uses a different
protocol; its scores are not pooled with these historical window-split results.

\begin{table}[!htbp]
\centering
\small
\setlength{\tabcolsep}{5pt}
\begin{tabular}{lcc}
\toprule
Variant & Params & MSE$\downarrow$ \\
\midrule
Latent CNN-only & 69.6K & $0.005799\pmv{0.000043}$ \\
PIANO (learned-fixed, gate off) & 65.4K & $0.005759\pmv{0.000079}$ \\
PIANO (learned-fixed, gate on) & 65.4K & $0.005769\pmv{0.000042}$ \\
Adaptive $\times$ gate off & 69.9K & $0.005733\pmv{0.000082}$ \\
PIANO (adaptive $\times$ gate on) & 69.9K & $0.005656\pmv{0.000085}$ \\
\bottomrule
\end{tabular}
\caption{Historical SEVIR $5{\to}2$ controller $\times$ gate study, Values are mean $\pm$ sample SD over ten seeds.}
\label{tab:sevir-abl-status}
\end{table}

Inference-time interventions on five trained full-PIANO checkpoints hold the encoder,
decoder, latent state, and all remaining parameters fixed and evaluate a frozen
800-batch prefix of the official test set. Permuting inferred walk-length schedules
within each batch, or replacing them by the validation-set mean schedule, increases
prefix MSE on four of five checkpoints. Seed~1 has a collapsed schedule for which both
interventions reproduce the native schedule to approximately $10^{-12}$. Excluding this
checkpoint, the permutation and mean interventions increase MSE by
$(1.10\pm0.48)\times10^{-4}$ and $(1.36\pm0.52)\times10^{-4}$, respectively.
Shuffling $c_i$ across nodes has negligible effect ($\Delta\mathrm{MSE}\sim10^{-8}$).
These results indicate functional use of the inferred walk-length schedule in most
checkpoints, but negligible predictive effect of node-wise topology alignment on this
latent radar graph. They do not establish that ongoing feedback is needed beyond
initial-state conditioning; that question is addressed by the independently retrained
controls in Appendix~\ref{app:r1-feedback}.

\subsection{Path-order and rollout diagnostics}
\label{app:sevir-L}

We swept path order $L\in\{1,2,3,4\}$ on SEVIR under a reduced training budget
(subsample fraction $0.1$, $15$ epochs). The displayed five-seed validation sweep shows no
monotonic trend across $L$; differences between means are small relative to the reported
sample SDs. Because this reduced protocol differs from Table~\ref{tab:r1-sevir-original}, we do not use
it to draw conclusions about the main SEVIR setting.

\begin{table}[H]\centering\small
\begin{minipage}[t]{0.47\linewidth}
\vspace{0pt}\centering
\setlength{\tabcolsep}{3pt}
\begin{tabular}{lcc}
\toprule
$L$ & CSI@0.7$\uparrow$ & CSI@0.9$\uparrow$ \\
\midrule
1 & 0.622\pmv{0.024} & 0.235\pmv{0.120} \\
2 & \textbf{0.628}\pmv{0.013} & \textbf{0.308}\pmv{0.098} \\
3 & 0.626\pmv{0.015} & 0.281\pmv{0.092} \\
4 & 0.622\pmv{0.014} & 0.284\pmv{0.099} \\
\bottomrule
\end{tabular}
\caption{SEVIR path-order sweep: validation mean $\pm$ SD over five seeds (subsample $0.1$, $15$ epochs).}
\label{tab:sevir-L}
\end{minipage}\hfill
\begin{minipage}[t]{0.50\linewidth}
\vspace{0pt}\centering
\setlength{\tabcolsep}{3pt}
\begin{tabular}{lcccc}
\toprule
Lead frame & 1 & 4 & 7 & 10 \\
\midrule
MSE$\downarrow$      & 0.0044 & 0.0128 & 0.0191 & 0.0239 \\
CSI@0.5$\uparrow$    & 0.713 & 0.493 & 0.352 & 0.215 \\
CSI@0.7$\uparrow$    & 0.627 & 0.322 & 0.130 & 0.058 \\
\bottomrule
\end{tabular}
\caption{SEVIR rollout at four leads. Descriptive test aggregates; seed-wise SDs were not retained.}
\label{tab:longhorizon}
\end{minipage}
\end{table}

\section{Static Graph Learning and Scalability}
\label{app:r1-static-section}
\label{app:static}
\subsection{Original reference results and resources}

On Cora, Citeseer and PubMed~\citep{planetoid2016}, the original comparison includes GCN~\citep{gcn2017} and uses ten fixed train/validation/test splits, hidden width 64 and validation-selected checkpoints. These reference results remain separate from the expanded comparisons in Tables~\ref{tab:r1-pubmed} and~\ref{tab:r1-arxiv}, including the gate-off arxiv reference.

\begin{table}[htbp]
\centering\small
\setlength{\tabcolsep}{7pt}
\begin{tabular}{@{}lccc@{}}\toprule
Model & Cora & Citeseer & PubMed\\\midrule
MLP & 0.753\pmv{0.027} & 0.732\pmv{0.017} & 0.863\pmv{0.005}\\
GCN & 0.874\pmv{0.013} & \textbf{0.761}\pmv{0.011} & 0.871\pmv{0.007}\\
GPR-GNN & \textbf{0.878}\pmv{0.013} & 0.760\pmv{0.013} & 0.881\pmv{0.007}\\
GRAND-l & 0.858\pmv{0.011} & 0.745\pmv{0.013} & 0.829\pmv{0.004}\\
GraphCON & 0.841\pmv{0.017} & 0.719\pmv{0.018} & 0.841\pmv{0.005}\\
GREAD & 0.871\pmv{0.013} & \textbf{0.761}\pmv{0.012} & 0.870\pmv{0.006}\\
PIANO & 0.873\pmv{0.014} & 0.760\pmv{0.010} & \textbf{0.895}\pmv{0.003}\\\bottomrule
\end{tabular}
\caption{Citation-graph test accuracy, mean $\pm$ sample SD over ten splits.}
\label{tab:r1-static-original}
\end{table}

The original ogbn-arxiv evaluation~\citep{ogb2020} uses the official temporal split with 90,941/29,799/48,603 train/validation/test nodes. The graph is symmetrised, duplicate edges are coalesced and one self-loop is added per node, giving 2,484,941 nonzero entries. PIANO uses $L=3$, $d=64$, $T=1$ and RK4 NFE 4. Its original full-gate reference reaches $0.666\pm0.007$ accuracy with 19.5K parameters, 100 ms full-graph inference and 1,340 MB peak memory. GCN/GPR-GNN use 10.9K parameters, 47/51 ms and 588/870 MB, respectively, at accuracies $0.655\pm0.002$/$0.660\pm0.003$; original GREAD gives $0.573\pm0.006$ over five seeds. These resource figures establish practical full-graph continuous multi-order propagation under the original protocol. The expanded gate-off PIANO cohort is reported separately in Table~\ref{tab:r1-arxiv}.

\subsection{Original static component comparisons}
\label{app:r1-static-original-controls}
Table~\ref{tab:r1-static-original-controls} reports the original component study.
Cora, Citeseer and PubMed use ten fixed splits; ogbn-arxiv uses ten seeds and
reports both validation and test accuracy. The learned-fixed controller uses one
trainable mixture shared across inputs and integration times.
These cohorts retain their original initialization and checkpoints.
The expanded Cora/Citeseer comparison uses a separately fitted PIANO reference with
paired encoder/readout initialization (Appendix~\ref{app:r1-citation}); its results
remain separate from these component comparisons.

\begin{table}[!htbp]
\centering\small
\setlength{\tabcolsep}{3pt}
\begin{tabular}{@{}lccccc@{}}\toprule
& & & & \multicolumn{2}{c}{ogbn-arxiv}\\
\cmidrule(l){5-6}
Variant & Cora & Citeseer & PubMed & Validation & Test\\\midrule
One-hop Graph ODE & 0.861\pmv{0.016} & 0.750\pmv{0.013} & 0.891\pmv{0.006} & 0.665\pmv{0.006} & 0.661\pmv{0.006}\\
Learned fixed $\alpha$ & 0.868\pmv{0.015} & \textbf{0.761}\pmv{0.015} & 0.895\pmv{0.005} & 0.671\pmv{0.004} & 0.664\pmv{0.005}\\
$\alpha(H,t)$, no gate & 0.866\pmv{0.016} & 0.759\pmv{0.011} & \textbf{0.897}\pmv{0.006} & 0.671\pmv{0.007} & 0.665\pmv{0.007}\\
$\alpha(H,t)$, full gate & \textbf{0.873}\pmv{0.014} & 0.760\pmv{0.010} & 0.895\pmv{0.003} & \textbf{0.673}\pmv{0.006} & \textbf{0.666}\pmv{0.007}\\
\bottomrule\end{tabular}
\caption{Static component comparisons. Values are mean accuracy (fraction) $\pm$ sample SD over ten splits or seeds. Bold marks the highest displayed mean in each column.}
\label{tab:r1-static-original-controls}
\end{table}

Full PIANO has a higher displayed mean than the one-hop variant on all four test
datasets, while learned-fixed and adaptive variants have nearby means. These
descriptive comparisons characterize the original multi-order models; the
independently trained feedback and gate decompositions in
Appendices~\ref{app:r1-feedback} and~\ref{app:r1-gates} provide the additional
matched attribution studies. The matched static controller means are close and
their paired intervals include zero, leaving the additional feedback benefit
uncertain. Initial graph/features may already provide useful conditioning context
on these transductive tasks; this is an explanatory hypothesis.

\subsection{Original arxiv topology-signal interventions}
\label{app:r1-arxiv-original-interventions}
The intervention study uses five independently trained ogbn-arxiv
checkpoints. At inference, it replaces the native node-wise structural signature
with a shuffled signature or its graph-wide mean, or removes the structural term
from the gate. The shuffled condition uses twenty fixed node permutations per
checkpoint.

\begin{table}[!htbp]
\centering\small
\setlength{\tabcolsep}{5pt}
\begin{tabular}{@{}lcccc@{}}\toprule
Condition & Native & Shuffled & Mean & Structure off\\\midrule
Test accuracy$\uparrow$ & 0.6655\pmv{0.0057} & 0.6655\pmv{0.0057} & 0.6655\pmv{0.0057} & 0.6655\pmv{0.0057}\\
Difference & --- & 0.0000 & 0.0000 & 0.0000\\\bottomrule
\end{tabular}
\caption{Topology-signal interventions on ogbn-arxiv across five checkpoints.}
\label{tab:r1-arxiv-original-interventions}
\end{table}

The intervention means coincide at the reported precision. In these saved
checkpoints, $|a|\approx0.02$, $\operatorname{std}_i(c_i)\approx0.079$ and
$\operatorname{std}_i(\gamma_i)\approx0.005$, with at least $99\%$ of nodes having
$\gamma_i>0.95$. These diagnostics describe a nearly open learned gate in this
original arxiv cohort. Proposition~\ref{prop:wl} characterizes the structural
distinctions available to suitable model parameters; trained structural utility is
evaluated separately by the controlled Springs and matched gate studies.

\subsection{Matched Cora and Citeseer comparisons}
\label{app:r1-citation}
PIANO, A-DGN, SWAN, MixHop and DReW use the original cached graphs/features and ten paired split/seed settings. Encoder/readout initialization is paired within each split. These cohorts remain separate from the original results in Appendix~\ref{app:static}.

All use Adam with LR $0.01$, weight decay $0.0005$, width $64$, dropout $0.5$, a $200$-epoch ceiling, patience $50$ and gradient clipping $5$. The earliest strict maximum validation accuracy selects the checkpoint for one test evaluation. Processor settings transfer from the PubMed-selected LR $0.01$ recipes, with no Cora/Citeseer hyperparameter search.

\begin{table}[htbp]
\centering\small
\setlength{\tabcolsep}{7pt}
\begin{tabular}{@{}lrrrr@{}}\toprule
& \multicolumn{2}{c}{Cora} & \multicolumn{2}{c}{Citeseer}\\
\cmidrule(lr){2-3}\cmidrule(l){4-5}
Method & Accuracy$\uparrow$ & Active params & Accuracy$\uparrow$ & Active params\\\midrule
A-DGN & 0.8547\pmv{0.0158} & 100,487 & \textbf{0.7580}\pmv{0.0168} & 245,702\\
SWAN & 0.8565\pmv{0.0184} & 104,583 & 0.7488\pmv{0.0156} & 249,798\\
MixHop & 0.8483\pmv{0.0111} & 100,551 & 0.7436\pmv{0.0201} & 245,766\\
DReW & 0.8398\pmv{0.0093} & 133,834 & 0.7186\pmv{0.0136} & 279,049\\
PIANO & \textbf{0.8694}\pmv{0.0135} & 100,878 & 0.7522\pmv{0.0191} & 246,093\\
\bottomrule\end{tabular}
\caption{Matched citation-graph comparisons. Accuracy is mean $\pm$ sample SD over ten split/seed pairs; bold marks the highest displayed mean.}
\label{tab:r1-citation}
\end{table}

PIANO uses $L=3$, $T=1$, RK4 NFE $4$ and the full gate. A-DGN/SWAN use ten steps of size $0.05$; A-DGN uses GCN aggregation and damping $0.1$. MixHop uses two layers and powers $0,1,2$; DReW uses depth $2$ and $\nu=1$. PIANO has the highest Cora mean and second-highest Citeseer mean among these five matched models.

\subsection{PubMed: original split comparison}
\label{sec:r1-pubmed-comparison}
The original ten split/seed pairs use width $64$, Adam LR $0.01$, weight decay
$0.0005$, dropout $0.5$, a $200$-epoch ceiling and patience $50$; validation accuracy
selects checkpoints. Accuracy is a fraction. Full-gate PIANO has the highest displayed
mean; its gate-off cohort and the independent gate decomposition
(Appendix~\ref{app:r1-gates}) remain separately identified. Propagation recipes are in Appendix~\ref{app:r1-settings}.
The retained PubMed GRAND-l and GREAD-BS runs use the same ten split/seed pairs, width $64$, LR $0.01$, dropout $0.5$, weight decay $0.0005$, a $200$-epoch ceiling and patience $50$. Both use eight unit Euler steps. GRAND-l has fixed-graph linear diffusion; GREAD-BS adds the learned blurring--sharpening reaction. The main paper uses GRAND as a family label; its nonlinear forecasting implementations are identified in Appendix~\ref{app:r1-settings}.

\begin{table}[!htbp]\centering\small
\setlength{\tabcolsep}{4pt}
\begin{minipage}[t]{0.49\linewidth}\centering
\textit{Baselines}\par\smallskip
\begin{tabular}{@{}lrr@{}}\toprule
Model & Params & Accuracy$\uparrow$\\\midrule
MixHop & 40.6K & \ensuremath{0.8898\,{\scriptstyle\pm 0.0044}} \\
PAN convolution & 40.6K & \ensuremath{0.8438\,{\scriptstyle\pm 0.0042}} \\
DReW & 73.9K & \ensuremath{0.8948\,{\scriptstyle\pm 0.0033}} \\
PathNN-SP & 65.5K & \ensuremath{0.8870\,{\scriptstyle\pm 0.0045}} \\
PDE-GCN & 48.6K & \ensuremath{0.8677\,{\scriptstyle\pm 0.0062}} \\
GraphCON & 40.6K & \ensuremath{0.5112\,{\scriptstyle\pm 0.1282}} \\
\bottomrule\end{tabular}\end{minipage}\hfill
\begin{minipage}[t]{0.49\linewidth}\centering
\textit{Baselines and PIANO}\par\smallskip
\begin{tabular}{@{}lrr@{}}\toprule
Model & Params & Accuracy$\uparrow$\\\midrule
A-DGN & 40.5K & \ensuremath{0.8881\,{\scriptstyle\pm 0.0057}} \\
PH-DGN-C & 36.4K & \ensuremath{0.8244\,{\scriptstyle\pm 0.0158}} \\
SWAN & 44.6K & \ensuremath{0.8867\,{\scriptstyle\pm 0.0070}} \\
SONAR & 65.5K & \ensuremath{0.8905\,{\scriptstyle\pm 0.0051}} \\
GRAND-l & 32.3K & \ensuremath{0.8289\,{\scriptstyle\pm 0.0043}} \\
GREAD-BS & 32.3K & \ensuremath{0.8701\,{\scriptstyle\pm 0.0063}} \\
\midrule
PIANO (gate off) & 40.9K & \ensuremath{0.8951\,{\scriptstyle\pm 0.0061}} \\
PIANO (full gate) & 40.9K & \ensuremath{\mathbf{0.8965}\,{\scriptstyle\pm 0.0053}} \\
\bottomrule\end{tabular}\end{minipage}
\caption{PubMed: original split comparison, mean $\pm$ sample SD over ten seeds. Bold ranks all displayed means.}
\label{tab:r1-pubmed}
\end{table}

\subsection{ogbn-arxiv: compact full-graph comparison}
\label{sec:r1-arxiv-comparison}
The compact width-$64$ comparison uses validation-selected checkpoints, a
$500$-epoch ceiling and patience $50$. Gate-off PIANO ranks second among eight completed
methods, following A-DGN. Propagation recipes are in Appendix~\ref{app:r1-settings}.

\begin{table}[!htbp]\centering\small
\setlength{\tabcolsep}{4pt}
\begin{minipage}[t]{0.49\linewidth}\centering
\textit{Baselines}\par\smallskip
\begin{tabular}{@{}lrr@{}}\toprule
Model & Params & Accuracy$\uparrow$\\\midrule
MixHop & 19.2K & \ensuremath{0.6657\,{\scriptstyle\pm 0.0020}} \\
PAN convolution & 19.2K & \ensuremath{0.5767\,{\scriptstyle\pm 0.0088}} \\
PDE-GCN & 27.2K & \ensuremath{0.4756\,{\scriptstyle\pm 0.0025}} \\
GraphCON & 19.2K & \ensuremath{0.1287\,{\scriptstyle\pm 0.0761}} \\
\bottomrule\end{tabular}\end{minipage}\hfill
\begin{minipage}[t]{0.49\linewidth}\centering
\textit{Baselines and PIANO}\par\smallskip
\begin{tabular}{@{}lrr@{}}\toprule
Model & Params & Accuracy$\uparrow$\\\midrule
A-DGN & 19.1K & \ensuremath{\mathbf{0.6867}\,{\scriptstyle\pm 0.0043}} \\
PH-DGN-C & 15.0K & \ensuremath{0.2868\,{\scriptstyle\pm 0.0254}} \\
SWAN & 23.2K & \ensuremath{0.6718\,{\scriptstyle\pm 0.0033}} \\
\midrule
PIANO & 19.5K & \ensuremath{0.6750\,{\scriptstyle\pm 0.0033}} \\
\bottomrule\end{tabular}\end{minipage}
\caption{ogbn-arxiv: compact full-graph comparison, mean $\pm$ sample SD over ten seeds. Bold ranks all displayed means.}
\label{tab:r1-arxiv}
\end{table}

\section{Additional Forecasting and Graph Benchmarks}
\label{app:r1-baselines}
\label{app:r1-newbenchmarks}
\label{sec:r1-additional}
Weather and traffic comparisons evaluate graph processors under shared task interfaces. The Peptides-func benchmark uses the DReW/LRGB training rules with cited and rerun reference configurations. Results are mean $\pm$ sample SD over ten seeds unless specified. Expanded Wave, Ocean, PubMed and arxiv comparisons appear in their dataset appendices.

\subsection{EngRAD: weather forecasting}
\label{sec:r1-engrad-comparison}\label{app:r1-engrad}
Complete-data weather forecasting uses $487$ locations and five channels,
$24$ observed and $24$ predicted hours, and chronological $2018/2019/2020$ splits.
Training-only normalization defines standardized MAE/MSE. Training uses an $80$-epoch
ceiling, batch $32$ and patience $15$. This protocol complements the original
missing-data HD-TTS benchmark. PIANO achieves mean MAE close to PDE-GCN and GRAND-nl,
extending competitive forecasting to hourly weather. Trained controller comparisons are in
Appendix~\ref{app:r1-feedback}. Propagation recipes are in Appendix~\ref{app:r1-settings}.
GRAND-nl/GREAD-BS use fixed common-shell recipes: width $64$, AdamW LR $0.0003$, RK4 $T=1$/NFE $4$, batch $32$, an $80$-epoch ceiling and patience $15$. Their zero-search recipe remains separate from the other declared validation searches.
SONAR uses $10$ dynamics steps of size $0.05$ and LR $0.0003$.

\begin{table}[!htbp]\centering\small
\setlength{\tabcolsep}{4pt}
\begin{tabular}{@{}lrrr@{}}\toprule
Model & Params & Std. MAE$\downarrow$ & Std. MSE$\downarrow$\\\midrule
\multicolumn{4}{@{}l}{\textit{Multi-hop/path architectures}}\\
MixHop & 55.9K & \ensuremath{0.4252\,{\scriptstyle\pm 0.0011}} & \ensuremath{0.5231\,{\scriptstyle\pm 0.0027}} \\
PAN convolution & 55.9K & \ensuremath{0.4268\,{\scriptstyle\pm 0.0020}} & \ensuremath{0.5246\,{\scriptstyle\pm 0.0027}} \\
DReW & 89.1K & \ensuremath{0.4289\,{\scriptstyle\pm 0.0015}} & \ensuremath{0.5311\,{\scriptstyle\pm 0.0066}} \\
PathNN-SP & 80.8K & \ensuremath{0.4285\,{\scriptstyle\pm 0.0013}} & \ensuremath{0.5269\,{\scriptstyle\pm 0.0038}} \\
\addlinespace[2pt]
\midrule
\multicolumn{4}{@{}l}{\textit{Differential-equation architectures}}\\
PDE-GCN & 55.7K & \ensuremath{0.4225\,{\scriptstyle\pm 0.0011}} & \ensuremath{0.5173\,{\scriptstyle\pm 0.0025}} \\
GraphCON & 55.9K & \ensuremath{0.4262\,{\scriptstyle\pm 0.0008}} & \ensuremath{0.5250\,{\scriptstyle\pm 0.0043}} \\
A-DGN & 55.8K & \ensuremath{0.4249\,{\scriptstyle\pm 0.0013}} & \ensuremath{0.5215\,{\scriptstyle\pm 0.0029}} \\
PH-DGN-C & 51.7K & \ensuremath{0.4273\,{\scriptstyle\pm 0.0011}} & \ensuremath{0.5242\,{\scriptstyle\pm 0.0023}} \\
SWAN & 59.9K & \ensuremath{0.4252\,{\scriptstyle\pm 0.0014}} & \ensuremath{0.5225\,{\scriptstyle\pm 0.0033}} \\
GRAND-nl & 55.7K & \ensuremath{\mathbf{0.4224}\,{\scriptstyle\pm 0.0012}} & \ensuremath{\mathbf{0.5169}\,{\scriptstyle\pm 0.0023}} \\
GREAD-BS & 47.5K & \ensuremath{0.4240\,{\scriptstyle\pm 0.0012}} & \ensuremath{0.5186\,{\scriptstyle\pm 0.0026}} \\
SONAR & 80.8K & \ensuremath{0.4253\,{\scriptstyle\pm 0.0010}} & \ensuremath{0.5208\,{\scriptstyle\pm 0.0018}} \\
\addlinespace[2pt]
\midrule
PIANO & 56.2K & \ensuremath{0.4228\,{\scriptstyle\pm 0.0014}} & \ensuremath{0.5197\,{\scriptstyle\pm 0.0027}} \\
\addlinespace[2pt]
\bottomrule\end{tabular}
\caption{EngRAD: weather forecasting, mean $\pm$ sample SD over ten seeds. Bold ranks all displayed means. GRAND-nl/GREAD-BS use fixed recipes.}
\label{tab:r1-engrad}
\label{tab:r1-engrad-bridges}
\end{table}

\subsection{Traffic evaluation and published references}
\label{sec:r2-traffic-context}
The METR-LA and PEMS-BAY processor comparisons use twelve observed and
twelve forecast five-minute steps and non-overlapping chronological
$70/10/20$ blocks. Both use training-only normalisation, causal input filling
and masked MAE in native units. The physical graph uses a symmetrised support
from thresholded Gaussian weights on sensor distances. Each graph processor
receives the same per-sensor encoding of the history and feeds the same
decoder architecture, which predicts all twelve leads. Each system is trained
end to end. Methods originally designed for static graphs therefore process a
latent snapshot of the observed window; temporal modelling is supplied by the
shared encoder and decoder and, for dynamical processors, by latent evolution.

Both datasets report MAE at leads $3/6/12$ ($15/30/60$ minutes)
and mean MAE across all twelve steps. The shared training rule uses batch
$32$, an $80$-epoch ceiling and patience $15$. GRAND-nl and GREAD-BS
use fixed width-$64$ recipes with AdamW at LR $0.001$ and four RK4
evaluations over $T=1$, with ten seeds and no additional search.
Appendix~\ref{app:r1-settings} lists the processor recipes.

Table~\ref{tab:r2-traffic-published} gives published results from complete
spatiotemporal systems. DCRNN uses diffusion convolution in a recurrent
encoder--decoder, and Graph WaveNet interleaves temporal convolutions and
graph layers. Their temporal architectures, graph supports and preprocessing
can differ from our shared-interface evaluation. We report the published
horizon MAEs separately from our reruns (Tables~\ref{tab:r1-metr} and
\ref{tab:r1-pems}). The rerun tables evaluate the selected processor recipes
under the stated training budgets.

\begin{table}[!htbp]\centering\small
\begin{tabular}{@{}lrrrrrr@{}}\toprule
& \multicolumn{3}{c}{METR-LA} & \multicolumn{3}{c}{PEMS-BAY}\\
\cmidrule(lr){2-4}\cmidrule(lr){5-7}
Published method & 15 min & 30 min & 60 min & 15 min & 30 min & 60 min\\\midrule
DCRNN~\citep{dcrnn2018} & 2.77 & 3.15 & 3.60 & 1.38 & 1.74 & 2.07\\
Graph WaveNet~\citep{gwnet2019} & 2.69 & 3.07 & 3.53 & 1.30 & 1.63 & 1.95\\
\bottomrule\end{tabular}
\caption{Published traffic forecasting MAE at individual horizons, from
Table~1 of \citet{dcrnn2018} and Table~2 of \citet{gwnet2019}.
Each row retains the source paper's evaluation protocol.}
\label{tab:r2-traffic-published}
\end{table}

\paragraph{Graph-free temporal control.}
To assess the contribution of the graph processor within this interface, we
retrain the encoder and decoder with the processor replaced by the identity
and reuse the original PIANO results for the same three seeds ($42,1,2$).
The data, shared-layer initialisation, optimisation and checkpoint selection
are matched. The graph-free model has fewer parameters. Mean $\pm$ sample SD
for graph-free versus PIANO is $3.8123\pm0.0002$ versus $3.4784\pm0.0018$
on METR-LA and $1.9675\pm0.0008$ versus $1.7798\pm0.0037$ on PEMS-BAY.
PIANO has lower MAE in all three pairs on each traffic dataset. In the
analogous EngRAD comparison, standardised MAE is $0.42390\pm0.00078$
versus $0.42270\pm0.00111$, with PIANO lower in two of three pairs.
The traffic results show a benefit from the graph processor in this
interface; the EngRAD difference is small.

\keepHeadingSpace{18\baselineskip}
\subsection{METR-LA: forecasting processor comparison}
\label{sec:r1-metr-comparison}
Table~\ref{tab:r1-metr} reports the selected METR-LA recipes under the
shared traffic protocol in Appendix~\ref{sec:r2-traffic-context}. A separate
PIANO validation-selected setting is described below.

\begin{table}[H]\centering\small
\setlength{\tabcolsep}{3pt}
\begin{tabular}{@{}lrrrrr@{}}\toprule
Model & Params & MAE$_{15}\downarrow$ & MAE$_{30}\downarrow$ & MAE$_{60}\downarrow$ & Mean MAE$\downarrow$\\\midrule
\multicolumn{6}{@{}l}{\textit{Multi-hop/path architectures}}\\
MixHop & 36.4K & \ensuremath{2.930\,{\scriptstyle\pm 0.002}} & \ensuremath{3.481\,{\scriptstyle\pm 0.005}} & \ensuremath{4.286\,{\scriptstyle\pm 0.011}} & \ensuremath{3.477\,{\scriptstyle\pm 0.005}} \\
PAN convolution & 28.1K & \ensuremath{3.004\,{\scriptstyle\pm 0.002}} & \ensuremath{3.632\,{\scriptstyle\pm 0.003}} & \ensuremath{4.599\,{\scriptstyle\pm 0.006}} & \ensuremath{3.645\,{\scriptstyle\pm 0.004}} \\
DReW & 136.3K & \ensuremath{\mathbf{2.847}\,{\scriptstyle\pm 0.008}} & \ensuremath{\mathbf{3.308}\,{\scriptstyle\pm 0.014}} & \ensuremath{\mathbf{3.926}\,{\scriptstyle\pm 0.017}} & \ensuremath{\mathbf{3.286}\,{\scriptstyle\pm 0.012}} \\
PathNN-SP & 53.1K & \ensuremath{2.868\,{\scriptstyle\pm 0.008}} & \ensuremath{3.335\,{\scriptstyle\pm 0.015}} & \ensuremath{3.953\,{\scriptstyle\pm 0.028}} & \ensuremath{3.309\,{\scriptstyle\pm 0.016}} \\
\addlinespace[2pt]
\midrule
\multicolumn{6}{@{}l}{\textit{Differential-equation architectures}}\\
PDE-GCN & 36.2K & \ensuremath{2.975\,{\scriptstyle\pm 0.001}} & \ensuremath{3.598\,{\scriptstyle\pm 0.002}} & \ensuremath{4.553\,{\scriptstyle\pm 0.004}} & \ensuremath{3.608\,{\scriptstyle\pm 0.002}} \\
GraphCON & 28.1K & \ensuremath{2.955\,{\scriptstyle\pm 0.001}} & \ensuremath{3.573\,{\scriptstyle\pm 0.003}} & \ensuremath{4.532\,{\scriptstyle\pm 0.005}} & \ensuremath{3.587\,{\scriptstyle\pm 0.003}} \\
A-DGN & 28.0K & \ensuremath{2.940\,{\scriptstyle\pm 0.001}} & \ensuremath{3.525\,{\scriptstyle\pm 0.003}} & \ensuremath{4.420\,{\scriptstyle\pm 0.005}} & \ensuremath{3.532\,{\scriptstyle\pm 0.002}} \\
PH-DGN-C & 23.9K & \ensuremath{2.943\,{\scriptstyle\pm 0.012}} & \ensuremath{3.502\,{\scriptstyle\pm 0.023}} & \ensuremath{4.334\,{\scriptstyle\pm 0.047}} & \ensuremath{3.501\,{\scriptstyle\pm 0.027}} \\
SWAN & 32.1K & \ensuremath{2.930\,{\scriptstyle\pm 0.002}} & \ensuremath{3.503\,{\scriptstyle\pm 0.005}} & \ensuremath{4.373\,{\scriptstyle\pm 0.010}} & \ensuremath{3.508\,{\scriptstyle\pm 0.005}} \\
GRAND-nl & 28.0K & \ensuremath{3.046\,{\scriptstyle\pm 0.002}} & \ensuremath{3.723\,{\scriptstyle\pm 0.003}} & \ensuremath{4.795\,{\scriptstyle\pm 0.005}} & \ensuremath{3.745\,{\scriptstyle\pm 0.003}} \\
GREAD-BS & 19.8K & \ensuremath{3.059\,{\scriptstyle\pm 0.003}} & \ensuremath{3.740\,{\scriptstyle\pm 0.006}} & \ensuremath{4.811\,{\scriptstyle\pm 0.013}} & \ensuremath{3.761\,{\scriptstyle\pm 0.007}} \\
\addlinespace[2pt]
\midrule
PIANO & 28.6K & \ensuremath{2.931\,{\scriptstyle\pm 0.002}} & \ensuremath{3.485\,{\scriptstyle\pm 0.004}} & \ensuremath{4.288\,{\scriptstyle\pm 0.009}} & \ensuremath{3.478\,{\scriptstyle\pm 0.004}} \\
\addlinespace[2pt]
\bottomrule\end{tabular}
\caption{METR-LA temporal adaptations, mean $\pm$ sample SD over ten seeds. Bold ranks all displayed means. GRAND-nl/GREAD-BS use fixed recipes.}
\label{tab:r1-metr}
\end{table}

\paragraph{Additional validation-selected setting.}
\label{sec:r1-metr-tuning}
A separate gate-off PIANO setting with $L=3$ and LR $0.003$ gives mean MAE
$3.4473\pmv{0.0049}$ over ten seeds, compared with $3.4779\pmv{0.0044}$ for the
original setting. One previously untested seed-$42$ validation checkpoint is reused
for its registered final test; nine further seeds are trained independently.
This cohort retains its own selection history.

\keepHeadingSpace{18\baselineskip}
\subsection{PEMS-BAY: forecasting processor comparison}
\label{sec:r1-pems-comparison}
Table~\ref{tab:r1-pems} reports the PEMS-BAY comparison under the
same shared traffic protocol (Appendix~\ref{sec:r2-traffic-context}).
The supplementary PathNN-SP and PIANO validation recipes are detailed below.

\begin{table}[H]\centering\small
\setlength{\tabcolsep}{3pt}
\begin{tabular}{@{}lrrrrr@{}}\toprule
Model & Params & MAE$_{15}\downarrow$ & MAE$_{30}\downarrow$ & MAE$_{60}\downarrow$ & Mean MAE$\downarrow$\\\midrule
\multicolumn{6}{@{}l}{\textit{Multi-hop/path architectures}}\\
MixHop & 36.4K & \ensuremath{1.383\,{\scriptstyle\pm 0.001}} & \ensuremath{1.813\,{\scriptstyle\pm 0.001}} & \ensuremath{2.345\,{\scriptstyle\pm 0.003}} & \ensuremath{1.778\,{\scriptstyle\pm 0.001}} \\
PAN convolution & 36.4K & \ensuremath{2.505\,{\scriptstyle\pm 0.389}} & \ensuremath{2.755\,{\scriptstyle\pm 0.311}} & \ensuremath{3.139\,{\scriptstyle\pm 0.229}} & \ensuremath{2.764\,{\scriptstyle\pm 0.323}} \\
DReW & 136.3K & \ensuremath{\mathbf{1.352}\,{\scriptstyle\pm 0.003}} & \ensuremath{\mathbf{1.730}\,{\scriptstyle\pm 0.004}} & \ensuremath{\mathbf{2.140}\,{\scriptstyle\pm 0.005}} & \ensuremath{\mathbf{1.679}\,{\scriptstyle\pm 0.003}} \\
PathNN-SP$^{*}$ & 53.1K & $\underline{1.368}\pmv{0.001}$ & $\underline{1.775}\pmv{0.003}$ & $\underline{2.267}\pmv{0.007}$ & $\underline{1.736}\pmv{0.003}$ \\
\addlinespace[2pt]
\midrule
\multicolumn{6}{@{}l}{\textit{Differential-equation architectures}}\\
PDE-GCN & 36.2K & \ensuremath{1.402\,{\scriptstyle\pm 0.001}} & \ensuremath{1.879\,{\scriptstyle\pm 0.002}} & \ensuremath{2.512\,{\scriptstyle\pm 0.004}} & \ensuremath{1.856\,{\scriptstyle\pm 0.002}} \\
GraphCON & 28.1K & \ensuremath{1.391\,{\scriptstyle\pm 0.001}} & \ensuremath{1.863\,{\scriptstyle\pm 0.002}} & \ensuremath{2.481\,{\scriptstyle\pm 0.004}} & \ensuremath{1.838\,{\scriptstyle\pm 0.002}} \\
A-DGN & 28.0K & \ensuremath{1.387\,{\scriptstyle\pm 0.001}} & \ensuremath{1.840\,{\scriptstyle\pm 0.001}} & \ensuremath{2.413\,{\scriptstyle\pm 0.004}} & \ensuremath{1.809\,{\scriptstyle\pm 0.001}} \\
PH-DGN-C & 23.9K & \ensuremath{1.420\,{\scriptstyle\pm 0.015}} & \ensuremath{1.898\,{\scriptstyle\pm 0.028}} & \ensuremath{2.523\,{\scriptstyle\pm 0.057}} & \ensuremath{1.872\,{\scriptstyle\pm 0.032}} \\
SWAN & 32.1K & \ensuremath{1.388\,{\scriptstyle\pm 0.001}} & \ensuremath{1.838\,{\scriptstyle\pm 0.001}} & \ensuremath{2.415\,{\scriptstyle\pm 0.003}} & \ensuremath{1.808\,{\scriptstyle\pm 0.002}} \\
GRAND-nl & 28.0K & \ensuremath{1.432\,{\scriptstyle\pm 0.002}} & \ensuremath{1.937\,{\scriptstyle\pm 0.004}} & \ensuremath{2.635\,{\scriptstyle\pm 0.009}} & \ensuremath{1.922\,{\scriptstyle\pm 0.004}} \\
GREAD-BS & 19.8K & \ensuremath{1.437\,{\scriptstyle\pm 0.000}} & \ensuremath{1.950\,{\scriptstyle\pm 0.001}} & \ensuremath{2.652\,{\scriptstyle\pm 0.002}} & \ensuremath{1.933\,{\scriptstyle\pm 0.001}} \\
\addlinespace[2pt]
\midrule
PIANO (original) & 28.4K & \ensuremath{1.383\,{\scriptstyle\pm 0.001}} & \ensuremath{1.818\,{\scriptstyle\pm 0.002}} & \ensuremath{2.345\,{\scriptstyle\pm 0.007}} & \ensuremath{1.780\,{\scriptstyle\pm 0.003}} \\
PIANO (selected)$^{\dagger}$ & 28.4K & \ensuremath{1.376\,{\scriptstyle\pm 0.001}} & \ensuremath{1.799\,{\scriptstyle\pm 0.003}} & \ensuremath{2.303\,{\scriptstyle\pm 0.006}} & \ensuremath{1.758\,{\scriptstyle\pm 0.003}} \\
\addlinespace[2pt]
\bottomrule\end{tabular}
\caption{PEMS-BAY temporal adaptations, mean $\pm$ sample SD over ten seeds. Bold marks the best displayed means; underlining marks second-best means. $^{*}$PathNN-SP uses a separately selected length-two recipe. $^{\dagger}$Additional PIANO validation selection is detailed below. GRAND-nl/GREAD-BS use fixed recipes.}
\label{tab:r1-pems}
\label{tab:r1-pems-bridges}
\end{table}

\paragraph{Length-two PathNN-SP.}
We use one deterministic shortest path per ordered pair at maximum length $2$.
Two seed-$42$ validation fits compare LR $0.001$ with $0.0003$ and select
$0.001$. Ten fresh fits at the selected LR give $1.7364\pmv{0.0035}$ Mean MAE
with $53{,}068$ parameters. The earlier length-four validation study was
runtime limited (Appendix~\ref{app:r1-completion}).

\paragraph{Additional validation-selected PIANO setting.}
\label{sec:r1-pems-tuning}
Three validation seeds ($42,1,2$) select LR $0.003$ over $0.001$ by mean
validation MAE, retaining the original $L=3$, gate-off architecture and training rule.
After selection, the three previously untested pilot checkpoints and seven
independently trained seeds are each tested once. PIANO offers a strong
accuracy--capacity trade-off: the selected setting achieves $1.7583\pmv{0.0035}$
Mean MAE, third among the completed ten-seed methods displayed, versus
original PIANO's $1.7798\pmv{0.0029}$ and MixHop's $1.7782\pmv{0.0014}$.
It has $1.12\%$ lower mean error than MixHop and improves in all ten corresponding
seeds, using $28.4$K versus $36.4$K parameters. PIANO uses only $20.9\%$ of
DReW's $136.3$K parameters; DReW achieves $1.6794\pmv{0.0028}$ Mean MAE.
Table~\ref{tab:r1-pems} retains both PIANO settings; this follow-up adds three
validation fits to the original selection budget.

\subsection{Peptides-func under the DReW/LRGB training rules}
\label{sec:r1-peptides-comparison}
\label{sec:peptides-native-standard}
For the Peptides-func benchmark~\citep{lrgb2022}, PIANO follows the no-PE/no-bond DReW training
rules~\citep{drew2023}: official splits, batch $128$, $300$ epochs, AdamW with
LR $0.001$ and zero weight decay, a validation-loss plateau schedule, and
validation-AP checkpoint selection. The selected PIANO has three independent
ODE blocks, width $279$, order $10$, post-solve BatchNorm, and a three-layer
MLP readout; its full recipe is in Appendix~\ref{app:r1-settings}.
Table~\ref{tab:peptides-native-standard} aggregates all three predefined final
seeds ($30,95,12$) for each rerun and lists published values for the cited variants.

\begin{table}[!htbp]\centering\small
\setlength{\tabcolsep}{5pt}
\begin{tabular}{@{}lrrr@{}}\toprule
Method & Our params & Published AP$\uparrow$ & Our rerun AP$\uparrow$\\\midrule
MixHop-GCN & 512.9K & $0.6592\,{\scriptstyle\pm0.0036}$ & $0.6639\,{\scriptstyle\pm0.0085}$\\
DReW-GCN & 517.8K & $0.6996\,{\scriptstyle\pm0.0076}$ & $\mathbf{0.6828}\,{\scriptstyle\pm0.0097}$\\
PH-DGN-C$^{\dagger}$ & 495.3K & $0.6961\,{\scriptstyle\pm0.0070}$ & $0.6331\,{\scriptstyle\pm0.1124}$\\
SONAR$^{\ddagger}$ & 623.2K & $0.6842\,{\scriptstyle\pm0.0011}$ & $0.6791\,{\scriptstyle\pm0.0067}$\\
\midrule
PIANO & 499.7K & --- & $0.6577\,{\scriptstyle\pm0.0114}$\\
\bottomrule\end{tabular}
\caption{Peptides-func benchmark comparison, mean $\pm$ sample SD over
three seeds per rerun. Published values retain their cited configurations;
bold ranks rerun means only. MixHop-GCN and DReW-GCN without LapPE are from
\citet[][Table~2]{drew2023}; conservative PH-DGN-C is from
\citet[][Table~2]{phdgn2025}; SONAR without LapPE is from
\citet[][Table~7]{sonar2025}. Parameter counts describe our reruns.}
\label{tab:peptides-native-standard}
\end{table}

The baseline reruns use the authors' released configurations, with
model-specific features, capacity and training budgets.
$^{\dagger}$PH-DGN-C denotes the conservative variant. We use its released
$250$-epoch configuration. The paper describes a $300$-epoch ceiling.
Its three completed runs give AP $0.7004$, $0.5033$ and $0.6956$.
$^{\ddagger}$SONAR retains bond-feature aggregation and $623{,}186$ parameters.
PIANO's mean is close to MixHop's, and DReW has the highest rerun mean.
Appendix~\ref{app:r1-feedback} separately tests the effect of evolving-state
feedback in matched-controller experiments.

For additional published DE-GNN context, Table~7 of \citet{sonar2025}
reports GRAND $0.5789\pm0.0062$, GraphCON $0.6022\pm0.0068$, A-DGN
$0.5975\pm0.0044$ and SWAN $0.6751\pm0.0039$. These retain their respective
published configurations and are reported as literature context.

\subsubsection{Validation-based configuration selection}
\label{sec:peptides-native-selection}
The prospective search comprises four configurations, each trained on
validation-only seeds $42,1,2$. All twelve complete the $300$-epoch protocol
without loading or scoring test graphs. Selection maximizes mean best
validation AP across the three pilots, with a fixed candidate-order tie break.
Table~\ref{tab:peptides-native-selection} contains validation scores only.
The winner is then trained afresh on final seeds $30,95,12$; each
validation-selected checkpoint receives one test evaluation.

\begin{table}[!htbp]\centering\small
\setlength{\tabcolsep}{5pt}
\begin{tabular}{@{}lrrrr@{}}\toprule
Architecture & Order & Params & Sparse mult./forward & Mean best val. AP$\uparrow$\\\midrule
One ODE block, linear head & 3 & 499,454 & 12 & 0.610880\\
One ODE block, linear head & 10 & 499,909 & 40 & 0.664926\\
Three ODE blocks, MLP head & 3 & 498,352 & 36 & 0.680227\\
Three ODE blocks, MLP head & 10 & 499,717 & 120 & \textbf{0.683023}\\
\bottomrule\end{tabular}
\caption{PIANO validation-only selection under the DReW/LRGB training rules.
Widths are $592$ for the one-block candidates and $279$ for the three-block
candidates, chosen from parameter counts before training. Sparse multiplication
counts describe propagation work; they are not measured runtime ratios.
These validation scores do not establish the unselected candidates' test AP.}
\label{tab:peptides-native-selection}
\end{table}

Two order-$10$, three-block validation pilots were migrated between GPUs
using full optimizer, scheduler and RNG checkpoints. Each replayed epochs
$21$--$23$ after restoring epoch $20$; original histories and the replay records
are retained. Thus the pilots execute $3{,}600$ nominal epochs plus six replayed
epochs. All three fresh final fits execute exactly $300$ epochs without
migration or replay. This resource recovery does not change the candidate
roster, selection criterion or final seeds.

\subsection{Peptides-func: isolated computational cost}
\label{sec:peptides-isolated-resources}

We profile the released-configuration systems and the original task
adaptations in separate suites on an exclusive Quadro RTX 8000. Each suite uses
identical training-graph indices and order, FP32 with autocast and TF32 disabled,
four cached CPU input batches and one active GPU input batch. After ten warmup
steps, five repeats each measure twenty optimizer steps or inference forwards.
Training includes the loss, backward pass and AdamW update. CUDA events measure
device computation after input transfer and external graph preparation; these
timings exclude loading, transfer, preprocessing and validation. Inference uses
evaluation mode while retaining the internal gradients required by Hamiltonian
propagation. Timing uncertainty is sample SD across benchmark repeats, not
training seeds. Memory is peak allocated tensor memory, including the active
input, optimizer and model-owned caches; it is not total driver VRAM.

\paragraph{Released configurations, batch 128.}
Table~\ref{tab:peptides-native-resources} remeasures all five systems
together on one card. It uses the selected PIANO order-10 configuration and the
predefined seed-30 checkpoint for every method, without accuracy reevaluation.
Each inference repeat processes 2,560 actual graphs by cycling the four fixed
batches. These costs accompany the released-configuration accuracy comparison;
they are not interchangeable with the smaller adaptations below.

\begin{table}[!htbp]\centering\small
\setlength{\tabcolsep}{6pt}
\begin{tabular}{@{}lrrrr@{}}\toprule
Model & \shortstack{Train\\ms/step$\downarrow$}
& \shortstack{Inference\\ms/graph$\downarrow$}
& \shortstack{Peak train\\MiB$\downarrow$}
& \shortstack{Peak inference\\MiB$\downarrow$}\\\midrule
MixHop & 80.377\pmv{0.019} & 0.2563\pmv{0.0001} & \textbf{528.0} & \textbf{65.9}\\
DReW & 405.965\pmv{0.566} & 1.8879\pmv{0.0019} & 2726.1 & 199.8\\
PH-DGN-C & 768.352\pmv{0.375} & 2.7088\pmv{0.0007} & 4094.4 & 245.7\\
SONAR & \textbf{52.491}\pmv{0.029} & \textbf{0.1638}\pmv{0.0001} & 1026.8 & 475.0\\
\midrule
PIANO & 442.663\pmv{0.037} & 1.4904\pmv{0.0002} & 1096.6 & 309.3\\
\bottomrule\end{tabular}
\caption{Released-configuration Peptides-func resource measurements at batch
128. Timings are mean $\pm$ sample SD over five repeats; bold marks the best
displayed means or memory values. All five rows use the same RTX 8000 and native
software environment.}
\label{tab:peptides-native-resources}
\end{table}

Relative to DReW, PIANO has $1.27\times$ faster inference and $59.8\%$
lower peak training memory, with $9.0\%$ slower training steps and higher peak
inference memory. Relative to PH-DGN-C, its training and inference are
$1.74\times$ and $1.82\times$ faster, with $73.2\%$ lower peak training memory.
MixHop and SONAR have lower training and inference times than PIANO in this suite.

\paragraph{Original task adaptations, batch 32.}
Table~\ref{tab:peptides-adapted-resources} measures all eleven original
selected processors using their seed-42 checkpoints and the same four fixed
training batches within this suite. It profiles the compact node-feature
architectures in Appendix~\ref{app:r1-settings} (Table~\ref{tab:r1-settings-b}), rather than the released-configuration models above.
Each inference repeat processes 640 actual graphs. Inputs, architectures, batch
size and software environment differ from the batch-128 suite, so the two tables
do not form one runtime ranking.

\begin{table}[!htbp]\centering\small
\setlength{\tabcolsep}{6pt}
\begin{tabular}{@{}lrrrr@{}}\toprule
Model & \shortstack{Train\\ms/step$\downarrow$}
& \shortstack{Inference\\ms/graph$\downarrow$}
& \shortstack{Peak train\\MiB$\downarrow$}
& \shortstack{Peak inference\\MiB$\downarrow$}\\\midrule
MixHop & 6.094\pmv{0.011} & 0.0745\pmv{0.0007} & 59.0 & 47.8\\
PAN convolution & 31.207\pmv{0.266} & 0.2696\pmv{0.0041} & 174.0 & 38.7\\
DReW & 31.927\pmv{0.158} & 0.5110\pmv{0.0052} & 156.0 & 75.6\\
PathNN-SP & 101.209\pmv{0.035} & 2.3334\pmv{0.0013} & 2305.0 & 1351.1\\
PDE-GCN & \textbf{5.165}\pmv{0.012} & \textbf{0.0501}\pmv{0.0003} & \textbf{57.0} & 42.3\\
GraphCON & 15.283\pmv{0.102} & 0.2340\pmv{0.0025} & 151.7 & 50.8\\
A-DGN & 20.845\pmv{0.055} & 0.3829\pmv{0.0037} & 166.2 & 54.1\\
PH-DGN-C & 37.489\pmv{0.416} & 0.5214\pmv{0.0027} & 143.8 & \textbf{35.1}\\
SWAN & 26.063\pmv{0.211} & 0.3861\pmv{0.0013} & 160.1 & 51.1\\
SONAR & 30.150\pmv{0.400} & 0.3516\pmv{0.0005} & 427.2 & 73.0\\
\midrule
PIANO & 15.059\pmv{0.128} & 0.1685\pmv{0.0151} & 78.0 & 53.5\\
\bottomrule\end{tabular}
\caption{Original Peptides-func task-adaptation costs at batch 32, measured in
a separate exclusive RTX 8000 suite. Timings are mean $\pm$ sample SD over five
repeats; bold marks the best displayed means or memory values.}
\label{tab:peptides-adapted-resources}
\end{table}

Here PIANO has lower measured mean training time, inference time and peak
training memory than GraphCON, A-DGN, PH-DGN-C, SWAN and SONAR; its training-time
difference from GraphCON is only $1.5\%$. Compared with PathNN-SP, it is
$6.72\times$ faster per training step and $13.84\times$ faster at inference,
with $96.6\%$ lower peak training memory. PDE-GCN and MixHop remain faster and
lighter in training. The separate Ocean audit appears in
Table~\ref{tab:ocean-runtime}; its task, batch size and timing denominators are
retained.

\paragraph{Propagation work and preprocessing.}
The selected native PIANO performs three ODE blocks, four RK4 field
evaluations per block and ten sparse multiplications per field evaluation:
twelve field calls and 120 sparse multiplications per forward. The released
comparators use four wave updates in one SONAR block, seventeen MixHop layers
with five powers ($0$--$4$), twenty-three DReW layers and sixty-four Hamiltonian
iterations in PH-DGN-C. These describe the configurations rather than equal
units of computation; widths, kernels, readouts and differentiation costs differ.

Graph preparation is measured separately on fixed training support. In
the batch-128 suite, exact DReW 23-hop preprocessing takes $5.9430$ ms/graph over
512 graphs; PIANO's one-time static normalization takes $0.2195$ ms/graph over
the same support. Its repeated sparse batch-adjacency preparation takes $0.0027$
ms/processed graph, measured over 25,600 graph instances drawn from that fixed
support. In the batch-32 suite, DReW hop preprocessing and PathNN-SP shortest-path
preprocessing take $1.0956$ and $1.7163$ ms/graph over 128 graphs. Cached
preparation not remeasured for other methods remains unavailable, not zero.
These separate operations are not a full-dataset preprocessing time, an unseen-test
latency measurement or an end-to-end latency sum.

\subsection{Supplementary PeMS04 Traffic Benchmark}
\label{app:limits}

\paragraph{PeMS04 traffic.}
Table~\ref{tab:pems} reports local reruns with a $6{:}2{:}2$ split, $12{\to}12$ flow,
three traffic channels, no calendar embeddings, MAE loss and $60$ epochs; STGODE uses
Gaussian adjacency. All rows use seeds $42,1,2,3,7$. The table gives the complete
accuracy and parameter comparison under this protocol.

\begin{table}[H]
\centering
\small
\setlength{\tabcolsep}{2.5pt}
\begin{tabular}{lcccc}
\toprule
Model & Params & MAE$\downarrow$ & RMSE$\downarrow$ & MAPE$\downarrow$\\
\midrule
STGCN~\citep{stgcn2018}     & 224K & 24.52\pmv{0.03} & 37.25\pmv{0.03} & 16.67\pmv{0.02}\% \\
DCRNN~\citep{dcrnn2018}    & 373K & 24.00\pmv{0.01} & 36.42\pmv{0.01} & 16.45\pmv{0.02}\% \\
Graph WaveNet~\citep{gwnet2019} & 87K & 20.36\pmv{0.07} & \secondbest{31.08}\pmv{0.10} & 13.82\pmv{0.06}\% \\
MTGNN~\citep{mtgnn2020}     & 71K  & 20.71\pmv{0.05} & 31.11\pmv{0.06} & 14.02\pmv{0.07}\% \\
AGCRN~\citep{agcrn2020}     & 757K & \secondbest{19.80}\pmv{0.14} & \textbf{30.45}\pmv{0.17} & \secondbest{13.34}\pmv{0.14}\% \\
STGODE~\citep{stgode2021}   & 150K & 24.02\pmv{0.03} & 36.44\pmv{0.03} & 16.40\pmv{0.03}\% \\
STG-NCDE~\citep{stgncde2022} & --   & \textbf{19.48}\pmv{0.19} & 31.32\pmv{0.18} & \textbf{13.02}\pmv{0.20}\% \\
GG-ODE~\citep{ggode2023}    & 150K & 23.23\pmv{1.25} & 34.78\pmv{1.74} & 15.53\pmv{0.90}\% \\
\method{} (ours)           & 157K & 22.27\pmv{0.03} & 34.05\pmv{0.06} & 15.11\pmv{0.02}\% \\
\bottomrule
\end{tabular}
\caption{PeMS04 local reruns (mean $\pm$ sample SD over seeds $42,1,2,3,7$). All displayed
values use our protocol; published values under different protocols are not mixed.
The STG-NCDE parameter count was unavailable from our wrapper.}
\label{tab:pems}
\end{table}

\subsection{Completion and Computational Feasibility}
\label{app:r1-completion}
The EngRAD, METR-LA and PEMS-BAY processor comparisons
(Tables~\ref{tab:r1-engrad}, \ref{tab:r1-metr} and~\ref{tab:r1-pems}) report
completed ten-seed cohorts. The partial means below use the completed seeds
in each declared cohort.

\paragraph{Traffic cohorts.}
METR-LA SONAR completed seven seeds (Mean MAE $3.4970\pm0.0086$) and
encountered three nonfinite training losses. On PEMS-BAY, the original
length-four PathNN-SP validation was runtime limited. The separate
length-two PathNN-SP selection and all ten test evaluations completed
(Table~\ref{tab:r1-pems}). The secondary PEMS-BAY SONAR recipe completed
eight seeds (Mean MAE $1.8738\pm0.0038$), with nonfinite forecasts during
validation for seeds $7$ and $23$.

\paragraph{Large-graph preprocessing and memory.}
On ogbn-arxiv, exact DReW and PathNN-SP preprocessing exceeded the
$200$-million-entry guard under the original and reduced depth or path-length
configurations. The original twenty-step SONAR probe exceeded its
$41.64$\,GiB allocator allowance ($94\%$ of card memory). A separate SONAR
configuration with width $32$, five dynamics steps of size $0.05$ and
per-step activation checkpointing completed all ten seeds on the official
split, giving $50.25\pm5.83\%$ accuracy with $13{,}865$ trainable parameters.
This run uses LR $0.003$, a $500$-epoch ceiling and patience $50$.
It keeps the full graph and computes gradients through all five steps.
Table~\ref{tab:r1-arxiv} compares the width-$64$ models.

\paragraph{SONAR selection histories.}
The original EngRAD and PEMS-BAY SONAR searches encountered nonfinite
validation. The separately declared secondary setting uses ten steps of size
$0.05$ and LR $0.0003$. EngRAD completed all ten seeds under this setting
(Table~\ref{tab:r1-engrad}); PEMS-BAY completed eight as described above.

\section{Extended Related Work}
\label{app:related}

\subsection{Continuous-time graph models}
\label{app:related-continuous}
Graph neural ODEs~\citep{chen2018neuralode,DBLP:journals/corr/abs-1911-07532,xhonneux2020cgnn}
replace depth by integration time, with variants for traffic, reaction--diffusion,
and physical systems~\citep{stgode2021,stgncde2022,mtgode2022,stdde2024,gread2023,DBLP:conf/icml/LuoYHJQJZS23,ggode2023,gramode2023,csgode2025}.
These models use fixed diffusion, an integration-fixed learned graph, state-dependent
local edges, or adaptive interaction control. Integration can compose local interactions
over time; this differs from explicitly decomposing and reweighting spatial orders within
each vector-field evaluation.

\subsection{Differential-equation architectures}
\label{app:related-dynamics}
\paragraph{Reading the operator comparison.}
\label{app:operator-details}
Table~\ref{tab:operator-comparison} includes continuous graph dynamics and their
differential-equation-derived discretizations. Explicit order counts spatial transport
within one vector-field evaluation, conditional on the instantiated graph weights and
controller coefficients; it is distinct from total input sensitivity through their
predictors, temporal derivative order, and reach accumulated by numerical integration.
Distances refer to the displayed graph, which can differ from the original graph when
connectivity is learned. ``Order weights adapt?'' asks whether a state-conditioned
mixture over explicit hop orders is exposed; ``--'' denotes no such decomposition.

\paragraph{PDE-GCN.}
PDE-GCN~\citep{pdegcn2021} discretizes nonlinear diffusion and hyperbolic equations
using graph gradients and divergence. With row-wise features
$\mathbf H\in\mathbb R^{N\times d}$, weighted incidence
$G\in\mathbb R^{|E|\times N}$ and channel map $K\in\mathbb R^{d\times d}$,
their common spatial force is $-G^\top\sigma(G\mathbf H K)K^\top$.
Each incidence row touches one edge's endpoints, giving one-hop coupling.
PDE-GCN-M learns a balance between first- and second-order temporal derivatives.

\paragraph{GraphCON.}
GraphCON~\citep{rusch2022graphcon} evolves graph-coupled damped oscillators.
Its system is $\dot{\mathbf H}=\mathbf Y$,
$\dot{\mathbf Y}=\sigma(F_\theta(\mathbf H,t))-\gamma\mathbf H-\alpha\mathbf Y$.
The GCN and GAT instances use normalized-adjacency coupling and state-dependent edge
attention, respectively. Table~\ref{tab:operator-comparison} displays these one-hop
spatial primitives in the acceleration component, suppressing channel maps and activation.

\paragraph{GREAD.}
GREAD~\citep{gread2023} combines diffusion with several reaction terms.
Its blurring--sharpening (BS) variant has field
$a(\widetilde A-I)\mathbf H+b(\widetilde A-\widetilde A^2)\mathbf H$,
with learned coefficients and either the supplied or a learned soft graph.
Table~\ref{tab:operator-comparison} includes both spatial terms: BS has explicit
order two on the displayed graph, whereas node-local reaction variants have order one.
PIANO's state-conditioned simplex over explicit orders provides a complementary
form of propagation control.

\paragraph{A-DGN.}
A-DGN~\citep{adgn2023} combines an antisymmetric channel map $W-W^\top$ with a
neighborhood aggregator $\Phi$. The sum instance aggregates
$\Phi_i=\sum_{j\in\mathcal N_i}\mathbf h_j V$ in row-feature notation; the GCN instance
uses normalized one-hop aggregation including self-information. The tabulated order
refers to these standard instances. Forward Euler discretization adds diagonal damping
to the channel map for numerical stability.

\paragraph{PH-DGN.}
PH-DGN~\citep{phdgn2025} evolves node positions and momenta through a learned graph
Hamiltonian, with damping and forcing in its port-Hamiltonian formulation.
For the stacked phase state $\boldsymbol\xi$, the field is
$\dot{\boldsymbol\xi}=(\mathbf J-\mathbf R)\nabla_{\boldsymbol\xi}\mathcal H_G+\mathbf F$:
$\mathbf J$ mixes position/momentum channels, $\mathbf R$ embeds damping, and $\mathbf F$
is forcing. The conservative variant sets $\mathbf R=\mathbf F=0$.
For the paper's one-hop energy and local/one-hop port functions, differentiating the
global energy aggregates neighbors' already aggregated states, giving up to two-hop
instantaneous coupling ($^{\star}$). This bound precedes composition of numerical substeps.

\paragraph{SWAN.}
SWAN~\citep{swan2025} pairs symmetric spatial aggregation with antisymmetric channel
mixing, and antisymmetric spatial aggregation with symmetric channel mixing.
Its spatial terms are $A_+\mathbf H(V-V^\top)+\beta A_-\mathbf H(Z+Z^\top)$, with
$A_+=S+S^\top$ and $A_-=T-T^\top$ for its two graph aggregators.
The predefined version uses symmetric-degree and random-walk normalizations for $S$
and $T$, respectively. SWAN-LEARN predicts edge weights from initial embeddings and
shares the resulting one-hop aggregators across propagation steps.

\paragraph{SONAR.}
SONAR~\citep{sonar2025} models graph-wave acceleration using a weighted Laplacian
with adaptive edge coupling. Its dynamics are
$\ddot{\mathbf H}=-L_{a(\mathbf H)}\mathbf H W
-\mathcal D(\mathbf H)\odot\dot{\mathbf H}+\mathcal F(\mathbf H)$.
The nonnegative edge coefficient $a_{uv}$ represents inverse resistance and is learned
from the current endpoint states; $\mathcal D$ and $\mathcal F$ are node-wise damping
and forcing functions. The spatial coupling is one-hop, while the temporal dynamics
are second order.

\subsection{Multi-hop and path-based propagation}
\label{app:related-multihop}
APPNP, GPR-GNN, and SIGN~\citep{appnp2019,gprgnn2021,sign2020} are discrete
layers with fixed or globally learned coefficients. PAN~\citep{pan2020}
constructs a static graph convolution from a path-length-weighted
ensemble and relates the operator diagonal to subgraph centrality.
PAN uses this structural signal for graph pooling; our optional gate
modulates node-wise vector-field updates. The node-preserving PAN comparator omits
PANPool (Appendix~\ref{app:r1-protocol-audit}).
\method{} instead places a state-conditioned walk-length distribution
---equivalently, an expected finite-step propagator---\emph{inside} a
continuous flow, so the instantaneous propagation law is recomputed as
the latent state evolves.

MixHop combines transformed adjacency powers~\citep{mixhop2019}; PathNN encodes graph paths through shortest-path and simple-path variants~\citep{pathnn2023}. These provide complementary multi-hop and path-based comparators.

\paragraph{DReW.}
DReW~\citep{drew2023} expands exact-distance neighborhoods with depth and introduces
distance-dependent delays that retrieve earlier-layer states. Layer $\ell$ aggregates
distances $1,\ldots,\ell+1$; its delayed variant uses
$\tau_\nu(k)=\max(0,k-\nu)$ for distance $k$. This is a discrete multi-hop comparator,
with delays indexed by layers.

\subsection{Operator adaptivity and concurrent work}
\label{app:adapt}

\paragraph{Temporal corrections and edge attention.}
GRAM-ODE~\citep{gramode2023} uses state-dependent temporal-attention corrections,
while spatial mixing remains fixed normalized-adjacency diffusion on a precomputed
graph. GRAND~\citep{grand2021} uses
$\dot{\mathbf X}=(\mathbf A(\mathbf X)-I)\mathbf X$.
GRAND-l holds $\mathbf A$ fixed during integration; GRAND-nl recomputes it from the
current state. Both reweight existing one-hop edges, with broader propagation
composed through integration.

\paragraph{Connectivity and interaction control.}
GG-ODE~\citep{ggode2023} recomputes the interaction graph within the ODE from decoded
latent positions, while messages remain local to the current radius-defined
neighbours. CSG-ODE~\citep{csgode2025} uses GNN-generated state-dependent interaction
control and an adaptive mixed graph during latent-state inference. These mechanisms
adapt connectivity or interaction strength, rather than a distribution over powers
of one base adjacency.

\paragraph{State-conditioned explicit order weights.}
PIANO re-predicts $\boldsymbol\alpha(\mathbf H,t)$ over orders $0,\ldots,L$ at every
vector-field evaluation. Its instantaneous support remains bounded by $L$, while
its effective propagation scale changes with the state.
The table distinguishes this explicit order control from complementary
long-range propagation mechanisms based on edge weights, connectivity and dynamics.

\paragraph{PolyNSD (concurrent work).}
\label{app:polynsd}
PolyNSD~\citep{polynsd2025} is a concurrent preprint using a high-order polynomial
filter on the normalized sheaf Laplacian for heterophilic node classification.
Its polynomial coefficients are globally learned per layer and fixed during
propagation. PIANO instead operates on the normalized graph adjacency inside a
continuous vector field and recomputes simplex weights from the evolving state.
The methods therefore differ in operator, coefficient adaptivity and evaluation
regime. PolyNSD's main architecture stacks discrete sheaf-polynomial layers;
Table~\ref{tab:operator-comparison} focuses on continuous graph dynamics and
differential-equation formulations.

\subsection{Spatiotemporal forecasting}
\label{app:related-forecasting}
Strong traffic GNNs~\citep{stgcn2018,gwnet2019,agcrn2020,mtgnn2020} and radar/video models
\citep{simvp2022,earthformer2022,nowcastnet2023} are largely domain-specialised; several
radar/video architectures are also parameter-heavy. \method{} asks whether one lightweight
adaptive operator transfers across domains with theory-backed inductive bias.

\end{document}